\pdfoutput=1
\documentclass{article}
\usepackage{times}
\usepackage{latexsym}
\usepackage[T1]{fontenc}
\usepackage[utf8]{inputenc}
\usepackage{microtype}
\usepackage{inconsolata}
\usepackage{graphicx}
\usepackage{booktabs}
\usepackage{amsmath}
\usepackage{newtxmath}
\usepackage{array}
\usepackage{multirow}
\usepackage{xcolor}
\usepackage{caption}
\usepackage{tabularx}
\usepackage{enumitem}
\usepackage{xurl}
\usepackage[breakable]{tcolorbox}
\usepackage[colorlinks=true,linkcolor=blue,citecolor=blue,urlcolor=blue]{hyperref}
\newif\ifarxiv
\arxivtrue
\ifarxiv\usepackage[preprint]{icml2027}\else\usepackage{icml2027}\fi
\ifarxiv\hypersetup{pdfauthor={Jiaxuan Luo, Xiangxi Shi, Yingxin Jia, Wenqi Zheng, Yuanyuan Tan, Fiona Gu}, pdfsubject={}}\fi
\setlist{leftmargin=*}

\definecolor{cigrey}{gray}{0.4}
\newcommand{\tci}[1]{\,\text{\scriptsize\color{cigrey}$\pm\,#1$}}
\newcommand{\tcia}[2]{^{\textcolor{cigrey}{+#1}}_{\textcolor{cigrey}{-#2}}}
\newcounter{tcetable}
\AddToHook{env/tabular/begin}{\stepcounter{tcetable}}
\newsavebox{\tcebox}
\makeatletter
\newcommand{\tce@max}[2]{\@ifundefined{tce@w@#1}{\global\@namedef{tce@w@#1}{#2}}%
  {\ifdim#2>\csname tce@w@#1\endcsname\relax\global\@namedef{tce@w@#1}{#2}\fi}}
\newcommand{\tce@slot}{\@ifundefined{tce@w@\thetcetable}{0pt}{\csname tce@w@\thetcetable\endcsname}}
\newcommand{\tce}[2]{\sbox{\tcebox}{$#2$}%
  \immediate\write\@auxout{\string\tce@max{\thetcetable}{\the\wd\tcebox}}%
  \dimen@=\tce@slot\relax\ifdim\dimen@<\wd\tcebox\dimen@=\wd\tcebox\fi
  #1\hbox to\dimen@{\usebox{\tcebox}\hss}}
\newcommand{\tcp}[1]{#1\hbox to\tce@slot{\hss}}
\makeatother
\usepackage{pifont}
\definecolor{markgreen}{HTML}{2E7D32}
\definecolor{markred}{HTML}{B71C1C}
\newtcolorbox{promptbox}[1]{breakable, colback=black!3, colframe=black!35, boxrule=0.4pt, arc=1.5pt,
  left=5pt, right=5pt, top=3pt, bottom=3pt, toptitle=2pt, bottomtitle=2pt, colbacktitle=black!10, coltitle=black,
  fonttitle=\small\bfseries, fontupper=\small, before skip=6pt, after skip=6pt, title=#1}
\newcommand{\cmark}{\textcolor{markgreen}{\ding{51}}}
\newcommand{\xmark}{\textcolor{markred}{\ding{55}}}
\icmltitlerunning{Screenshot or Text Memory for GUI Agents? Public Benchmarks Almost Never Test When Pixels Matter}

\begin{document}
\twocolumn[
  \icmltitle{Screenshot or Text Memory for GUI Agents?\texorpdfstring{\\}{ }Public Benchmarks Almost Never Test When Pixels Matter}
  \ifarxiv
  \begin{icmlauthorlist}
    \icmlauthor{Jiaxuan Luo}{jhu}
    \icmlauthor{Xiangxi Shi}{osu}
    \icmlauthor{Yingxin Jia}{uwm}
    \icmlauthor{Wenqi Zheng}{syr}
    \icmlauthor{Yuanyuan Tan}{gt}
    \icmlauthor{Fiona Gu}{apple}
  \end{icmlauthorlist}
  \icmlaffiliation{jhu}{Johns Hopkins University}
  \icmlaffiliation{osu}{Oregon State University}
  \icmlaffiliation{uwm}{University of Wisconsin--Madison}
  \icmlaffiliation{syr}{Syracuse University}
  \icmlaffiliation{gt}{Georgia Institute of Technology}
  \icmlaffiliation{apple}{Apple}
  \icmlcorrespondingauthor{Jiaxuan Luo}{jluo50@jhu.edu}
  \else
  \begin{icmlauthorlist}
    \icmlauthor{Anonymous Authors}{anon}
  \end{icmlauthorlist}
  \icmlaffiliation{anon}{Anonymous Institution}
  \icmlcorrespondingauthor{Anonymous Authors}{anon@anon.org}
  \fi
  \icmlkeywords{GUI agents, agent memory, benchmark validity, multimodal evaluation}
  \vskip 0.3in
]
\printAffiliationsAndNotice{}
\begin{abstract}
Public graphical user interface (GUI) agent benchmarks almost never test pixel memory, remembering how a visual item looked once off screen, so their scores cannot tell when costly screenshots beat text.
A task tests pixel memory only when a visual item cannot be reopened and no text recorded at the time suffices.
Auditing 5,152 tasks across 14 benchmarks, we find that every visual item outside MemU-Bench can be reopened, and frontier task-blind captions remove the pixel advantage from MemU-Bench's five remaining candidates.
Still, a published screenshot memory (DualMem) beats captions on the Android benchmark AndroTMem; we trace this gain to trajectory context, as the source screens AndroTMem annotates add nothing over nearby steps.
By contrast, on our paired suite of unrecoverable drawn and photographed items, screenshots far outscore optical character recognition (OCR) on visual items, in replay and for live agents in an Android emulator, and DualMem's retrieved screenshots overtake captions.
On screens of 12 products, even frontier captions written to tell look-alikes apart, costing more tokens than the screenshot, trail it by about 20 points, whether a frontier or an open model reads them.
Testing pixel memory therefore requires unrecoverable visual items revealed only off screen, on realistically dense screens, with paired text items and OCR, caption and neighbour controls.
\end{abstract}

\section{Introduction}
\label{sec:intro}

\begin{figure}[t]
  \centering
  \includegraphics[width=\columnwidth]{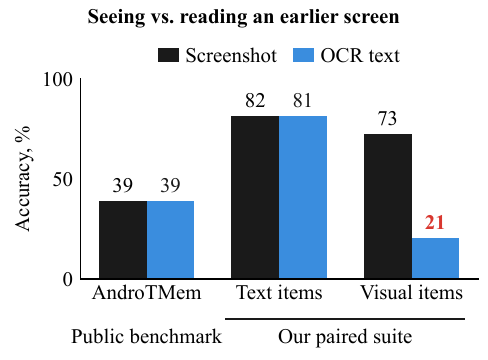}
  \caption{Single-reference replay: three \mbox{8B--9B} open models act given one earlier screen kept as a screenshot or OCR text. On the public benchmark AndroTMem and our suite's text items, OCR matches screenshots; on our suite's visual items, it fails.}
  \label{fig:reversal}
\end{figure}

\begin{figure*}[t]
  \centering
  \includegraphics[width=\textwidth]{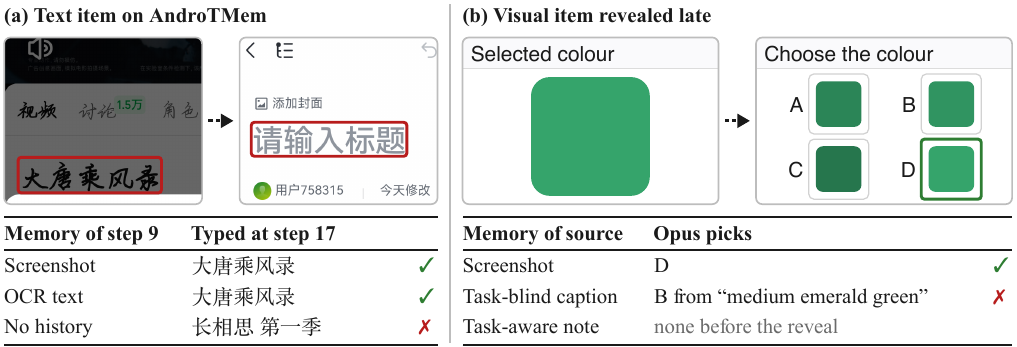}
  \caption{Two carried items. (a) At AndroTMem step 17, GUI-Owl-1.5 types the anime title framed at step 9 from either memory and another show's title under no history. (b) A finer suite swatch is named only at the decision; Claude Opus 5.5 picks the answer (green frame) from the source screenshot but not from its task-blind caption.}
  \label{fig:protocol}
\end{figure*}

Agents acting in graphical user interfaces (GUIs) need information from screens they saw earlier in a task.
They can remember that screen by \emph{seeing} it again in a stored screenshot or by \emph{reading} text extracted from it.
Seeing costs far more tokens, yet agents on recent benchmarks \citep{liu2026memgui,kong2026mobileworld} keep either screenshots \citep{wang2024mobile,agashe2025agent} or text from captions or optical character recognition (OCR) \citep{liu2026memu,wang2026recall,wang2026stamp} without clear evidence of when pixels are needed.
On the Android benchmark AndroTMem \citep{shi2026androtmem}, the memory method DualMem from DMV-Bench \citep{tang2026dmv} uses 17.7 thousand prompt tokens with screenshots and only 5.0 thousand with OCR or captions.
Screenshots should earn those extra tokens in \emph{pixel memory}: remembering how a visual item looked once it is off screen.
Yet public GUI agent benchmarks almost never test it, so they cannot show when seeing pays off over reading.

Figure~\ref{fig:protocol} contrasts why reading suffices on existing benchmarks with what testing pixel memory requires.
A \emph{carried item} appears on an earlier \emph{source} screen and is needed at a later \emph{decision}; in Figure~\ref{fig:protocol}a it is text that OCR captures verbatim.
Even a visual item can be carried in text when the instruction names or describes it beforehand, since an agent can then write a targeted \emph{task-aware note} on sight.
Testing pixel memory therefore calls for a \emph{delayed reveal}, as in Figure~\ref{fig:protocol}b: the agent learns that the item matters only after it leaves the screen.
A text memory must then rely on OCR or a \emph{task-blind caption} written on sight, which can drop the fine visual detail the decision needs.

To tell whether pixel gains reflect weak captioning or persist at the frontier, we evaluate four open models and two frontier models.
The open models are 8B GUI-Owl-1.5 \citep{xu2026mobile}, 9B UI-Venus-2 \citep{venusteam2026ui}, Qwen3-VL-8B and Qwen3-VL-32B \citep{bai2025qwen3}; the frontier models are GPT-6.2-astra and Claude Opus 5.5.
Appendix Table~\ref{tab:arms} defines the key terms used throughout the paper.
In summary, our contributions are fourfold:
\begin{itemize}
  \item \emph{Pixel-necessity rule} and 5,152-task audit: Section~\ref{sec:audit} defines when a task tests pixel memory and audits 14 public benchmarks. Every visual item outside MemU-Bench \citep{liu2026memu} can be reopened; inside it, only one task, about which dress photo in a gallery was viewed several times, keeps a pixel advantage, and GPT-6.2-astra's task-blind captions of that gallery close it.
  \item AndroTMem study: Section~\ref{sec:androtmem} shows that the source screens AndroTMem annotates add nothing over a nearby non-source \emph{neighbour}. DualMem's 5.3-point lead for retrieved screenshots over captions rests mostly on \emph{trajectory context} from the agent's own earlier screens: it persists when retrieval misses every source screen and roughly halves with another trajectory's screens.
  \item \emph{Paired suite} of unrecoverable text and visual items as a positive control: in Section~\ref{sec:suite}, OCR matches screenshots on text items for the \mbox{8B--9B} models yet nears chance on visual ones, for drawn items and real photos, in replay and in live emulator episodes. Even Claude Opus 5.5's task-blind captions trail screenshots by 41 points on finer items until asked to list measurable attributes or tell look-alikes apart; capped at 1,800 words, such look-alike captions still trail by about 20 points on screens of 12 products, whether Opus or one of four open models reads them.
  \item Design rules: Section~\ref{sec:recommendations} turns the results into four conditions for testing pixel memory: delayed reveal, realistic density, a neighbour control and paired text items.
\end{itemize}

\section{Related work}
\label{sec:related}

\paragraph{Benchmark validity.}
Validity audits remove one input to expose shortcuts in language and vision benchmarks \citep{gururangan2018annotation,poliak2018hypothesis,goyal2017making,chen2024are,thomason2019shifting,buch2022revisiting}.
OSWorld compares accessibility trees with current screenshots \citep{xie2024osworld}; we audit remembered screens.

\paragraph{GUI and user-history memory.}
GUI memory benchmarks \citep{liu2026memgui,kong2026mobileworld,shi2026androtmem,yuan2026osworld} use earlier screens yet do not test whether tasks need pixels.
MemGUI-Bench \citep{liu2026memgui} tests cross-screen memory, AT-Mem \citep{liu2026what} evaluates task-driving states, MemU-Bench \citep{liu2026memu} poses delayed requests, and KnowU-Bench \citep{chen2026knowu} tests personalized and proactive assistance.

\paragraph{Visual memory.}
Visual-memory studies \citep{guo2026seeing} disagree on image gains over text, while multi-image benchmarks \citep{wu2025visual,wang2024needle,song2024milebench,fu2024blink} test retrieval and fine perception across images given as pixels.
MemEye \citep{guo2026memeye} finds captions lose fine details, and detailed captions cut its image gain on fine-grained questions from 19.4 to 4.1 points.
Dropping image crops in MementoGUI \citep{zeng2026mementogui} costs two 8B agents 0.7 and 3.5 points.
On OSWorld, \citet{choi2026naive} find that agents keeping screenshots avoid the state-level failures of agents keeping crops but make more grounding failures.
Neither MementoGUI nor the OSWorld study adds OCR or unrelated-screen controls; we add both, plus task-blind captions, DMV-Bench's memory methods and paired text items.
Our audit excludes DMV-Bench \citep{tang2026dmv} and MemEye, whose recall questions follow the interaction.
DMV-Bench's items need visual content: in our run, images beat text-only memory by 61 points but task-blind captions by only 2.3, against 7.9 in DMV-Bench's own ablation, as detailed in Appendix~\ref{app:dmv}.

\paragraph{Text memory and image-to-text pipelines.}
Prior work targets text memory or the current screen; we map where text records of earlier screens suffice.
Agents store text \citep{wang2024mobile,liu2026memu,wang2026recall,wang2026stamp,liu2025palui}, SwitchMem \citep{roh2026learning} picks text or images per step, and command-line agents match or beat screenshot agents on Android \citep{gu2026beyond}.
Others compare the two on current inputs: caption-then-reason pipelines \citep{zeng2023socratic,zhang2024simple,koh2024visualwebarena}, screen parsers \citep{lu2024omniparser} and document models \citep{lee2023pix2struct,faysse2025colpali,yu2025visrag}.

\section{Pixel necessity in public benchmarks}
\label{sec:audit}

When does a GUI task test pixel memory, and how often do public benchmarks contain such tasks?

\subsection{The rule and the audit}
\label{sec:rule}
\label{sec:protocols}

\begin{table}[t]
  \centering
  \small
  \renewcommand{\arraystretch}{1.12}
  \setlength{\tabcolsep}{2pt}
  \newcommand{\z}{\textcolor{black!35}{0}}
  \caption{All tasks and those with a carried, visual or unrecoverable item; candidates (Cand.) are visual and unrecoverable. $^\dagger$Classes; $^\ddagger$templates; $^\ast$counts clipboard items; $^\S$one game unsettled.}
  \label{tab:audit}
  \begin{tabular}{@{}lrrrrr@{}}
    \toprule
    Benchmark & Tasks & Carried & Visual & Unrec. & Cand. \\
    \midrule
    \emph{Memory} & 1,710 & 1,049 & 126 & 17 & 5 \\
    MemGUI-Bench & 128 & 114 & 10 & \z & \z \\
    MobileWorld & 201\rlap{$^\dagger$} & 110 & 11 & 3 & \z \\
    AndroTMem & 1,069 & 589\rlap{$^\ast$} & 41 & \z & \z \\
    KnowU-Bench & 86\rlap{$^\dagger$} & 24 & 3 & \z & \z \\
    MemU-Bench & 118 & 118 & 16 & 11 & \textbf{5} \\
    OSWorld 2.0 & 108\rlap{$^\S$} & 94 & 45 & 3 & \z \\
    \midrule
    \emph{Mainstream} & 3,442 & 1,233 & 298 & 1 & \z \\
    AndroidWorld & 116\rlap{$^\ddagger$} & 38 & 4 & 1 & \z \\
    AndroidLab & 138 & 7 & 1 & \z & \z \\
    OSWorld & 369 & 111 & 16 & \z & \z \\
    Windows Agent Arena & 154 & 23 & 2 & \z & \z \\
    WebArena & 812 & 287 & 19 & \z & \z \\
    VisualWebArena & 910 & 369 & 241 & \z & \z \\
    WebVoyager & 643 & 344 & 15 & \z & \z \\
    Online-Mind2Web & 300 & 54 & \z & \z & \z \\
    \midrule
    Total$^{\dagger\ddagger}$ & 5,152 & 2,282\rlap{$^\ast$} & 424 & 18 & 5 \\
    \bottomrule
  \end{tabular}
\end{table}

\paragraph{The pixel-necessity rule.}
A task tests pixel memory only when three conditions hold: (1) the carried item is visual or mixed, including text inside a picture and on-screen position; (2) its source is unrecoverable, as the agent cannot reopen it during the task; and (3) no fair text record suffices.
A text record is \emph{fair} if an agent could write it on seeing the source: this always includes OCR and task-blind captions, and includes task-aware notes only when there is no delayed reveal.
Section~\ref{sec:memu} turns sufficiency into 5-point bounds against screenshots and no history.
Because condition (3) depends on the model that writes the record, stronger models can only shrink the set of tasks meeting it, and Section~\ref{sec:records} has frontier models write the records.

\paragraph{Static audit and annotation.}
A static audit checks conditions (1) and (2) from each task's instruction, setup and evaluator, plus the trajectory for AndroTMem.
The six memory benchmarks test GUI agents on memory, user history or long-horizon workflows within the interaction and release their task definitions.
The eight mainstream benchmarks run multi-step tasks in a live or emulated environment, release tasks and evaluators, have at least 100 citations and report online results in recent GUI agent reports.
A task is a \emph{candidate} when its carried item is visual and unrecoverable.
GPT-6.2-astra labels every task, and Claude Opus 5.5 independently labels a 1,069-task sample across all benchmarks, including every task GPT-6.2-astra marks visual.
The two agree that no task outside MemU-Bench is a candidate and find exactly the candidates among synthetic control tasks with a hidden answer key; their other disagreements are resolved against the task source code.
In a human check, a graduate student outside the project labels 160 tasks sampled across the audit's labels, without seeing those labels.
The sample includes 20 VisualWebArena tasks on which the annotators disagree, and the student finds exactly the audit's five candidates and no other task.

\paragraph{Audit results.}
Table~\ref{tab:audit} yields only five candidates, all in MemU-Bench; 13 other tasks are unrecoverable, but their items are text, such as one-time codes.
Memory benchmarks carry an item across screens in 61\% of tasks against 36\% for mainstream ones \citep{rawles2025androidworld,xu2025androidlab,xie2024osworld,bonatti2024windows,zhou2024webarena,koh2024visualwebarena,he2024webvoyager,xue2025illusion}, yet tasks with a visual item are no more common in them.
Outside MemU-Bench, every visual item can be reopened, including VisualWebArena's reloadable pages and those in OSWorld 2.0, where 42\% of tasks carry one.
Delayed reveals occur only in MemU-Bench and in 3 MobileWorld tasks whose carried items can still be reopened.

\subsection{Replay protocol and the five candidates}
\label{sec:memu}

\paragraph{Replay.}
Replay measures condition (3) offline with each memory kept in one \emph{format}: screenshot, OCR, caption or note.
MemU-Bench history replay uses recorded app history, and Sections~\ref{sec:replay} and~\ref{sec:control} define single-reference and episode replay.
Every protocol runs on the three \mbox{8B--9B} open models.
Qwen3-VL-32B runs half of AndroTMem's tasks and all analysed suite templates, and GPT-6.2-astra replays subsets of both as the frontier reader.

\paragraph{Statistics.}
Unless noted, intervals are 95\% confidence intervals (CIs): the main text gives their ends in brackets, and tables and appendices give their half-widths.
The intervals resample \emph{trajectory families} (sets of rephrased trajectories) on AndroTMem, repeated answers on MemU-Bench and VisualWebArena, where they give per-item labels, and item pairs on the suite.
Two-sided 90\% intervals, whose ends are one-sided 95\% bounds, govern non-inferiority above $-5$, equivalence within 2.5 points and the 5-point labels:
\begin{itemize}
  \item \emph{pixel advantage}: screenshots beat every fair record, with lower bounds above 5 points;
  \item \emph{text sufficient}: some fair record has lower bounds above $-5$ against screenshots and above 5 against no history;
  \item \emph{unresolved}: the rest, apart from \emph{memory-independent} items that need no history.
\end{itemize}

\paragraph{The five candidates.}
MemU-Bench's histories precede its requests and so give its candidates a delayed reveal.
When all source-app screens are replayed in one format, only one candidate keeps a pixel advantage over OCR and open-model captions for the three \mbox{8B--9B} models.
It asks which dress photo was viewed several times and hinges on gallery views of the photo file \texttt{2.png}; Appendix~\ref{app:memu} reports all five candidates.
Screenshots answer it in every sample, OCR in 12.5\% and open-model captions in none.
None of MemU-Bench's five delayed, unrecoverable text items shows a pixel advantage.
GPT-6.2-astra's task-blind captions close it by describing that gallery: with them the three \mbox{8B--9B} models answer all 96 samples, so no task in any of the 14 audited benchmarks keeps a pixel advantage for an unrecoverable visual item.
With them, four of the five candidates are text sufficient; the fifth, the last receipt, stays unresolved.

\begin{figure}[t]
  \centering
  \includegraphics[width=\columnwidth]{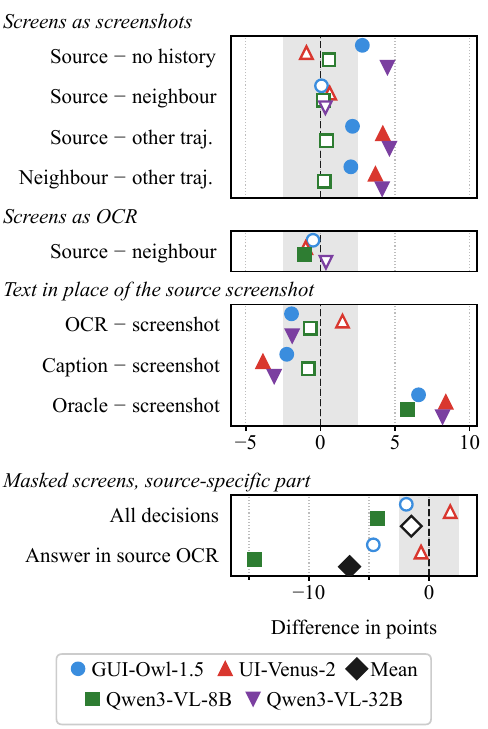}
  \caption{AndroTMem single-reference replay. Filled markers have CIs that exclude zero, and the shaded band is the 2.5-point equivalence margin. The neighbour is a non-source step one or two steps away; the bottom panel averages the three \mbox{8B--9B} models.}
  \label{fig:replay}
\end{figure}

\paragraph{Revisit cost.}
Pixel memory stays rare even when revisit cost counts.
Condition (2) treats an item as recoverable however many actions its revisit takes.
Counting any revisit beyond one extra action as unrecoverable raises candidates to 298, yet the instructions of 281 of them name or describe the item in advance, so task-aware notes are fair.
Released trajectories reach the item in 53 VisualWebArena candidates, and replaying them finds a pixel advantage on only 6 for the three \mbox{8B--9B} models, all asking how an image looks, such as a bike's red handlebars.
When Qwen3-VL-32B answers instead, one of the six keeps it, a hot pink phone screen, and for another its own notes suffice.

\section{Why screenshots win on AndroTMem}
\label{sec:androtmem}
\label{sec:intervention}

AndroTMem \citep{shi2026androtmem} has no unrecoverable items, yet DualMem's screenshot variant beats its caption variant there by 5.3 [4.2, 6.4] points for the three \mbox{8B--9B} models at over three times the prompt tokens.
Section~\ref{sec:replay} replays each annotated source screen alone against nearby and unrelated screens, and Section~\ref{sec:published} varies the screens DualMem retrieves.
Both trace the screenshot gain to trajectory context, which any screen of the agent's own trajectory carries, even a screen that lacks the carried item.

\paragraph{Decisions.}
AndroTMem's critical \texttt{context\_use} and \texttt{entity\_binding} links mark dependence on earlier states and so locate each source step.
Each decision pairs a step with a critical source more than two steps back; its \emph{answer string}, when the action has one, is the typed value or the pressed element's text.
Dropping those with the answer string in the instruction or last three actions leaves 4,378 decisions in 319 trajectory families.

\subsection{Single-reference replay}
\label{sec:replay}

\paragraph{Replay setup.}
Each replay adds one reference turn before the decision turn, as in Figure~\ref{fig:protocol}a, or none under no history; AndroTMem's scorer grades the greedy answers.
The source appears as a screenshot, OCR or InternVL3.5-8B task-blind caption \citep{wang2025internvl35}.
Two controls replace the source as screenshots or OCR: the neighbour, a non-source step within two steps of the source and outside the decision's last two steps, and another trajectory family's screen, which removes the shared trajectory.
A neighbour shares the source's trajectory context, so the source's lead over it measures what the source adds beyond that context.
An oracle, the \emph{dependency in words}, names the needed state and why it matters to the decision.

\paragraph{Source and format effects.}
The answer usually sits on the current screen, so AndroTMem's scores cannot separate seeing from reading: 1,945 of the 2,115 decisions with an answer string show it in current-screen accessibility text.
Even when the source's OCR holds the answer string, the current screen nearly always shows it too.
In Figure~\ref{fig:replay}, the source screenshot thus adds under 3 points over no history for the \mbox{8B--9B} models, which leaves formats little room to differ.
The oracle beats it mostly by stating why the state matters.
The source adds nothing over a neighbour: for all four open models, source and neighbour are equivalent within 2.5 points both as screenshots and as OCR.
Source OCR stays within two points of screenshots and is non-inferior at the 5-point margin, whether the source text is mostly Chinese or not.
Source and neighbour screenshots gain alike over another trajectory's screen: both beat it for three of four open models, even when neither one's OCR holds the answer string, pointing to trajectory context.

\paragraph{Masked screens and robustness.}
Where the current screen hides the answer, the controls do detect pixel use.
Masking the answer text on decision screens drops the three \mbox{8B--9B} models' mean accuracy by 25 to 30 points.
We write $\Delta = \text{OCR} - \text{screenshot}$ at each step; the \emph{source-specific part}, $\Delta_{\text{source}} - \Delta_{\text{neighbour}}$, turns negative when the source's pixels carry cues OCR misses.
It reaches $-6.6$ points, significantly below zero, on masked decisions whose source OCR holds the answer string, where the source screenshot adds 11 points over no history and source OCR almost none.
Over all masked decisions it is not significant, as screenshots also lead OCR at the neighbour, and source and neighbour stay equivalent.
On trajectory families whose tasks carry a visual item, no model's source screenshot significantly beats its neighbour.
A frontier reader agrees: on decisions likely to need the source, from visual tasks, taps on elements without text and answers in source OCR, GPT-6.2-astra's source screenshots gain 2.8 points over no history, yet source matches neighbour and OCR stays within a point of screenshots, as for the open models.
Appendix~\ref{app:replay} shows that alternative prompts, region scoring of taps, source-to-decision distance and splits by answer location or action type leave these results unchanged.

\subsection{Published memory methods}
\label{sec:published}

\begin{figure}[t]
  \centering
  \includegraphics[width=\columnwidth]{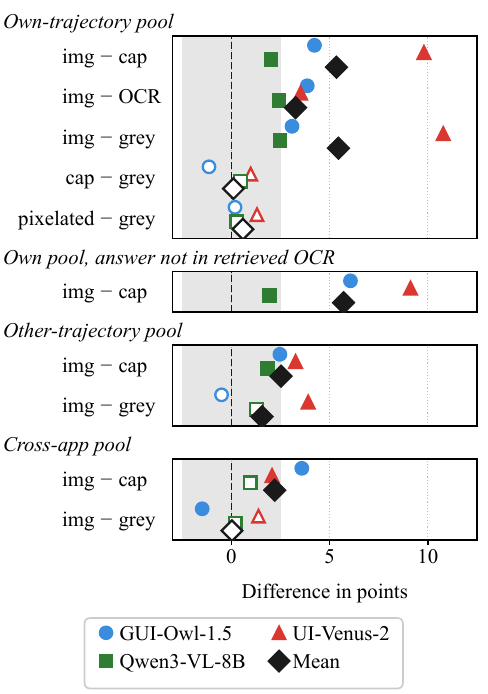}
  \caption{DualMem retrieval on AndroTMem, marked as in Figure~\ref{fig:replay}; grey images are uniform and match the token count, and pixelated screenshots average 32-pixel cells.}
  \label{fig:dualmem}
\end{figure}

Since the annotated source adds nothing over a neighbour, we ask whether trajectory context also carries DualMem's lead over captions.
DMV-Bench's DualMem ranks a \emph{retrieval pool} of earlier screens by image and caption similarity to the task and passes up to five of them on, as screenshots in \emph{DualMem-img} or as captions in \emph{DualMem-cap}; we add \emph{DualMem-OCR}, which passes their OCR text.
With own-trajectory pools, DualMem-img also leads DualMem-OCR, by 3.3 points.
We then vary the pool: the decision's own trajectory; an \emph{other-trajectory} pool from another family, which removes the decision's own trajectory context; or a \emph{cross-app} pool from another family showing none of the decision's apps.
\emph{Grey images} set the content-free floor: mid-grey screens matching the size and token count of the retrieved own-trajectory screenshots.

\paragraph{Where the lead comes from.}
The lead needs fine screen content beyond OCR text, even OCR that gives each line's box centre.
In Figure~\ref{fig:dualmem}, content-free image tokens add nothing: grey images match own-pool captions.
Coarse layout and colour add nothing either, since pixelated screenshots leave almost no text readable and score like grey images.
Image format adds little: the same OCR text drawn on a screenshot-sized image scores 1.0 point above DualMem-OCR, and screenshots still lead it by 2.3.
Most of the lead is not memory of the carried item: it persists when retrieval misses every source and reaches 5.7 points on decisions whose answer string appears in no retrieved screen's OCR.
A blind reading agrees: in 42 of 50 decisions that DualMem-img gets right and DualMem-OCR wrong, the instruction, recent actions and current screen fix the answer, and in all 5 decisions where the reader found needed information on a retrieved screen, that screen's OCR holds it too.

Swapping pools traces the lead to trajectory context, as in single-reference replay.
An other-trajectory pool of nearly the same size lowers DualMem-img by 3.9 points, three quarters of the lead, but DualMem-cap by only 1.1.
The lead thus roughly halves, to 2.5 points.
Against grey images, the screenshot gain falls with other-trajectory pools and vanishes with cross-app pools, which exclude the source app and the decision's current app.

\section{Visual evidence on a paired suite}
\label{sec:suite}

AndroTMem cannot test pixel memory: its items can be reopened and its decision screens usually show the answer text.
A paired suite of unrecoverable items, text and visual versions of each, removes both confounds and serves as a positive control: replays that find no pixel advantage on public benchmarks should find one here.

\begin{table*}[t]
  \centering
  \small
  \renewcommand{\arraystretch}{1.12}
  \setlength{\tabcolsep}{6.3pt}
  \caption{Accuracy (\%), three \mbox{8B--9B} models pooled; chance is 25\%. Sources are 8 or 24 screens back in replay, 9 to 13 live. Text items pool levels; captions are task-blind, notes get an advance reveal. Live episodes score the first decision-page action, and leaving to search scores zero. Retrieval keeps three screenshots ranked by caption overlap with the decision's title. Dashes: not run.}
  \label{tab:suite}
  \begin{tabular}{@{}lcccccccccccc@{}}
\toprule
 & \multicolumn{4}{c}{Episode replay, drawn items} & \multicolumn{4}{c}{Episode replay, real photos} & \multicolumn{3}{c}{Live episodes} \\
\cmidrule(lr){2-5}\cmidrule(lr){6-9}\cmidrule(l){10-12}
 & Text & \multicolumn{3}{c}{Visual} & Text & \multicolumn{3}{c}{Visual} & Text & \multicolumn{2}{c}{Visual} \\
\cmidrule(lr){3-5}\cmidrule(lr){7-9}\cmidrule(l){11-12}
Memory & items & Coarse & Medium & Fine & items & Coarse & Medium & Fine & items & Coarse & Medium \\
\midrule
No history & 25 & 33 & 23 & 29 & 27 & 19 & 21 & 26 & 4 & 1 & 6 \\
Last 4 screenshots & 26 & 27 & 26 & 28 & 28 & 19 & 22 & 25 & 10 & 7 & 12 \\
All screenshots & 91 & 96 & 76 & 54 & 98 & 95 & 86 & 79 & 83 & 88 & 50 \\
All OCR & 81 & 24 & 26 & 32 & 95 & 22 & 24 & 25 & 72 & 12 & 17 \\
All captions & 79 & 75 & 30 & 37 & 94 & 78 & 53 & 39 & 76 & 83 & 40 \\
Own task-aware notes & 75 & 65 & 39 & 37 & 74 & 47 & 47 & 35 & -- & -- & -- \\
Retrieve 3 screenshots & 98 & 100 & 88 & 66 & 100 & 98 & 91 & 88 & -- & -- & -- \\
\bottomrule
\end{tabular}

\end{table*}

\begin{table*}[t]
  \centering
  \small
  \renewcommand{\arraystretch}{1.12}
  \setlength{\tabcolsep}{4pt}
  \caption{Accuracy (\%) from one source-screen record, no fillers; captions have at most 150 words. Left: suite items with columns as in Table~\ref{tab:suite}. Right: Opus on 96 finer drawn items and on product photos, with options from other products (Other, 96 items) or one product line (One line, 48 items), with the product alone or among 11 others on the source (12 shown). Dashes: not run.}
  \label{tab:suiterecords}
  \begin{tabular}[t]{@{}lcccc@{}}
\toprule
 & Text & \multicolumn{3}{c}{Visual items} \\
\cmidrule(l){3-5}
Memory & items & Coarse & Medium & Fine \\
\midrule
\multicolumn{5}{l}{\emph{Claude Opus 5.5 reading its own records}} \\
Source screenshot & 100 & 100 & 100 & 100 \\
Its task-aware note & 100 & 100 & 97 & 97 \\
Its task-blind caption & 100 & 100 & 89 & 94 \\
\midrule
\multicolumn{5}{l}{\emph{Three 8B--9B models, one source record, no fillers}} \\
Source screenshot & 100 & 100 & 93 & 72 \\
Opus's task-aware note & 95 & 100 & 73 & 50 \\
\bottomrule
\end{tabular}
\hspace{3em}\begin{tabular}[t]{@{}lcccc@{}}
\toprule
 & Finer drawn & \multicolumn{3}{c}{Product photos} \\
\cmidrule(l){3-5}
Memory & items & Other & One line & 12 shown \\
\midrule
\multicolumn{5}{l}{\emph{Claude Opus 5.5 reading its own records}} \\
Source screenshot & 95 & 100 & 94 & 94 \\
Its task-aware note & 90 & 99 & 92 & 71 \\
Its task-blind caption & 54 & 98 & 79 & 62 \\
\midrule
\multicolumn{5}{l}{\emph{Its task-blind captions, prompted for detail}} \\
Attribute-listing caption & 98 & -- & -- & -- \\
Look-alike caption & 100 & 99 & 90 & 65 \\
\bottomrule
\end{tabular}

\end{table*}

\subsection{The suite as a positive control}
\label{sec:control}

\paragraph{Design.}
Four templates pair text and visual versions: part, colour, chart and map pin.
The two versions share template, layout, question and \emph{nameability level}, which grades how easily differences can be named: coarse, medium or fine.
Each version draws its own answer position and \emph{fillers}, unrelated screens sampled from MemU-Bench's recorded app histories.
Visual items meet Section~\ref{sec:rule}'s conditions (1) and (2) by construction: each is shown once on a source screen that never returns, and the decision reveals its relevance only by naming that screen's title, a delayed reveal, so replay measures condition (3).
In the part template, an ``Approved sample'' source shows a part code in the text version or a textless polygon in the visual version, and the decision names only that title with four options.
Difference sizes are calibrated with the source screen as the only memory: medium is the smallest difference at which the three \mbox{8B--9B} models still reach 90\%, and fine the smallest at which they reach 75\%.
Figure~\ref{fig:templates} shows every template's visual options at every level.
Templates enter analysis only if the source alone reaches 80\% accuracy at coarse; the map pin template falls short and is left out of the analysis.

\paragraph{Single-reference replay.}
All four open models and GPT-6.2-astra use the source screenshot when only its pixels hold the answer.
As in Section~\ref{sec:replay}, the reference turn shows the source or the first filler, and the model taps the matching option.
Source screenshots beat the filler for every open model and level; pooled over the three \mbox{8B--9B} models, the gain on visual items is 43 to 83 points.
OCR matches screenshots on text items yet nears no-history accuracy on visual ones in Figure~\ref{fig:reversal}.
GPT-6.2-astra answers all 216 items from the source screenshot and, from OCR, every text item but only 1\% of visual ones; with no history it seeks feedback on 215.

\paragraph{Episode replay.}
Episode replay pads histories with fillers so that the source lies 2, 8 or 24 screens back, and asks for the option letter.
Table~\ref{tab:suite} pools the two longer gaps, where the source lies beyond the last four screens, so keeping only those stays at chance, while the three retrieved screens always hold the source.
We call how much larger the screenshot lead over OCR is on visual items than on text items of the same level the \emph{OCR interaction}; it is 68 [58, 77] points at coarse, 36 at medium and only 10 at fine; for Qwen3-VL-32B, it is at least as large at every level.

\paragraph{Real photos.}
To test whether the gap carries over to natural images, two templates carry the suite to real photographs: product photos from Amazon Berkeley Objects \citep{collins2022abo} in a shopping app and Wikimedia Commons photos in a gallery app, whose text items give the product name or photo title.
Visual options are four text-free photos of one category, with levels set by DINOv2-small similarity \citep{oquab2024dinov2} under the same calibration.
On real photos, the OCR interaction is 73 points at coarse, 59 at medium and 48 at fine, positive for each model and level.

\paragraph{Live episodes.}
Replay fixes each history in advance, whereas a live agent builds its own.
The same gap appears when agents act in an Android emulator: the agent taps Done on a Chrome source page, which removes the item, does two short tasks in system apps, then taps an option on a decision page naming the source.
Live, on drawn templates, the OCR interaction is 67 points at coarse and 19 at medium, and at coarse it tops 50 points for every model, Qwen3-VL-32B included; Appendix~\ref{app:live} shows it at 46 points over three levels for GUI-Owl-1.5 on real photos.
In re-runs of the first decision, where all screenshots answer 85\% of coarse visual items, greying out the source item cuts this to 14\%.

\subsection{Text records of visual evidence}
\label{sec:records}

\begin{figure*}[t]
  \centering
  \includegraphics{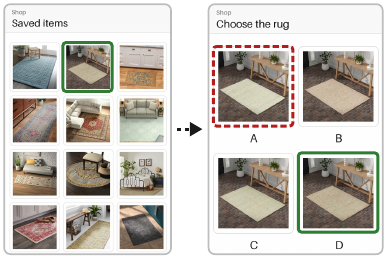}\hfill\includegraphics{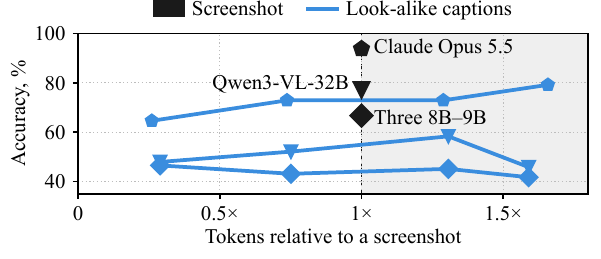}
  \caption{A rug saved among 12 products and shown among four look-alikes, framed green; from its 642-word look-alike caption, Opus picks A, framed red. Right: accuracy on 48 such items against tokens relative to the screenshot, shaded where costlier.}
  \label{fig:dense}
\end{figure*}

\paragraph{Open-model text records.}
Task-aware notes are the most favourable text record.
In Table~\ref{tab:suite}, open-model captions and these notes fail at medium visual items.
This is partly because two of the three models write ``nothing relevant'' for most sources; even UI-Venus-2, which writes a note for every source, trails all screenshots there by 11 points.
On fine visual photos, even a task-blind caption of the source alone trails its screenshot by 40 points.
In live episodes, task-blind captions trail all screenshots by only 10 points on medium visual items, as long screenshot histories cost GUI-Owl-1.5 most; yet in source-only re-runs, the three models answer 61\% from the source screenshot but only 35\% from its task-blind caption.

\paragraph{Frontier writers and readers.}
A text record pairs a \emph{writer} summarizing the source with a \emph{reader} answering from it, and its worth depends on both: Opus's notes serve Opus better than the \mbox{8B--9B} models.
In Table~\ref{tab:suiterecords}'s left half, Opus reading its own captions and notes stays within 11 points of screenshots at every level, while the \mbox{8B--9B} models reading Opus's notes trail by 22 points on fine visual items.

\paragraph{Finer visual items.}
Since Opus stays close in Table~\ref{tab:suiterecords}'s left half, its right half tests items with finer differences, where the reveal decides which records are fair.
Under an advance reveal, Opus's task-aware notes nearly match screenshots, falling short only on 4\textdegree{} part rotations.
Under a delayed reveal, notes are not fair, and Opus's task-blind captions trail screenshots by 41 [29, 52] points.
On more such rotations, GPT-6.2-astra's own notes trail its screenshots by 40 points, and its task-blind captions by 69.
Told to list measurable attributes, Opus's captions catch up with screenshots.
Asked only to tell the screen apart from look-alikes, they do as well as screenshots, on Figure~\ref{fig:protocol}b's swatch too: Opus then lists hex colours, vertex coordinates and point heights unprompted, details it sees but leaves out of a task-blind caption, as Table~\ref{tab:capexamples} in the appendix quotes.
Within one product line, look-alike captions close most of the gap.

\paragraph{Screens of 12 products.}
With 11 other products beside the answer on the source screen, no look-alike caption in Figure~\ref{fig:dense} reaches the screenshot, even past its token cost.
Opus's captions of at most 1,800 words, costlier than the screenshot, trail it by 20.8 [10.4, 33.3] points, and by about as much when Qwen3-VL-32B or the \mbox{8B--9B} models read them or when GPT-6.2-astra writes and reads its own.
Even captions giving about 100 words to each product, the longest tried, leave Opus 15 points short of the screenshot.

\subsection{Memory rankings}
\label{sec:rankings}

The suite's filler screens carry none of Section~\ref{sec:published}'s trajectory context, so retrieval there gains only from the carried item itself.
For the three \mbox{8B--9B} models, whether DualMem-img or DualMem-cap then ranks first depends on the \emph{visual share}, the fraction of tasks whose carried item is visual.
DualMem-img trails DualMem-cap on text items yet leads it on visual items, a shift of 16.8 [10.5, 23.0] points that is positive for each model, so the mean lead crosses zero when visual items make up about 39\% of tasks.
A simultaneous band over all shares contains zero from 10 to 69\%, where the suite cannot say which memory leads.
DualMem-img's lead over DualMem-OCR grows from 3 points on text items to 40 on visual items, so visual items cost captions far less accuracy than they cost OCR.

Retrieved screenshots keep whatever the source showed, whereas a caption keeps only what its writer chose to describe before the reveal.
Screenshot prompts, over three times longer than caption prompts, thus pay off only when visual items are common, and measuring that share takes benchmarks that separate seeing from reading.

\section{Recommendations}
\label{sec:recommendations}

Four conditions make pixel memory measurable:
\begin{itemize}
  \item \emph{Delayed reveal.} Reveal relevance only after the item leaves the screen, and test the strongest fair captions, which list measurable attributes or tell look-alikes apart.
  \item \emph{Realistic density.} Show items among as many others as real galleries do: beside 11 other products, 150-word look-alike captions lose 25 points, and even captions capped at 1,800 words, which cost more tokens than the screenshot, still trail it by 21 points for Opus.
  \item \emph{Neighbour control.} Compare the source with a neighbouring screen to separate item memory from trajectory context, which Section~\ref{sec:androtmem} shows is a real gain of its own for agents that keep screenshots.
  \item \emph{Paired text items.} Report OCR, task-blind captions and the neighbour beside screenshot memory on text items too, so a screenshot gain that grows from text to visual items can be attributed to pixel memory.
\end{itemize}

With per-item labels from one-sided bounds against a fixed margin, as in Section~\ref{sec:memu}, a benchmark can then list beside its mean gain the items that need pixels and those for which a fair text record of the source suffices.

\paragraph{Limitations.}
The static audit judges recoverability as each task's instruction, setup and evaluator specify it.
The suite carries one item per task over a short trajectory and compares OCR, captions and notes; tasks that carry several items across many apps, accessibility-tree records and stronger captioners are the natural next tests.

\section{Conclusion}
\label{sec:conclusion}

Public GUI agent benchmarks test text recall across screens and leave pixel memory almost untested.
On AndroTMem, DualMem's lead over captions rests mostly on trajectory context.
On paired unrecoverable visual items, whether drawn, photographed or met live, the same controls detect large pixel gains, and the share of visual items decides whether retrieved screenshots beat captions.
For agent builders, these results favour text records of text items and screenshots of screens whose visual items may matter only later.
With the rubric of Appendix~\ref{app:prompts}, the pixel-necessity rule and its controls let benchmark builders check before release whether a task can tell seeing from reading, so that memory designs mixing text and pixels can be compared on both accuracy and prompt tokens.

\section*{Impact Statement}

Benchmarks decide which memory designs GUI agents adopt. Showing when public benchmarks can separate screenshot memory from text memory helps developers choose a memory format on evidence and pay for screenshots only where they help. Screenshot memory also keeps far more of a user's screen content than targeted notes, so the choice of format bears on the privacy of on-device agents. All benchmarks and models we use are publicly available, subject to their access terms; the MemU-Bench histories were released by the benchmark's authors under the Apache-2.0 license, the suite's filler screens are a sample of them, the drawn suite items contain no personal data, and the suite's photos are openly licensed Amazon Berkeley Objects and Wikimedia Commons photos.

\section*{AI Disclosure Statement}

We used AI assistants (Claude) as tools for implementation support and writing assistance. All code and text were verified by the authors, who take full responsibility for the final manuscript.

\bibliography{references}

\begin{thebibliography}{54}
\providecommand{\natexlab}[1]{#1}
\providecommand{\url}[1]{\texttt{#1}}
\expandafter\ifx\csname urlstyle\endcsname\relax
  \providecommand{\doi}[1]{doi: #1}\else
  \providecommand{\doi}{doi: \begingroup \urlstyle{rm}\Url}\fi

\bibitem[Agashe et~al.(2025)Agashe, Han, Gan, Yang, Li, and
  Wang]{agashe2025agent}
Agashe, S., Han, J., Gan, S., Yang, J., Li, A., and Wang, X.~E.
\newblock {Agent S}: An open agentic framework that uses computers like a
  human.
\newblock In \emph{International Conference on Learning Representations
  (ICLR)}, 2025.
\newblock URL \url{https://arxiv.org/abs/2410.08164}.

\bibitem[Bai et~al.(2025)Bai, Cai, Chen, Chen, Chen, Cheng, Deng, Ding, Gao,
  Ge, et~al.]{bai2025qwen3}
Bai, S., Cai, Y., Chen, R., Chen, K., Chen, X., Cheng, Z., Deng, L., Ding, W.,
  Gao, C., Ge, C., et~al.
\newblock {Qwen3-VL} technical report, 2025.
\newblock URL \url{https://arxiv.org/abs/2511.21631}.

\bibitem[Bonatti et~al.(2024)Bonatti, Zhao, Bonacci, Dupont, Abdali, Li, Lu,
  Wagle, Koishida, Bucker, Jang, and Hui]{bonatti2024windows}
Bonatti, R., Zhao, D., Bonacci, F., Dupont, D., Abdali, S., Li, Y., Lu, Y.,
  Wagle, J., Koishida, K., Bucker, A., Jang, L., and Hui, Z.
\newblock Windows agent arena: Evaluating multi-modal {OS} agents at scale,
  2024.

\bibitem[Buch et~al.(2022)Buch, Eyzaguirre, Gaidon, Wu, Fei-Fei, and
  Niebles]{buch2022revisiting}
Buch, S., Eyzaguirre, C., Gaidon, A., Wu, J., Fei-Fei, L., and Niebles, J.~C.
\newblock Revisiting the ``video'' in video-language understanding.
\newblock In \emph{Proceedings of the IEEE/CVF Conference on Computer Vision
  and Pattern Recognition (CVPR)}, 2022.

\bibitem[Chen et~al.(2024)Chen, Li, Dong, Zhang, Zang, Chen, Duan, Wang, Qiao,
  Lin, and Zhao]{chen2024are}
Chen, L., Li, J., Dong, X., Zhang, P., Zang, Y., Chen, Z., Duan, H., Wang, J.,
  Qiao, Y., Lin, D., and Zhao, F.
\newblock Are we on the right way for evaluating large vision-language models?
\newblock In \emph{Advances in Neural Information Processing Systems},
  volume~37, pp.\  27056--27087. Curran Associates, Inc., 2024.
\newblock \doi{10.52202/079017-0850}.
\newblock URL
  \url{https://proceedings.neurips.cc/paper_files/paper/2024/hash/2f8ee6a3d766b426d2618e555b5aeb39-Abstract-Conference.html}.

\bibitem[Chen et~al.(2026)Chen, Lu, Xu, Shao, Zhao, Tang, Du, Song, Liu, Yan,
  et~al.]{chen2026knowu}
Chen, T., Lu, Z., Xu, Z., Shao, G., Zhao, S., Tang, F., Du, Y., Song, K., Liu,
  Y., Yan, Y., et~al.
\newblock {KnowU-Bench}: Towards interactive, proactive, and personalized
  mobile agent evaluation, 2026.
\newblock URL \url{https://arxiv.org/abs/2604.08455}.

\bibitem[Choi et~al.(2026)Choi, Ko, Lee, Kim, Song, Jeon, and
  Shin]{choi2026naive}
Choi, S., Ko, M., Lee, H., Kim, K., Song, W., Jeon, C., and Shin, J.
\newblock Naive visual memory is not enough: A failure-mode study of {GUI}
  agents, 2026.
\newblock URL \url{https://arxiv.org/abs/2606.14106}.

\bibitem[Collins et~al.(2022)Collins, Goel, Deng, Luthra, Xu, Gundogdu, Zhang,
  Yago~Vicente, Dideriksen, Arora, Guillaumin, and Malik]{collins2022abo}
Collins, J., Goel, S., Deng, K., Luthra, A., Xu, L., Gundogdu, E., Zhang, X.,
  Yago~Vicente, T.~F., Dideriksen, T., Arora, H., Guillaumin, M., and Malik, J.
\newblock {ABO}: Dataset and benchmarks for real-world {3D} object
  understanding.
\newblock In \emph{Proceedings of the IEEE/CVF Conference on Computer Vision
  and Pattern Recognition}, pp.\  21126--21136, 2022.

\bibitem[Cui et~al.(2025)Cui, Sun, Lin, Gao, Zhang, Liu, Wang, Zhang, Zhou,
  Liu, et~al.]{cui2025paddleocr}
Cui, C., Sun, T., Lin, M., Gao, T., Zhang, Y., Liu, J., Wang, X., Zhang, Z.,
  Zhou, C., Liu, H., et~al.
\newblock {PaddleOCR} 3.0 technical report, 2025.
\newblock URL \url{https://arxiv.org/abs/2507.05595}.

\bibitem[Deng et~al.(2023)Deng, Gu, Zheng, Chen, Stevens, Wang, Sun, and
  Su]{deng2023mind2web}
Deng, X., Gu, Y., Zheng, B., Chen, S., Stevens, S., Wang, B., Sun, H., and Su,
  Y.
\newblock {Mind2Web}: Towards a generalist agent for the web.
\newblock In \emph{Advances in Neural Information Processing Systems}, 2023.

\bibitem[Faysse et~al.(2025)Faysse, Sibille, Wu, Omrani, Viaud, Hudelot, and
  Colombo]{faysse2025colpali}
Faysse, M., Sibille, H., Wu, T., Omrani, B., Viaud, G., Hudelot, C., and
  Colombo, P.
\newblock {ColPali}: Efficient document retrieval with vision language models.
\newblock In \emph{The Thirteenth International Conference on Learning
  Representations}, 2025.

\bibitem[Fu et~al.(2024)Fu, Hu, Li, Feng, Wang, Lin, Roth, Smith, Ma, and
  Krishna]{fu2024blink}
Fu, X., Hu, Y., Li, B., Feng, Y., Wang, H., Lin, X., Roth, D., Smith, N.~A.,
  Ma, W.-C., and Krishna, R.
\newblock {BLINK}: Multimodal large language models can see but not perceive.
\newblock In \emph{European Conference on Computer Vision (ECCV)}, 2024.
\newblock URL \url{https://arxiv.org/abs/2404.12390}.

\bibitem[Goyal et~al.(2017)Goyal, Khot, Summers-Stay, Batra, and
  Parikh]{goyal2017making}
Goyal, Y., Khot, T., Summers-Stay, D., Batra, D., and Parikh, D.
\newblock Making the {V} in {VQA} matter: Elevating the role of image
  understanding in visual question answering.
\newblock In \emph{Proceedings of the IEEE Conference on Computer Vision and
  Pattern Recognition (CVPR)}, 2017.
\newblock URL
  \url{https://openaccess.thecvf.com/content_cvpr_2017/html/Goyal_Making_the_v_CVPR_2017_paper.html}.

\bibitem[Gu et~al.(2026)Gu, Jiang, Guo, Chi, Wang, Liu, Yu, Chen, and
  Wang]{gu2026beyond}
Gu, L., Jiang, Z., Guo, L., Chi, Z., Wang, Z., Liu, H., Yu, Y., Chen, T.-H.,
  and Wang, Y.
\newblock Beyond the {GUI} paradigm: Do mobile agents need the phone screen?,
  2026.

\bibitem[Guo et~al.(2026{\natexlab{a}})Guo, Jiao, Liu, Pang, Yang,
  et~al.]{guo2026seeing}
Guo, M., Jiao, Q., Liu, X., Pang, J., Yang, R., et~al.
\newblock Seeing, maintaining, and learning: The evolution of multimodal agent
  memory, 2026{\natexlab{a}}.

\bibitem[Guo et~al.(2026{\natexlab{b}})Guo, Jiao, Shi, Quan, Zhang, Li, Che,
  Xu, Liu, Liu, et~al.]{guo2026memeye}
Guo, M., Jiao, Q., Shi, Z., Quan, Y., Zhang, B., Li, D., Che, L., Xu, W., Liu,
  S., Liu, Z., et~al.
\newblock {MemEye}: A visual-centric evaluation framework for multimodal agent
  memory, 2026{\natexlab{b}}.
\newblock URL \url{https://arxiv.org/abs/2605.15128}.

\bibitem[Gururangan et~al.(2018)Gururangan, Swayamdipta, Levy, Schwartz,
  Bowman, and Smith]{gururangan2018annotation}
Gururangan, S., Swayamdipta, S., Levy, O., Schwartz, R., Bowman, S.~R., and
  Smith, N.~A.
\newblock Annotation artifacts in natural language inference data.
\newblock In \emph{Proceedings of the 2018 Conference of the {N}orth {A}merican
  Chapter of the {A}ssociation for {C}omputational {L}inguistics: Human
  Language Technologies, Volume 2 (Short Papers)}, pp.\  107--112, New Orleans,
  Louisiana, 2018. Association for Computational Linguistics.
\newblock \doi{10.18653/v1/N18-2017}.
\newblock URL \url{https://aclanthology.org/N18-2017/}.

\bibitem[He et~al.(2024)He, Yao, Ma, Yu, Dai, Zhang, Lan, and
  Yu]{he2024webvoyager}
He, H., Yao, W., Ma, K., Yu, W., Dai, Y., Zhang, H., Lan, Z., and Yu, D.
\newblock {WebVoyager}: Building an end-to-end web agent with large multimodal
  models.
\newblock In \emph{Proceedings of the 62nd Annual Meeting of the Association
  for Computational Linguistics}, 2024.

\bibitem[Heer \& Stone(2012)Heer and Stone]{heer2012color}
Heer, J. and Stone, M.
\newblock Color naming models for color selection, image editing and palette
  design.
\newblock In \emph{Proceedings of the SIGCHI Conference on Human Factors in
  Computing Systems}, pp.\  1007--1016, 2012.

\bibitem[Koh et~al.(2024)Koh, Lo, Jang, Duvvur, Lim, Huang, Neubig, Zhou,
  Salakhutdinov, and Fried]{koh2024visualwebarena}
Koh, J.~Y., Lo, R., Jang, L., Duvvur, V., Lim, M., Huang, P.-Y., Neubig, G.,
  Zhou, S., Salakhutdinov, R., and Fried, D.
\newblock {VisualWebArena}: Evaluating multimodal agents on realistic visual
  web tasks.
\newblock In \emph{Proceedings of the 62nd Annual Meeting of the {A}ssociation
  for {C}omputational {L}inguistics (Volume 1: Long Papers)}, pp.\  881--905,
  Bangkok, Thailand, 2024. Association for Computational Linguistics.
\newblock \doi{10.18653/v1/2024.acl-long.50}.
\newblock URL \url{https://aclanthology.org/2024.acl-long.50/}.

\bibitem[Kong et~al.(2026)Kong, Zhang, Yang, Gao, Liu, Tong, Cai, Zhou, Zhang,
  Chen, Liu, Hoi, and Wang]{kong2026mobileworld}
Kong, Q., Zhang, X., Yang, Z., Gao, N., Liu, C., Tong, P., Cai, C., Zhou, H.,
  Zhang, J., Chen, L., Liu, Z., Hoi, S., and Wang, Y.
\newblock {MobileWorld}: Benchmarking autonomous mobile agents in agent-user
  interactive and {MCP}-augmented environments.
\newblock In \emph{Proceedings of the 64th Annual Meeting of the Association
  for Computational Linguistics}, 2026.
\newblock URL \url{https://arxiv.org/abs/2512.19432}.

\bibitem[Lee et~al.(2023)Lee, Joshi, Turc, Hu, Liu, Eisenschlos, Khandelwal,
  Shaw, Chang, and Toutanova]{lee2023pix2struct}
Lee, K., Joshi, M., Turc, I.~R., Hu, H., Liu, F., Eisenschlos, J.~M.,
  Khandelwal, U., Shaw, P., Chang, M.-W., and Toutanova, K.
\newblock {Pix2Struct}: Screenshot parsing as pretraining for visual language
  understanding.
\newblock In \emph{Proceedings of the 40th International Conference on Machine
  Learning}, 2023.

\bibitem[Liu et~al.(2026{\natexlab{a}})Liu, Chen, Zhou, Zhang, Kong, Tong,
  Wang, Yu, Hoi, and Wang]{liu2026what}
Liu, C., Chen, L., Zhou, H., Zhang, X., Kong, Q., Tong, P., Wang, W., Yu, X.,
  Hoi, S., and Wang, Y.
\newblock What memory do {GUI} agents really need? from passive records to
  active task-driving states, 2026{\natexlab{a}}.
\newblock URL \url{https://arxiv.org/abs/2606.31612}.

\bibitem[Liu et~al.(2026{\natexlab{b}})Liu, Zhao, Liang, Luo, Tang, Chai, Lin,
  Xiao, Wang, Chen, Lu, Wu, Wang, Liu, and Liu]{liu2026memgui}
Liu, G., Zhao, P., Liang, Y., Luo, Q., Tang, S., Chai, Y., Lin, W., Xiao, H.,
  Wang, W., Chen, S., Lu, Z., Wu, G., Wang, H., Liu, L., and Liu, Y.
\newblock {MemGUI-Bench}: Benchmarking memory of mobile {GUI} agents in dynamic
  environments.
\newblock In \emph{Proceedings of the ACM International Conference on
  Multimedia (ACM MM)}, 2026{\natexlab{b}}.
\newblock URL \url{https://arxiv.org/abs/2602.06075}.

\bibitem[Liu et~al.(2026{\natexlab{c}})Liu, Lu, Tang, Qiu, Du, Chen, Chen,
  Jiang, Xu, Shu, Zhang, Lu, Xiao, Zhuang, and Shen]{liu2026memu}
Liu, Y., Lu, Z., Tang, F., Qiu, Y., Du, Y., Chen, T., Chen, B., Jiang, T., Xu,
  W., Shu, Y., Zhang, W., Lu, W., Xiao, J., Zhuang, Y., and Shen, Y.
\newblock {MemU-Bench}: Benchmarking {GUI} agents on long-horizon user
  interactions, 2026{\natexlab{c}}.
\newblock URL \url{https://arxiv.org/abs/2611.00191}.

\bibitem[Liu et~al.(2025)Liu, Li, Zhao, Gao, Li, and Wen]{liu2025palui}
Liu, Z., Li, J., Zhao, W.~X., Gao, D., Li, Y., and Wen, J.-r.
\newblock {PAL-UI}: Planning with active look-back for vision-based {GUI}
  agents, 2025.

\bibitem[Lu et~al.(2024)Lu, Yang, Shen, and Awadallah]{lu2024omniparser}
Lu, Y., Yang, J., Shen, Y., and Awadallah, A.
\newblock {OmniParser} for pure vision based {GUI} agent.
\newblock arXiv preprint arXiv:2408.00203, 2024.

\bibitem[Oquab et~al.(2024)Oquab, Darcet, Moutakanni, Vo, Szafraniec, Khalidov,
  Fernandez, Haziza, Massa, El-Nouby, et~al.]{oquab2024dinov2}
Oquab, M., Darcet, T., Moutakanni, T., Vo, H., Szafraniec, M., Khalidov, V.,
  Fernandez, P., Haziza, D., Massa, F., El-Nouby, A., et~al.
\newblock {DINOv2}: Learning robust visual features without supervision.
\newblock \emph{Transactions on Machine Learning Research}, 2024.

\bibitem[Poliak et~al.(2018)Poliak, Naradowsky, Haldar, Rudinger, and
  Van~Durme]{poliak2018hypothesis}
Poliak, A., Naradowsky, J., Haldar, A., Rudinger, R., and Van~Durme, B.
\newblock Hypothesis only baselines in natural language inference.
\newblock In \emph{Proceedings of the Seventh Joint Conference on Lexical and
  Computational Semantics}, pp.\  180--191, New Orleans, Louisiana, 2018.
  Association for Computational Linguistics.
\newblock \doi{10.18653/v1/S18-2023}.
\newblock URL \url{https://aclanthology.org/S18-2023/}.

\bibitem[{RapidAI Team}(2021)]{rapidai2021rapid}
{RapidAI Team}.
\newblock {Rapid OCR}: {OCR} toolbox.
\newblock \url{https://github.com/RapidAI/RapidOCR}, 2021.
\newblock URL \url{https://github.com/RapidAI/RapidOCR}.

\bibitem[Rawles et~al.(2023)Rawles, Li, Rodriguez, Riva, and
  Lillicrap]{rawles2023android}
Rawles, C., Li, A., Rodriguez, D., Riva, O., and Lillicrap, T.
\newblock Android in the wild: A large-scale dataset for android device
  control.
\newblock In \emph{Advances in Neural Information Processing Systems, Datasets
  and Benchmarks Track}, 2023.

\bibitem[Rawles et~al.(2025)Rawles, Clinckemaillie, Chang, Waltz, Lau, Fair,
  Li, Bishop, Li, Campbell-Ajala, Toyama, Berry, Tyamagundlu, Lillicrap, and
  Riva]{rawles2025androidworld}
Rawles, C., Clinckemaillie, S., Chang, Y., Waltz, J., Lau, G., Fair, M., Li,
  A., Bishop, W., Li, W., Campbell-Ajala, F., Toyama, D., Berry, R.,
  Tyamagundlu, D., Lillicrap, T., and Riva, O.
\newblock {AndroidWorld}: A dynamic benchmarking environment for autonomous
  agents.
\newblock In \emph{International Conference on Learning Representations
  (ICLR)}, 2025.
\newblock URL
  \url{https://proceedings.iclr.cc/paper_files/paper/2025/hash/01a83bc2f2732a58e6aa731e659e7101-Abstract-Conference.html}.

\bibitem[Roh et~al.(2026)Roh, Park, Kim, Jang, and Kang]{roh2026learning}
Roh, T., Park, S., Kim, G., Jang, W., and Kang, J.
\newblock Learning how to remember: Memory modality selection for {GUI} agents,
  2026.
\newblock URL \url{https://arxiv.org/abs/2610.17928}.

\bibitem[Shi et~al.(2026)Shi, Li, Zhang, Dongfang, Wu, Tao, Yan, Qin, Liu, Lin,
  et~al.]{shi2026androtmem}
Shi, Y., Li, J., Zhang, L., Dongfang, Z., Wu, B., Tao, S., Yan, Y., Qin, C.,
  Liu, W., Lin, Z., et~al.
\newblock {AndroTMem}: From interaction trajectories to anchored memory in
  long-horizon {GUI} agents, 2026.
\newblock URL \url{https://arxiv.org/abs/2603.18429}.

\bibitem[Song et~al.(2024)Song, Chen, Chen, Yu, Wan, and
  Wang]{song2024milebench}
Song, D., Chen, S., Chen, G.~H., Yu, F., Wan, X., and Wang, B.
\newblock {MileBench}: Benchmarking {MLLMs} in long context.
\newblock In \emph{Conference on Language Modeling (COLM)}, 2024.
\newblock URL \url{https://arxiv.org/abs/2404.18532}.

\bibitem[Tang et~al.(2026)Tang, Shang, Xu, and Singh]{tang2026dmv}
Tang, Y., Shang, C., Xu, R., and Singh, N.
\newblock {DMV-Bench}: Diagnosing long-horizon multimodal agents' visual memory
  with incidental cue injection.
\newblock In \emph{Proceedings of the 2026 Conference on Empirical Methods in
  Natural Language Processing}, 2026.
\newblock URL \url{https://arxiv.org/abs/2606.27499}.

\bibitem[Thomason et~al.(2019)Thomason, Gordon, and Bisk]{thomason2019shifting}
Thomason, J., Gordon, D., and Bisk, Y.
\newblock Shifting the baseline: Single modality performance on visual
  navigation \& {QA}.
\newblock In \emph{Proceedings of the 2019 Conference of the North American
  Chapter of the Association for Computational Linguistics: Human Language
  Technologies}, pp.\  1977--1983, 2019.

\bibitem[{Venus Team} et~al.(2026){Venus Team}, Cai, Chen, Chen, Chen, Gao, Gu,
  Guo, Hu, Jiang, et~al.]{venusteam2026ui}
{Venus Team}, Cai, Z., Chen, H., Chen, J., Chen, W., Gao, C., Gu, Z., Guo, Y.,
  Hu, Y., Jiang, J., et~al.
\newblock {UI-Venus-2} technical report, 2026.
\newblock URL \url{https://arxiv.org/abs/2609.00028}.

\bibitem[Wang et~al.(2024{\natexlab{a}})Wang, Xu, Jia, Zhang, Yan, Shen, Zhang,
  Huang, and Sang]{wang2024mobile}
Wang, J., Xu, H., Jia, H., Zhang, X., Yan, M., Shen, W., Zhang, J., Huang, F.,
  and Sang, J.
\newblock {Mobile-Agent-v2}: Mobile device operation assistant with effective
  navigation via multi-agent collaboration.
\newblock In \emph{Advances in Neural Information Processing Systems},
  2024{\natexlab{a}}.
\newblock URL \url{https://arxiv.org/abs/2406.01014}.

\bibitem[Wang et~al.(2026{\natexlab{a}})Wang, Xu, Zhang, Zhu, Yan, Ye, and
  Sang]{wang2026stamp}
Wang, J., Xu, H., Zhang, X., Zhu, Z., Yan, M., Ye, J., and Sang, J.
\newblock {STAMP}: Training explicit memory for mobile {GUI} agents in
  controllable and scalable virtual environments, 2026{\natexlab{a}}.
\newblock URL \url{https://arxiv.org/abs/2605.29324}.

\bibitem[Wang et~al.(2026{\natexlab{b}})Wang, Sun, Zhao, Li, Shi, Lin, Zhong,
  Cheng, Jiang, Gu, and Hoi]{wang2026recall}
Wang, Q., Sun, W., Zhao, J., Li, K., Shi, J., Lin, X., Zhong, Y., Cheng, Z.,
  Jiang, Z., Gu, Q., and Hoi, S.
\newblock Recall or recheck? evaluating memory-augmented agents in evolving
  mobile environments, 2026{\natexlab{b}}.
\newblock URL \url{https://arxiv.org/abs/2611.37136}.

\bibitem[Wang et~al.(2024{\natexlab{b}})Wang, Zhang, Ren, Duan, Li, Liu, Hu,
  Chen, Zhang, Lu, et~al.]{wang2024needle}
Wang, W., Zhang, S., Ren, Y., Duan, Y., Li, T., Liu, S., Hu, M., Chen, Z.,
  Zhang, K., Lu, L., et~al.
\newblock Needle in a multimodal haystack.
\newblock In \emph{Advances in Neural Information Processing Systems (NeurIPS),
  Datasets and Benchmarks Track}, 2024{\natexlab{b}}.
\newblock URL \url{https://arxiv.org/abs/2406.07230}.

\bibitem[Wang et~al.(2025)Wang, Gao, Gu, Pu, Cui, Wei, Liu, Jing, Ye, Shao,
  et~al.]{wang2025internvl35}
Wang, W., Gao, Z., Gu, L., Pu, H., Cui, L., Wei, X., Liu, Z., Jing, L., Ye, S.,
  Shao, J., et~al.
\newblock {InternVL3.5}: Advancing open-source multimodal models in
  versatility, reasoning, and efficiency, 2025.
\newblock URL \url{https://arxiv.org/abs/2508.18265}.

\bibitem[Wu et~al.(2025)Wu, Biamby, Quenum, Gupta, Gonzalez, Darrell, and
  Chan]{wu2025visual}
Wu, T.-H., Biamby, G., Quenum, J., Gupta, R., Gonzalez, J.~E., Darrell, T., and
  Chan, D.~M.
\newblock Visual haystacks: A vision-centric needle-in-a-haystack benchmark.
\newblock In \emph{International Conference on Learning Representations
  (ICLR)}, 2025.
\newblock URL \url{https://arxiv.org/abs/2407.13766}.

\bibitem[Xie et~al.(2024)Xie, Zhang, Chen, Li, Zhao, Cao, Hua, Cheng, Shin,
  Lei, et~al.]{xie2024osworld}
Xie, T., Zhang, D., Chen, J., Li, X., Zhao, S., Cao, R., Hua, T.~J., Cheng, Z.,
  Shin, D., Lei, F., et~al.
\newblock {OSWorld}: Benchmarking multimodal agents for open-ended tasks in
  real computer environments.
\newblock In \emph{Advances in Neural Information Processing Systems},
  volume~37, pp.\  52040--52094, 2024.
\newblock \doi{10.52202/079017-1650}.
\newblock URL
  \url{https://papers.nips.cc/paper_files/paper/2024/hash/5d413e48f84dc61244b6be550f1cd8f5-Abstract-Datasets_and_Benchmarks_Track.html}.

\bibitem[Xu et~al.(2026)Xu, Zhang, Liu, Wang, Zhu, Zhou, Hu, Gao, Cao, Wang,
  et~al.]{xu2026mobile}
Xu, H., Zhang, X., Liu, H., Wang, J., Zhu, Z., Zhou, S., Hu, X., Gao, F., Cao,
  J., Wang, Z., et~al.
\newblock {Mobile-Agent-v3.5}: Multi-platform fundamental {GUI} agents, 2026.
\newblock URL \url{https://arxiv.org/abs/2602.16855}.

\bibitem[Xu et~al.(2025)Xu, Liu, Sun, Cheng, Yu, Lai, Zhang, Zhang, Tang, and
  Dong]{xu2025androidlab}
Xu, Y., Liu, X., Sun, X., Cheng, S., Yu, H., Lai, H., Zhang, S., Zhang, D.,
  Tang, J., and Dong, Y.
\newblock {AndroidLab}: Training and systematic benchmarking of android
  autonomous agents.
\newblock In \emph{Proceedings of the 63rd Annual Meeting of the Association
  for Computational Linguistics}, 2025.

\bibitem[Xue et~al.(2025)Xue, Qi, Shi, Song, Gou, Song, Sun, and
  Su]{xue2025illusion}
Xue, T., Qi, W., Shi, T., Song, C.~H., Gou, B., Song, D., Sun, H., and Su, Y.
\newblock An illusion of progress? assessing the current state of web agents,
  2025.

\bibitem[Yu et~al.(2025)Yu, Tang, Xu, Cui, Ran, Yan, Liu, Wang, Han, Liu, and
  Sun]{yu2025visrag}
Yu, S., Tang, C., Xu, B., Cui, J., Ran, J., Yan, Y., Liu, Z., Wang, S., Han,
  X., Liu, Z., and Sun, M.
\newblock {VisRAG}: Vision-based retrieval-augmented generation on
  multi-modality documents.
\newblock In \emph{The Thirteenth International Conference on Learning
  Representations}, 2025.

\bibitem[Yuan et~al.(2026)Yuan, Zhou, Xiong, Wu, Sun, Song, Cui, Wang, Wu, Li,
  et~al.]{yuan2026osworld}
Yuan, M., Zhou, Z., Xiong, X., Wu, W., Sun, J., Song, J., Cui, K., Wang, B.,
  Wu, H., Li, Y., et~al.
\newblock {OSWorld} 2.0: Benchmarking computer use agents on long-horizon
  real-world tasks, 2026.
\newblock URL \url{https://arxiv.org/abs/2606.29537}.

\bibitem[Zeng et~al.(2023)Zeng, Attarian, Ichter, Choromanski, Wong, Welker,
  Tombari, Purohit, Ryoo, Sindhwani, Lee, Vanhoucke, and
  Florence]{zeng2023socratic}
Zeng, A., Attarian, M., Ichter, B., Choromanski, K.~M., Wong, A., Welker, S.,
  Tombari, F., Purohit, A., Ryoo, M.~S., Sindhwani, V., Lee, J., Vanhoucke, V.,
  and Florence, P.
\newblock Socratic models: Composing zero-shot multimodal reasoning with
  language.
\newblock In \emph{The Eleventh International Conference on Learning
  Representations}, 2023.

\bibitem[Zeng et~al.(2026)Zeng, Hua, Zou, Cai, Feris, and
  Luo]{zeng2026mementogui}
Zeng, Z., Hua, H., Zou, B., Cai, M., Feris, R., and Luo, J.
\newblock {MementoGUI}: Learning agentic multimodal memory control for
  long-horizon {GUI} agents, 2026.
\newblock URL \url{https://arxiv.org/abs/2605.18652}.

\bibitem[Zhang et~al.(2024)Zhang, Lu, Islam, Wang, Yu, Bansal, and
  Bertasius]{zhang2024simple}
Zhang, C., Lu, T., Islam, M.~M., Wang, Z., Yu, S., Bansal, M., and Bertasius,
  G.
\newblock A simple {LLM} framework for long-range video question-answering.
\newblock In \emph{Proceedings of the 2024 Conference on Empirical Methods in
  Natural Language Processing}, 2024.

\bibitem[Zhou et~al.(2024)Zhou, Xu, Zhu, Zhou, Lo, Sridhar, Cheng, Ou, Bisk,
  Fried, Alon, and Neubig]{zhou2024webarena}
Zhou, S., Xu, F.~F., Zhu, H., Zhou, X., Lo, R., Sridhar, A., Cheng, X., Ou, T.,
  Bisk, Y., Fried, D., Alon, U., and Neubig, G.
\newblock {WebArena}: A realistic web environment for building autonomous
  agents.
\newblock In \emph{International Conference on Learning Representations
  (ICLR)}, 2024.

\end{thebibliography}
\bibliographystyle{icml2027}

\clearpage
\appendix
\onecolumn
\makeatletter
\setlength{\@fptop}{0pt}
\makeatother
\section*{Appendix guide}

\begin{itemize}
  \item Appendix~\ref{app:rule}, \emph{the rule and key terms}: boundaries of the pixel-necessity rule of Section~\ref{sec:rule}, and Table~\ref{tab:arms}, which defines the terms used throughout.
  \item Appendix~\ref{app:suite}, \emph{the paired suite}: rendering, the options of every template in Figure~\ref{fig:templates}, calibration, the real-photo templates, the positive controls, the live emulator episodes and all suite results of Section~\ref{sec:suite}.
  \item Appendix~\ref{app:audit}, \emph{the benchmark audit}: benchmark selection, annotators and their agreement, blind controls, the human check, adjudication and revisit cost, for Section~\ref{sec:audit}.
  \item Appendix~\ref{app:memu}, \emph{the MemU-Bench replay}: all five candidates and the five text items of Section~\ref{sec:memu}.
  \item Appendix~\ref{app:replay}, \emph{the AndroTMem replay}: protocol, per-model contrasts, masked decision screens and robustness checks for Section~\ref{sec:androtmem}.
  \item Appendix~\ref{app:published}, \emph{published memory methods}: DualMem retrieval, its coverage and the analyses behind Sections~\ref{sec:published} and~\ref{sec:rankings}.
  \item Appendix~\ref{app:dmv}, \emph{DMV-Bench}: the protocol of the check cited in Section~\ref{sec:related}.
  \item Appendix~\ref{app:prompts}, \emph{prompts and audit rubric}: the verbatim core text of the four text records and of the rubric.
  \item Appendix~\ref{app:compute}, \emph{models and compute}: models, GPU-hours and the roles of the two frontier models.
\end{itemize}

\ifarxiv We will release\else The supplementary material holds\fi{} the final labels of all 5,152 audited tasks keyed to pinned upstream revisions, scripts that rebuild their text, both annotators' raw labels, the suite generator, the replay, scoring and live emulator code, the frontier models' records, and the result files and scripts that regenerate Tables~\ref{tab:audit} to~\ref{tab:suiterecords}, Figures~\ref{fig:reversal}, \ref{fig:replay} and~\ref{fig:dualmem} and 23 of the 29 appendix tables.
\ifarxiv The release\else It\fi{} omits third-party benchmark content and the three gated benchmarks' item descriptions.

\section{The pixel-necessity rule and key terms}
\label{app:rule}

This appendix adds the boundaries that Section~\ref{sec:rule} leaves implicit, and Table~\ref{tab:arms} defines the key terms.

\begin{table}[h]
  \centering
  \small
  \renewcommand{\arraystretch}{1.12}
  \caption{Key terms used in Sections 1 to 6. Replay labels use two-sided 90\% intervals, giving one-sided 95\% bounds, at a 5-point margin.}
  \label{tab:arms}
  \begin{tabularx}{\textwidth}{@{}>{\raggedright\arraybackslash}p{0.25\textwidth}>{\raggedright\arraybackslash}X@{}}
    \toprule
    Term & Definition \\
    \midrule
    \multicolumn{2}{@{}l}{\emph{Rule, audit and labels}} \\
    Carried item & Information first shown on an earlier screen and used after that screen is gone \\
    Delayed reveal & The item is neither named nor described before it appears \\
    Candidate & Task whose carried item is visual or mixed and unrecoverable \\
    Strict, relaxed threshold & Condition (2) as stated; or counting revisits beyond one extra action as unrecoverable \\
    Task-blind caption & Caption of a screen written without the task \\
    Task-aware note & Note written knowing the task \\
    Fair text record & On-sight OCR or task-blind caption; a task-aware note only if the item is named or described in advance \\
    Seeing, reading & Keeping screen pixels; keeping text written from them, appearance descriptions included \\
    Writer, reader & The model that writes a record; the model that answers from it \\
    Suffices for decision & Lower bounds: trails pixels by under 5 points and beats no history by over 5 \\
    Pixel advantage & Lower bound of pixels minus each fair record exceeds 5 points \\
    Text sufficient & Some fair record's lower bounds lie above $-5$ points against pixels and above 5 points against no history \\
    Unresolved & An item meeting none of the labels \\
    Memory independent & Screenshot and OCR both within $\pm 5$ points of no history, whose lower bound exceeds 50\% \\
    Three replay protocols & Single-reference, MemU-Bench history and suite episode replay \\
    Nameability level, gap & How easily the options' differences are named; how many screens back the source lies \\
    \addlinespace
    \multicolumn{2}{@{}l}{\emph{AndroTMem replay and retrieval}} \\
    Decision, source & Step that needs an earlier screen; the step annotated as needed \\
    Neighbour & Non-source step one or two steps from the source, outside the decision's last two steps \\
    Other trajectory & Screen of another trajectory family \\
    No history & No earlier or retrieved screens; AndroTMem keeps the last three actions \\
    Answer string & Typed value or pressed element's text, two or more characters \\
    Dependency in words & Oracle text naming the needed state and why it matters \\
    Format & Screenshot, OCR, caption or note; single-reference captions are written for the source only \\
    Source effect & Source minus neighbour, in the same format \\
    Source-specific part & (OCR $-$ screenshot) at the source minus the same at the neighbour; negative when OCR loses more at the source \\
    Trajectory context & What the decision's own earlier screens show beyond the carried item \\
    OCR non-inferiority & 90\% lower bound of OCR minus pixels above $-5$ points \\
    Retrieval pool & Earlier screens ranked by DualMem \\
    DualMem-img, -cap, -OCR & Up to five retrieved screens as screenshots, captions or OCR text \\
    Grey images & Uniform mid-grey screens matching the retrieved screens' size and token count \\
    Three \mbox{8B--9B} models & GUI-Owl-1.5, UI-Venus-2 and Qwen3-VL-8B \\
    Four open models & The three \mbox{8B--9B} models plus Qwen3-VL-32B \\
    \bottomrule
  \end{tabularx}
\end{table}

\paragraph{Boundaries.}
A carried item excludes information that never passes through a screen, such as tool returns, simulated user replies and evaluator metadata, and information the environment keeps for the agent, such as the clipboard or a screenshot saved to the gallery and picked as the newest one.
Without a pointer, an item is unrecoverable when finding it again would mean checking possible matches one by one beyond the remaining step budget, or when the source state no longer exists.
An item has a delayed reveal unless the literal instruction names it or describes it well enough to recognize when it appears, conditional instructions such as ``if you see a red label, remember it'' included; every MemU-Bench task has at least one delayed item, because its history is recorded before the request is issued.

\paragraph{Memory independence.}
An item is memory independent when the intervals of screenshot and OCR minus no history both lie within $\pm 5$ points and the lower bound of no history is above 50\%.

\paragraph{Margin.}
The one pixel-advantage label of Table~\ref{tab:memu} does not depend on the 5-point margin.
At a 3-point margin all labels stay the same.
At 10 points the dress photo keeps its pixel advantage, and two items unresolved at 5 points become text sufficient: the last receipt, without app names, and the games item.

\clearpage
\section{Paired suite details}
\label{app:suite}

\begin{figure}[h]
  \centering
  \includegraphics[width=\textwidth]{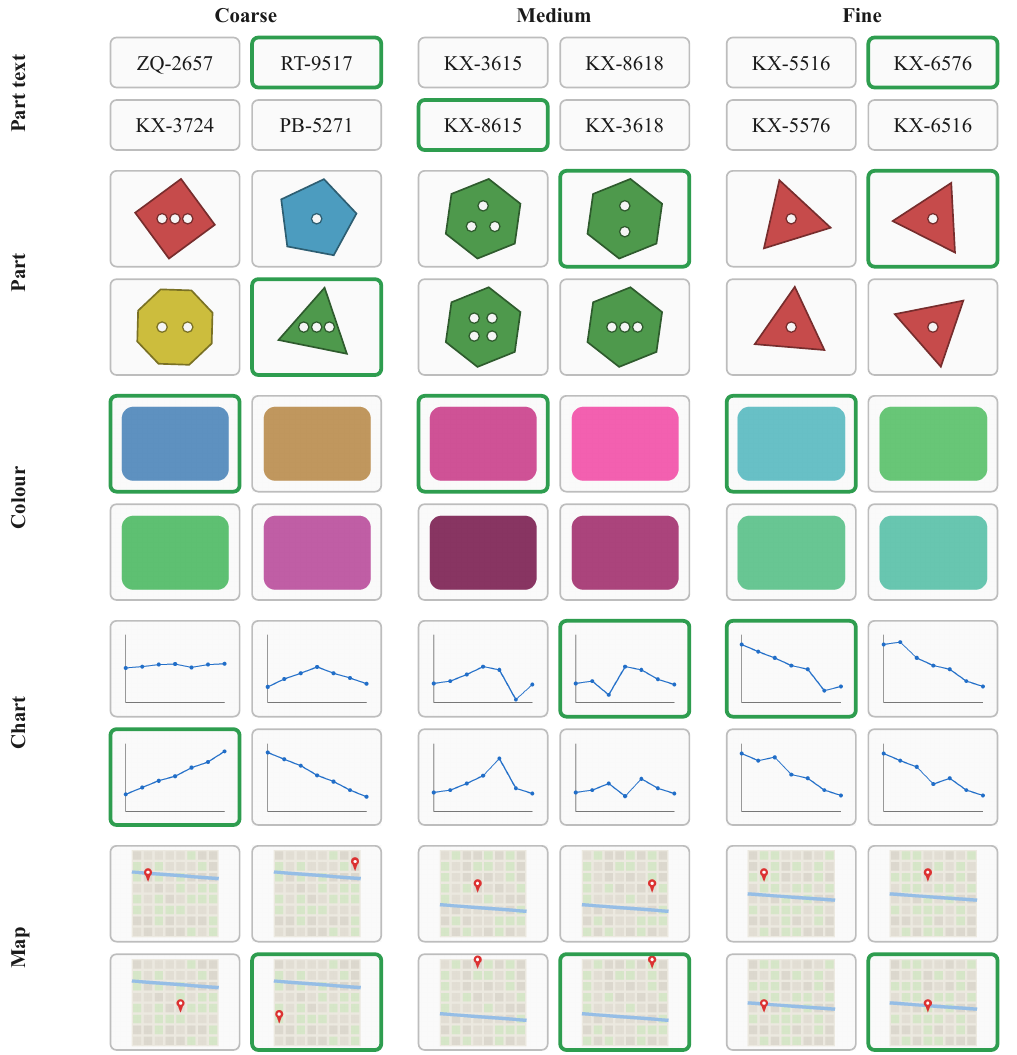}
  \caption{Options of the four templates at the three levels, drawn by the suite's renderer for seed 1000; green frames the answer, which the source screen showed once. Part codes differ entirely at coarse and in one or two characters at medium and fine; part shapes differ in shape and colour at coarse, hole layout at medium and rotation at fine. The calibration rule excludes the map template from the main analysis.}
  \label{fig:templates}
\end{figure}

The paired suite asks each memory question twice, once about a text item and once about a visual item, at three levels of nameability.
Figure~\ref{fig:templates} shows the options of all four templates.

\subsection{Protocol and setup}

\paragraph{Rendering.}
Screens are 720 by 1,600 pixels with a status bar, an app bar naming the app and screen title, and a navigation bar.
Visual items are drawn procedurally: polygons with hole patterns, rounded colour swatches, seven-point line charts and pins on a block map; text items show a part code, colour code, value table or street address on a card.
Pixel memories receive screens resized to a longer side of 1,280 pixels, while OCR and captions use the originals.
The 400 fillers are a seeded sample of MemU-Bench history screenshots; across the four templates, gaps of 2, 8 and 24 give 864 episodes.

\paragraph{Options.}
Coarse options differ in shape, colour or trend direction; medium options differ in one discrete property such as hole layout or a lightness step; fine options differ in one small continuous property such as a rotation or a hue shift.
The answer position is drawn uniformly over the four positions, and the four options are built symmetrically around a hidden base so no option stands out as central; picking the option nearest to the other three therefore matches the answer only at chance, between 24\% and 27\% per level.
Each version draws its own answer position and fillers.

\paragraph{Calibration.}
Difference sizes are set with only the source screen as memory: the medium level takes the smallest difference at which the three \mbox{8B--9B} models still reach 90\%, the fine level takes the smallest difference at which they reach 75\%, and when no tried size reaches the target, the largest size tried is used.
A template enters the main analysis once its coarse level reaches 80\%.
With 12 instances per template, version and level, the part, colour and chart templates give 216 items; the map template misses the 80\% coarse-level bar because the models compare pin positions poorly.
Table~\ref{tab:calib} gives every size tried, and Table~\ref{tab:map} reports the excluded map template.
On the colour template, a model-free measure checks how often a simulated listener given one human colour name for the target \citep{heer2012color} picks it among the four options, reaching 92.5\% accuracy on the 12 coarse option sets, 39.8\% on the medium ones and 45.8\% on the fine ones, against 25\% chance.

\begin{table}[h]
  \centering
  \small
  \setlength{\tabcolsep}{3pt}
  \caption{Calibration, three \mbox{8B--9B} models: \% accuracy with only the source screen or no history, per difference in degrees, colour fractions, chart units or map blocks, blank if discrete; $\ast$ marks the sizes used in the main analysis.}
  \label{tab:calib}
  \begin{tabular}{@{}llccc@{}}
\toprule
Template & Level & Difference & Source & No history \\
\midrule
Part & Coarse &  & 100 & 33 \\
Part & Medium &  & 100 & 35 \\
Part & Fine & 10 & 52 & 10 \\
Part & Fine & 16 & 60 & 15 \\
Part & Fine & 22$\ast$ & 54 & 17 \\
Colour & Coarse &  & 100 & 23 \\
Colour & Medium & 0.06 & 56 & 23 \\
Colour & Medium & 0.1 & 65 & 17 \\
Colour & Medium & 0.14$\ast$ & 67 & 19 \\
Colour & Fine & 0.03 & 69 & 15 \\
Colour & Fine & 0.05$\ast$ & 90 & 19 \\
Colour & Fine & 0.08 & 96 & 19 \\
Chart & Coarse &  & 100 & 31 \\
Chart & Medium & 15 & 73 & 17 \\
Chart & Medium & 22 & 77 & 25 \\
Chart & Medium & 30$\ast$ & 85 & 21 \\
Chart & Fine & 6 & 44 & 19 \\
Chart & Fine & 10 & 62 & 25 \\
Chart & Fine & 14$\ast$ & 79 & 17 \\
Map & Coarse &  & 56 & 40 \\
Map & Medium & 2 & 38 & 31 \\
Map & Medium & 3$\ast$ & 44 & 25 \\
Map & Fine & 1 & 35 & 33 \\
Map & Fine & 2$\ast$ & 35 & 19 \\
\bottomrule
\end{tabular}

\end{table}

\begin{table*}[t]
  \centering
  \small
  \setlength{\tabcolsep}{4pt}
  \caption{The map template, excluded from the main analysis by the calibration rule. Accuracy in percent, pooled over the three \mbox{8B--9B} models, sources 8 or 24 screens back, for text and visual items at each level.}
  \label{tab:map}
  \begin{tabular}{lcccccc}
\toprule
Accuracy $\uparrow$ & \multicolumn{3}{c}{Text evidence} & \multicolumn{3}{c}{Visual evidence} \\
\cmidrule(lr){2-4}\cmidrule(lr){5-7}
Memory & Coarse & Medium & Fine & Coarse & Medium & Fine \\
\midrule
No history & 19 & 11 & 36 & 19 & 24 & 35 \\
Last 4 screenshots & 14 & 10 & 28 & 28 & 26 & 26 \\
All screenshots & 100 & 100 & 100 & 36 & 50 & 42 \\
All OCR & 100 & 97 & 96 & 29 & 33 & 38 \\
All captions & 100 & 100 & 100 & 31 & 38 & 29 \\
Own task-aware notes & 72 & 68 & 75 & 33 & 40 & 33 \\
Retrieve 3 screenshots & 100 & 100 & 100 & 36 & 60 & 36 \\
Source screenshot only & 100 & 100 & 100 & 43 & 53 & 36 \\
\bottomrule
\end{tabular}

\end{table*}

\paragraph{Single-reference positive control setup.}
Each suite instance becomes one replay decision, 288 in all, of which the 216 from the part, colour and chart templates enter the analysis.
The system prompt and turn structure match the AndroTMem single-reference replay of Appendix~\ref{app:replay}: the reference turn holds either the instance's source screen in one format or, as the unrelated screen, the first filler screen of its history.
The task turn reads ``In the Files app, tap the option that shows the same part as the one on the `Approved sample' screen you saw earlier'' with no action history and the decision screen.

For scoring, the AndroTMem parser of Appendix~\ref{app:replay} reads the action, and a tap counts as correct when it lands inside the answer's cell, which spans the drawn option and its letter.
Off-cell taps and unparseable outputs score zero, putting the no-history baseline below the 25\% chance rate of a random tap on an option.

\paragraph{Frontier protocol.}
Claude Opus 5.5 ran as memoryless subagents that could only open images, without code or pixel measurement, on the 216 source screens of the part, colour and chart templates under neutral file names.
One set wrote a task-aware note per source screen with the note prompt of Appendix~\ref{app:prompts}, averaging 30 words; another wrote a task-blind caption with the replay's caption prompt, averaging 105 words; neither saw the answer options.

Each writing subagent processed one of four batches of 54 source screens, shuffled across templates, versions and levels, writing one record per screen.
Separate subagents then answered each item from the source screenshot, note or caption with the decision screen and question, in shuffled batches of 27 or 54 items without level or template.

\subsection{Extended breakdowns}

\paragraph{Single-reference positive control results.}
Pooled over the three \mbox{8B--9B} models, the source screenshot scores 69, 48 and 26 points above the 25\% chance rate on coarse, medium and fine visual items in Table~\ref{tab:harness}.
These single-reference accuracies run below the \mbox{8B--9B} models' source-screenshot row of Table~\ref{tab:suiterecords}: 51\% against 72\% on fine visual items, and 80 to 85\% against 100\% on text items.
The protocols differ in scoring: single-reference replay scores a tap under AndroTMem's prompt, counting off-option taps and parse failures as wrong, whereas Table~\ref{tab:suite}'s episode replay asks for the letter.

Pooled over the three \mbox{8B--9B} models, source OCR stays within 11 points of no history on visual items, and task-blind captions trail the source screenshot on medium and fine visual items.

Qwen3-VL-32B differs on text items in Table~\ref{tab:harnessmodels}: its OCR trails its screenshot by 19 to 36 points there, while its gain over the unrelated screen is $+53$ to $+97$ points across all items, so OCR matching screenshots on text items, which Section~\ref{sec:control} reports for the pool of the three \mbox{8B--9B} models, fails for Qwen3-VL-32B alone.

\begin{table*}[t]
  \centering
  \small
  \setlength{\tabcolsep}{4pt}
  \caption{Paired suite in single-reference tap replay, three \mbox{8B--9B} models pooled. Accuracy is in \%, and off-option taps score zero; the bottom row gives source minus unrelated screenshot in points, 95\% intervals.}
  \label{tab:harness}
  \begin{tabular}{lcccccc}
\toprule
Accuracy $\uparrow$ & \multicolumn{3}{c}{Text evidence} & \multicolumn{3}{c}{Visual evidence} \\
\cmidrule(lr){2-4}\cmidrule(lr){5-7}
Reference turn & Coarse & Medium & Fine & Coarse & Medium & Fine \\
\midrule
No history & \tcp{9}  & \tcp{11}  & \tcp{11}  & \tcp{14}  & \tcp{16}  & \tcp{14} \\
Source screenshot & \tcp{85}  & \tcp{81}  & \tcp{80}  & \tcp{94}  & \tcp{73}  & \tcp{51} \\
Source OCR & \tcp{86}  & \tcp{75}  & \tcp{83}  & \tcp{19}  & \tcp{26}  & \tcp{18} \\
Source caption & \tcp{83}  & \tcp{79}  & \tcp{81}  & \tcp{79}  & \tcp{45}  & \tcp{31} \\
\midrule
Unrelated screenshot & \tcp{6}  & \tcp{8}  & \tcp{8}  & \tcp{10}  & \tcp{11}  & \tcp{8} \\
Unrelated OCR & \tcp{7}  & \tcp{9}  & \tcp{9}  & \tcp{12}  & \tcp{11}  & \tcp{8} \\
\midrule
Screenshot $-$ unrelated & \tce{$+79$}{\tci{8}} & \tce{$+72$}{\tci{8}} & \tce{$+71$}{\tci{9}} & \tce{$+83$}{\tci{7}} & \tce{$+62$}{\tci{8}} & \tce{$+43$}{\tci{12}} \\
\bottomrule
\end{tabular}

\end{table*}

\paragraph{Frontier positive control.}
GPT-6.2-astra, in the same Codex command line client and setting as its AndroTMem replay in Appendix~\ref{app:replay}, runs the 288 suite decisions of the positive control with the reference screen and task joined into one message.
On the 216 items of the part, colour and chart templates, it taps the correct option on every item from the source screenshot.
With no history it taps once, correctly, and asks for feedback on the other 215 items; with the unrelated screen it asks for feedback on all 216.
With OCR text it answers every text item correctly and 1\% of visual items; with InternVL3.5-8B's task-blind captions it answers 97\% of coarse visual items correctly, along with 44\% of medium and 39\% of fine ones.

\begin{table*}[t]
  \centering
  \small
  \setlength{\tabcolsep}{4pt}
  \caption{Single-reference positive control per model: suite items as AndroTMem-style tap decisions. Tap-accuracy differences, points, no intervals, 36 items per cell from the part, colour and chart templates of the suite.}
  \label{tab:harnessmodels}
  \begin{tabular}{llcccccc}
\toprule
 & & \multicolumn{3}{c}{Text evidence} & \multicolumn{3}{c}{Visual evidence} \\
\cmidrule(lr){3-5}\cmidrule(lr){6-8}
Model & Contrast & Coarse & Medium & Fine & Coarse & Medium & Fine \\
\midrule
GUI-Owl-1.5 & Screenshot $-$ unrelated & $+78$ & $+64$ & $+69$ & $+81$ & $+58$ & $+44$ \\
 & OCR $-$ screenshot & $-11$ & $-14$ & $+11$ & $-78$ & $-36$ & $-31$ \\
UI-Venus-2 & Screenshot $-$ unrelated & $+81$ & $+92$ & $+83$ & $+89$ & $+86$ & $+67$ \\
 & OCR $-$ screenshot & $+8$ & $+3$ & $+6$ & $-81$ & $-64$ & $-56$ \\
Qwen3-VL-8B & Screenshot $-$ unrelated & $+78$ & $+61$ & $+61$ & $+81$ & $+42$ & $+17$ \\
 & OCR $-$ screenshot & $+6$ & $-6$ & $-6$ & $-67$ & $-42$ & $-14$ \\
Qwen3-VL-32B & Screenshot $-$ unrelated & $+97$ & $+81$ & $+75$ & $+78$ & $+83$ & $+53$ \\
 & OCR $-$ screenshot & $-36$ & $-33$ & $-19$ & $-72$ & $-69$ & $-50$ \\
\bottomrule
\end{tabular}

\end{table*}

\paragraph{Notes.}
Open-model notes suffer from missed source screens as well as missing detail.
The note prompt of Appendix~\ref{app:prompts} tells the model which earlier screen will be asked about and what kind of item it shows, asking for at most 60 words per screen. Two problems follow, one about which screens get a note and one about the detail a note keeps:
\begin{itemize}
  \item Two models frequently miss the source screen: GUI-Owl-1.5 and Qwen3-VL-8B write ``nothing relevant'' for 78\% and 55\% of the source screens and UI-Venus-2 for none, while all three write it for 98\% or more of the filler screens.
  \item Written notes still lose visual detail: on coarse visual items a short task-blind phrase such as ``a red pentagon'' names the answer, while on medium visual items task-aware notes gain nine points over task-blind captions yet still trail all screenshots by 37.5 points averaged over the three \mbox{8B--9B} models.
\end{itemize}
Even UI-Venus-2, which notes every source, trails all screenshots by 11 and 21 points on medium and fine visual items.

\paragraph{Retrieval and recency.}
Retrieval works on visual evidence when it returns pixels.
Retrieving three screenshots by caption overlap beats keeping all screenshots on medium and fine visual items, because the source screen's distinctive title lets caption overlap rank it among the three in all 648 episodes and the retrieved screens reach the model as pixels.
Keeping only the last four screenshots answers 99\% of coarse visual items when the source is two screens back, a distance of $g = 2$ excluded from Table~\ref{tab:suite}, and stays at chance when the source is 8 or 24 screens back.

\paragraph{Finer visual items.}
The 96 further items of Table~\ref{tab:frontier} redraw the 48 base suite items of four continuous properties at two smaller differences each, keeping each item's answer position.
Against the regular suite, the tested differences are:
\begin{itemize}
  \item hue shifts of 0.02 and 0.01, against 0.05;
  \item lightness steps of 0.06 and 0.03, against 0.14;
  \item rotations of 8 and 4 degrees, against 22 degrees;
  \item single-point chart bumps of 6 and 3, against 14.
\end{itemize}
Intervals resample these 48 base items.
Claude Opus 5.5 wrote task-aware notes asked for at most 60 words and averaging 42 words, and answered from the source screenshot, its task-blind caption and its task-aware note under the same protocol in batches of 24 or 48 items; Appendix~\ref{app:suiterobust} repeats the comparison with GPT-6.2-astra in independent calls.
Two further caption prompts of Appendix~\ref{app:prompts} test whether task-blind captions alone can carry differences this small:
\begin{itemize}
  \item \emph{Attribute-listing captions} ask for measurable attributes estimated by eye. Two Opus subagents, each taking 48 source screens, wrote one caption per screen without the question or options. These captions average 112 words; answered by two other subagents in batches of 48, they score 98\%, and screenshots trail them by $3.1 \pm 4.2$ points.
  \item \emph{Look-alike captions} drop the list of attributes and ask for a description of what is drawn, as precise as possible. Two further pairs of Opus subagents repeated the procedure in the same batches. Unprompted, these captions give an estimated hex code for every colour, vertex coordinates for every part and the heights of all seven points of every chart; they average 102 words, score 100\%, and screenshots trail them by $5.2 \pm 4.2$ points.
\end{itemize}
Asking for captions that tell look-alikes apart thus closes the 41-point gap without naming any attribute.
Table~\ref{tab:capexamples} quotes both kinds of caption for a colour item and a part item.

\begin{table}[h]
  \centering
  \small
  \renewcommand{\arraystretch}{1.12}
  \setlength{\tabcolsep}{4pt}
  \caption{Claude Opus 5.5 captions of two finer items whose options differ by 0.01 in hue or 8\textdegree{} in rotation. Frames mark the answer, bold estimated values; \cmark: Opus picks the answer from the caption.}
  \label{tab:capexamples}
  \begin{tabular}{@{}l>{\raggedright\arraybackslash}p{0.62\textwidth}c@{}}
    \toprule
    Caption & Verbatim phrases & Pick \\
    \midrule
    \emph{Colour} & \raisebox{-.4\height}{\includegraphics[height=3.2em]{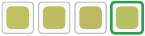}} & \\
    Task-blind & soft, pale yellow-green like light olive & \xmark \\
    Look-alike & light olive-lime \ldots{} about \textbf{\#BAC063}, \ldots{} leaning more yellow than green & \cmark \\
    \midrule
    \emph{Part} & \raisebox{-.4\height}{\includegraphics[height=3.2em]{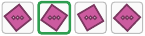}} & \\
    Task-blind & rotated so it looks like a tilted diamond & \xmark \\
    Look-alike & square tilted \textbf{about 35 degrees}, diamond-like but not at 45 \ldots{} Corners near top \textbf{256,276} \ldots{} right \textbf{478,432} & \cmark \\
    \bottomrule
  \end{tabular}
\end{table}

\begin{table*}[t]
  \centering
  \small
  \setlength{\tabcolsep}{4pt}
  \caption{Opus 5.5 on finer items, \% accuracy. Caption: task-blind; Look-alike: told to tell look-alikes apart; Attribute: also to list attributes; Note: task-aware. Suite, Tested: differences, 12 items a row; both: two pooled.}
  \label{tab:frontier}
  \begin{tabular}{lccccccc}
\toprule
Property & Suite & Tested & Screenshot & Caption & Look-alike & Attribute & Note \\
\midrule
Colour, lightness & 0.14 & 0.06 & 100 & 33 & 100 & 100 & 100 \\
Colour, lightness & 0.14 & 0.03 & 83 & 8 & 100 & 92 & 92 \\
\quad both & & & 92 & 21 & 100 & 96 & 96 \\
Colour, hue & 0.05 & 0.02 & 100 & 50 & 100 & 100 & 100 \\
Colour, hue & 0.05 & 0.01 & 75 & 25 & 100 & 92 & 75 \\
\quad both & & & 88 & 38 & 100 & 96 & 88 \\
Part, rotation & 22$^\circ$ & 8$^\circ$ & 100 & 75 & 100 & 100 & 92 \\
Part, rotation & 22$^\circ$ & 4$^\circ$ & 100 & 67 & 100 & 100 & 58 \\
\quad both & & & 100 & 71 & 100 & 100 & 75 \\
Chart, one point & 14 & 6 & 100 & 100 & 100 & 100 & 100 \\
Chart, one point & 14 & 3 & 100 & 75 & 100 & 100 & 100 \\
\quad both & & & 100 & 88 & 100 & 100 & 100 \\
\midrule
All 96 items & & & 95 & 54 & 100 & 98 & 90 \\
\bottomrule
\end{tabular}

\end{table*}

\paragraph{Product photos.}
The same question asked about real photographs shows the same pattern.
These items use the main product photos of printed phone cases, shoes and rugs in Amazon Berkeley Objects \citep{collins2022abo}: the source screen of a shopping app shows one product, and the decision screen shows four products of its category.
In 96 items whose other options are random products or the nearest neighbours of a hidden product in DINOv2-small embedding space \citep{oquab2024dinov2} or in colour layout, every Opus record scores at least 96\%, since real products carry nameable prints, letters, logos and materials.
A variant set takes, per category, the 16 tightest groups of four products in DINOv2 space, mostly one product line in different colours, letters or prints.
Under the protocol above, with every record written and every answer given by memoryless subagents in batches of 24 and 12 items, task-blind captions trail screenshots on the variant set by $14.6 \pm 10.4$ points, look-alike captions by $4.2 \pm 8.4$ and task-aware notes by $2.1 \pm 6.3$ (Table~\ref{tab:photo}).
The remaining misses are plain rugs that differ only in shade or pile within the same staged room, where screenshots still answer 81\% of the 16 rug items and look-alike captions 69\%.
Table~\ref{tab:photocaps} quotes captions of a shoe whose split toe the task-blind caption misses and of a rug set apart only by colour.

\begin{table*}[t]
  \centering
  \small
  \setlength{\tabcolsep}{4pt}
  \caption{Opus 5.5 on product-photo items, \% accuracy, by how the three other options are chosen; columns as in Table~\ref{tab:frontier}. Variants: the four options come from one product line in different colours, letters or prints.}
  \label{tab:photo}
  \begin{tabular}{lccccc}
\toprule
Options & Items & Screenshot & Caption & Look-alike & Note \\
\midrule
Random & 24 & 100 & 100 & 100 & 100 \\
DINOv2 neighbours & 24 & 100 & 96 & 96 & 96 \\
Colour neighbours & 48 & 100 & 98 & 100 & 100 \\
\midrule
Variants, cases & 16 & 100 & 100 & 100 & 100 \\
Variants, shoes & 16 & 100 & 81 & 100 & 100 \\
Variants, rugs & 16 & 81 & 56 & 69 & 75 \\
Variants, all & 48 & 94 & 79 & 90 & 92 \\
\bottomrule
\end{tabular}

\end{table*}

\begin{table}[t]
  \centering
  \small
  \renewcommand{\arraystretch}{1.12}
  \setlength{\tabcolsep}{5pt}
  \caption{Opus 5.5 captions of two product-photo items whose options come from one product line. Frames mark the answer, bold the detail that sets it apart; \cmark: Opus picks the answer. Photos: Amazon Berkeley Objects, CC BY 4.0, credit Amazon.com.}
  \label{tab:photocaps}
  \begin{tabular}{@{}l>{\raggedright\arraybackslash}p{0.62\textwidth}c@{}}
    \toprule
    Caption & Verbatim phrases & Pick \\
    \midrule
    \emph{Shoe} & \raisebox{-.4\height}{\includegraphics[height=5em]{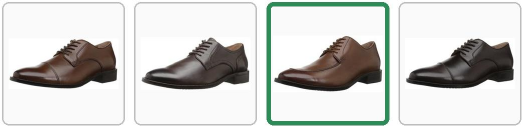}} & \\
    Task-blind & glossy brown leather lace-up dress shoe \ldots{} a stitched seam across the toe & \xmark \\
    Look-alike & a derby with an \textbf{apron split-toe seam} \ldots{} polished cognac/chestnut, with a darker burnished toe & \cmark \\
    \midrule
    \emph{Rug} & \raisebox{-.4\height}{\includegraphics[height=5em]{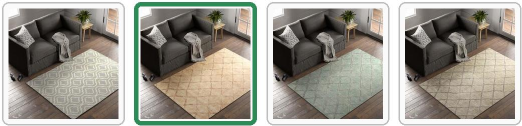}} & \\
    Task-blind & a cream rug with a faded tan diamond lattice pattern & \xmark \\
    Look-alike & cream-beige with \textbf{rust-tan} distressed diamond trellis lines & \cmark \\
    \bottomrule
  \end{tabular}
\end{table}

\paragraph{Screens of 12 products.}
A source screen with one product lets a caption spend every word on the product a later question asks about, while a gallery, cart or search page shows a grid of them.
A dense set therefore keeps each variant item's question, options and answer and replaces its source with a ``Saved items'' grid of 12 products of its category in 3 columns and 4 rows, the answer product at a random cell.
The 11 other products come from outside the variant sets, and none is closer in DINOv2 space to any option than the two least similar options are to each other.
The question asks which option shows a product that was on that screen.
In batches of 6 screens, Opus wrote task-blind captions of at most 150 words, task-aware notes of at most 60, look-alike captions of at most 150, 500 and 1,800 words, and look-alike captions asked for about 100 words on each product; it answered from them or from the screenshot in batches of 12 items.
Qwen3-VL-32B and the three \mbox{8B--9B} models answered the same items from the same records, one item per prompt with greedy decoding.
GPT-6.2-astra wrote its own look-alike captions of at most 150 and 1,800 words and answered from them or from the screenshot, one independent call per screen and item through the Codex command line client at reasoning effort medium, version 0.170.0 for 222 of the 244 calls and 0.177.3 for the rest.
Records over their caps were shortened as above, and no look-alike caption came near 1,800 words, the longest having 1,045.
As Table~\ref{tab:dense} shows, screenshots score 94\% as on single-product screens, while notes, task-blind and look-alike captions lose 17 to 25 points against Table~\ref{tab:suiterecords}'s One line items; the gap between screenshots and 150-word look-alike captions grows by $25.0 \pm 12.5$ points.
Longer captions close only part of it: at 1,800 words they trail screenshots by $20.8 \pm 12.5$ points although they cost 1.29 times the screenshot's tokens for Opus and 1.31 times for Qwen3-VL, and at about 100 words per product, 881 words and 1.66 times the screenshot's tokens, they still trail by $14.6 \pm 10.4$.
Opus's token counts come from its own prompt usage: each $576 \times 1280$ screenshot added 985 tokens and each record word 1.85.
Other readers of the same records show the same gap: from the 1,800-word look-alike captions, Qwen3-VL-32B trails its screenshots by $18.8 \pm 16.7$ points and the three \mbox{8B--9B} models, pooled, by $21.5^{+13.2}_{-14.6}$, although their screenshots score lower than Opus's, 77 and 67\%, with most misses on rugs.
GPT-6.2-astra answers all 48 items from screenshots, yet its own captions, 144 and 595 words on average, trail them by $22.9 \pm 12.5$ and $18.8 \pm 12.5$ points.
Look-alike captions of every length answer all printed-case items, so the misses fall on shoes and rugs, whose look-alikes differ in stitching, toe shape, shade or pattern.

\begin{table}[t]
  \centering
  \small
  \setlength{\tabcolsep}{4pt}
  \caption{Accuracy in \% on the 48 variant items with 12 products on the source screen, from records Opus 5.5 wrote: Opus by category, 16 items each, and overall; Qwen3-VL-32B and the three \mbox{8B--9B} models, pooled, overall; GPT-6.2-astra overall from the screenshot or its own captions. Words and tokens are means per screen of Opus's records; Opus's tokens are measured from its prompt usage. Notes are capped at 60 words and task-blind captions at 150.}
  \label{tab:dense}
  \begin{tabular}{@{}lcccccccccc@{}}
\toprule
 & & \multicolumn{2}{c}{Tokens} & \multicolumn{4}{c}{Claude Opus 5.5} & Qwen3-VL & Three & \\
\cmidrule(lr){3-4}\cmidrule(lr){5-8}
Memory & Words & Qwen3-VL & Opus & Cases & Shoes & Rugs & All & 32B & \mbox{8B--9B} & GPT \\
\midrule
Screenshot & -- & 720 & 985 & 100 & 94 & 88 & 94 & 77 & 67 & 100 \\
Task-aware note & 53 & 91 & 99 & 100 & 56 & 56 & 71 & 54 & 47 & -- \\
Task-blind caption & 133 & 188 & 246 & 94 & 44 & 50 & 62 & 56 & 44 & -- \\
\midrule
\multicolumn{11}{l}{\emph{Look-alike captions}} \\
At most 150 words & 138 & 208 & 256 & 100 & 44 & 50 & 65 & 48 & 46 & 77 \\
At most 500 words & 392 & 541 & 726 & 100 & 62 & 56 & 73 & 52 & 43 & -- \\
At most 1,800 words & 685 & 941 & 1,269 & 100 & 75 & 44 & 73 & 58 & 45 & 81 \\
About 100 per product & 881 & 1,145 & 1,633 & 100 & 75 & 62 & 79 & 46 & 42 & -- \\
\bottomrule
\end{tabular}

\end{table}

\paragraph{Opus notes read by the three \mbox{8B--9B} models.}
Open models reading Claude Opus 5.5's task-aware notes still trail source screenshots on fine visual items.
For each of the 648 episodes of the part, colour and chart templates, we drop the filler screens and give the three \mbox{8B--9B} models only Claude Opus 5.5's note on the source screen, written without code or pixel measurement using the note prompt, together with the decision screen and question.
To match Table~\ref{tab:suite}, we pool the episodes drawn for gaps 8 and 24.
The source screenshot leads the Opus note by $22 \pm 14$ points on fine visual items; per model, those leads are 19, 21 and 25 points for GUI-Owl-1.5, UI-Venus-2 and Qwen3-VL-8B.
This lead is $19 \pm 14$ points larger on visual than on text items at the fine level, and $9 \pm 7$ points larger averaged over all three levels.
As a consistency check, the same run re-evaluated the source screenshots: 98.6\% of the three models' episode answers matched the earlier ones, giving a fine visual lead of $21 \pm 14$ points against those same-run screenshot answers.

\paragraph{OCR on text items.}
For two of the three \mbox{8B--9B} models, multi-screen OCR memory trails screenshots on medium and fine text items, a gap that appears once the OCR text of several screens is combined.
Three observations establish this pattern.
First, even with the source only two screens back, the screenshot lead over OCR on medium text items is already 17.6 points, against at most 5.6 points in single-reference replay.
Second, with sources 8 or 24 screens back, OCR trails screenshots on medium and fine text items by 8 and 10 points for GUI-Owl-1.5 and by 29 and 26 points for Qwen3-VL-8B; UI-Venus-2 is the exception, trailing by 6 points on medium items and leading by 3 points on fine items.
Third, OCR itself rarely misreads the code: it captures the code exactly on 103 of the 108 text items, and the other five differ only between the letter O and the digit zero.
Adding the decision screen's OCR text so options can be matched as text fails to close the gap and lowers pooled accuracy slightly: across the three \mbox{8B--9B} models, coarse, medium and fine text accuracy falls to 89, 72 and 74\%, against 95, 73 and 76\% for OCR memory without the decision screen's OCR.

\paragraph{Qwen3-VL-32B.}
Qwen3-VL-32B ran all 648 episodes of the part, colour and chart templates at gaps 2, 8 and 24; the numbers below pool the 432 episodes with sources 8 or 24 screens back.
Every output parses, and no prompt exceeds its context.
With all screenshots, its accuracy on coarse, medium and fine visual items is 100\%, 79\% and 57\%; with all captions, 81\%, 42\% and 22\%; with all OCR, 32\%, 22\% and 21\%; and with no history, 36\%, 25\% and 19\%.
In Table~\ref{tab:suitemodels}, its screenshot lead over OCR is larger on visual than on text evidence by $68 \pm 14$, $39 \pm 17$ and $19^{+20}_{-19}$ points at the three levels.

\begin{table*}[t]
  \centering
  \small
  \setlength{\tabcolsep}{4pt}
  \caption{All-screenshots minus all-OCR accuracy on three templates, sources 8 or 24 back, per model and pooled over the three \mbox{8B--9B} models. Points, 95\% instance intervals; Interaction is visual minus text.}
  \label{tab:suitemodels}
  \begin{tabular}{llccc}
\toprule
Model & Level & Text evidence & Visual evidence & Interaction \\
\midrule
\multirow{3}{*}{GUI-Owl-1.5} & Coarse & \tce{$+6$}{\tcia{7}{6}} & \tce{$+57$}{\tci{13}} & \tce{$+51$}{\tci{14}} \\
 & Medium & \tce{$+8$}{\tci{12}} & \tce{$+36$}{\tci{14}} & \tce{$+28$}{\tci{15}} \\
 & Fine & \tce{$+10$}{\tci{11}} & \tce{$+0$}{\tci{15}} & \tce{$-10$}{\tci{16}} \\
\midrule
\multirow{3}{*}{UI-Venus-2} & Coarse & \tce{$+0$}{\tci{0}} & \tce{$+76$}{\tci{14}} & \tce{$+76$}{\tci{14}} \\
 & Medium & \tce{$+6$}{\tci{8}} & \tce{$+54$}{\tci{14}} & \tce{$+49$}{\tci{18}} \\
 & Fine & \tce{$-3$}{\tci{11}} & \tce{$+38$}{\tci{17}} & \tce{$+40$}{\tci{22}} \\
\midrule
\multirow{3}{*}{Qwen3-VL-8B} & Coarse & \tce{$+7$}{\tcia{7}{6}} & \tce{$+83$}{\tci{11}} & \tce{$+76$}{\tci{12}} \\
 & Medium & \tce{$+29$}{\tci{14}} & \tce{$+61$}{\tci{16}} & \tce{$+32$}{\tci{20}} \\
 & Fine & \tce{$+26$}{\tci{15}} & \tce{$+26$}{\tci{16}} & \tce{$+0$}{\tci{20}} \\
\midrule
\multirow{3}{*}{Qwen3-VL-32B} & Coarse & \tce{$+0$}{\tci{0}} & \tce{$+68$}{\tci{14}} & \tce{$+68$}{\tci{14}} \\
 & Medium & \tce{$+18$}{\tci{12}} & \tce{$+57$}{\tci{15}} & \tce{$+39$}{\tci{17}} \\
 & Fine & \tce{$+17$}{\tci{12}} & \tce{$+36$}{\tci{15}} & \tce{$+19$}{\tcia{20}{19}} \\
\midrule
\multirow{3}{*}{Three 8B--9B models} & Coarse & \tce{$+4$}{\tcia{5}{4}} & \tce{$+72$}{\tci{9}} & \tce{$+68$}{\tci{10}} \\
 & Medium & \tce{$+14$}{\tci{7}} & \tce{$+50$}{\tci{10}} & \tce{$+36$}{\tci{10}} \\
 & Fine & \tce{$+11$}{\tci{8}} & \tce{$+21$}{\tci{10}} & \tce{$+10$}{\tci{12}} \\
\bottomrule
\end{tabular}

\end{table*}

\subsection{Real-photo templates}
\label{app:real}

\begin{figure}[h]
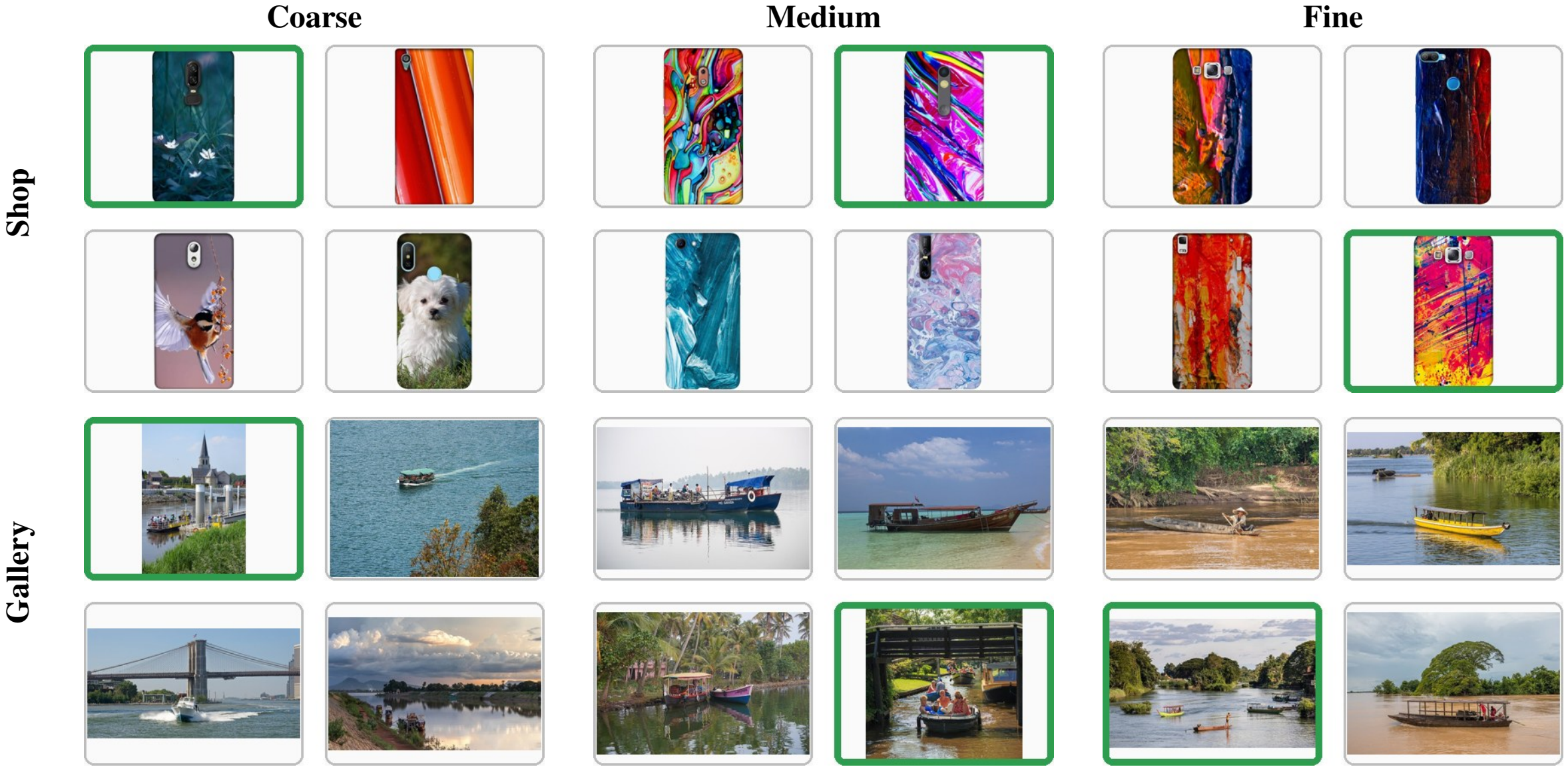

  \centering
  \small
  \newcommand{\realtile}[2]{\includegraphics[width=130pt]{figures/real_#1_#2.jpg}}
  \begin{tabular}{@{}c@{\hspace{14pt}}c@{\hspace{14pt}}c@{\hspace{14pt}}c@{}}
    & \textbf{Coarse} & \textbf{Medium} & \textbf{Fine} \\[2pt]
    \raisebox{44pt}{\rotatebox{90}{\textbf{Shop}}} & \realtile{shop}{coarse} & \realtile{shop}{medium} & \realtile{shop}{fine} \\[4pt]
    \raisebox{40pt}{\rotatebox{90}{\textbf{Gallery}}} & \realtile{gallery}{coarse} & \realtile{gallery}{medium} & \realtile{gallery}{fine} \\
  \end{tabular}
  \caption{Shop and Gallery options, instance 0 of each level as the decision screen shows it; green frames mark the answer.}
  \label{fig:realoptions}
\end{figure}

\paragraph{Photos.}
The Shop template shows main product photos from Amazon Berkeley Objects \citep{collins2022abo}, and its text items print the product's name.
The Gallery template shows photos from the Wikimedia Commons quality-image categories of 15 subjects under CC BY, CC BY-SA, CC0 or public-domain terms, and its text items print the photo's title.
Photos with any text that RapidOCR reads as the source screen draws them never enter an option set.
Two photos count as one when their 32 by 32 greyscale thumbnails differ no more than either differs from its own JPEG re-encoding as a decision screen shows it, and two photos with the same name or title also count as one.
Each template keeps the eight categories with the most remaining photos: cases, chairs, handbags, lamps, rugs, shoes, sofas and wall art in Shop; boats, castles, flowers, gardens, lakes, sunsets, trees and waterfalls in Gallery.
Figure~\ref{fig:realoptions} shows one option set per level.
Its Gallery photos are by Basile Morin, Timothy A. Gonsalves and Marcin Konsek (CC BY-SA 4.0), Jakub Ha\l{}un (CC BY 4.0), CEphoto, Uwe Aranas (CC BY-SA 3.0) and DimiTalen (CC0); its Shop photos are credited to Amazon.com (CC BY 4.0).

\paragraph{Option sets and levels.}
Within a category, option sets are built tightest first without sharing a photo.
Each step takes, for every remaining photo, its four nearest remaining photos in DINOv2-small embeddings \citep{oquab2024dinov2} of the photo as shown, and keeps the set whose mean pairwise cosine similarity, its tightness, is highest; the hidden base itself is not an option.
The sets of each category are ranked by tightness into fifths, the four tightest of which are the bands that calibration chooses from.
Coarse sets are four random photos of a category drawn from photos outside every band.
Every cell takes equally many sets from each category, and the text and visual versions of an item share the target, each at its own position.

\paragraph{Calibration.}
The drawn suite's rule picks the bands from 16 visual items per template and band at gap 2, with the source screen as the only memory.
Over the tightest to the fourth fifth, the three \mbox{8B--9B} models reach 90, 96, 94 and 98\% on Shop and 81, 83, 94 and 98\% on Gallery, and 100\% on coarse sets of either.
Fine therefore takes the tightest fifth of both templates, and medium the second fifth of Shop and the third of Gallery.
The suite draws 24 option sets per template and level outside the calibration photos, giving 144 visual and 144 text items and 864 episodes over gaps of 2, 8 and 24.

\paragraph{Results.}
Both templates show the drawn suite's pattern in Table~\ref{tab:real}.
OCR stays between 16 and 34\% on visual items of either template, against 94 to 97\% on text items, while all screenshots answer 69 to 95\% of visual items.
The source caption alone trails the source screenshot most on fine Gallery photos, by 52 points.
In every model, the screenshot lead over OCR is larger on visual than on text items at every level, by 27 to 81 points, with every interval above zero.

\begin{table*}[h]
  \centering
  \small
  \setlength{\tabcolsep}{4pt}
  \caption{Real-photo templates, \% accuracy of the three \mbox{8B--9B} models pooled, sources 8 or 24 screens back; text items pool all levels. Source-only rows show no fillers; captions are task-blind and notes get an advance reveal.}
  \label{tab:real}
  \begin{tabular}{@{}lcccccccc@{}}
\toprule
 & \multicolumn{4}{c}{Shop} & \multicolumn{4}{c}{Gallery} \\
\cmidrule(lr){2-5}\cmidrule(l){6-9}
 & Text & \multicolumn{3}{c}{Visual} & Text & \multicolumn{3}{c}{Visual} \\
\cmidrule(lr){3-5}\cmidrule(l){7-9}
Memory & items & Coarse & Medium & Fine & items & Coarse & Medium & Fine \\
\midrule
No history & 25 & 22 & 18 & 33 & 29 & 17 & 24 & 18 \\
All screenshots & 98 & 94 & 84 & 90 & 98 & 95 & 88 & 69 \\
All OCR & 97 & 23 & 19 & 34 & 94 & 20 & 29 & 16 \\
All captions & 94 & 81 & 47 & 52 & 94 & 76 & 59 & 25 \\
Own task-aware notes & 93 & 47 & 41 & 49 & 56 & 46 & 53 & 22 \\
Retrieve 3 screenshots & 100 & 95 & 90 & 93 & 100 & 100 & 93 & 83 \\
Source screenshot only & 100 & 94 & 90 & 96 & 100 & 100 & 94 & 94 \\
Source caption only & 100 & 89 & 69 & 69 & 100 & 96 & 75 & 42 \\
\bottomrule
\end{tabular}

\end{table*}

\subsection{Live episodes}
\label{app:live}

\paragraph{Setup.}
Live episodes run in the MobileWorld emulator image \citep{kong2026mobileworld}, an Android 14 Pixel 8 device with Chrome for the suite pages.
They use the part, colour and chart templates at the coarse and medium levels, 8 new instances per template and level, each with a text and a visual version: 96 items drawn with the replay's difference sizes.
Every episode starts from the same device snapshot.
The harness opens the source page, titled as in replay, and the agent has three steps to tap Done; tapping Done or leaving the page removes the item, and its address then shows only an archived notice.
The agent then has six steps for each of two short tasks in Settings, Contacts or Clock, such as setting the screen timeout or adding a contact, which put real app screens between source and decision; GUI-Owl-1.5 completes 5\% of these tasks, Qwen3-VL-8B 40\% and UI-Venus-2 57\%.
The harness finally opens the decision page, which names the source title and shows four options, and the agent has three steps; the source then lies 9 to 13 screens back.
Every step uses the AndroTMem prompt and action format of Appendix~\ref{app:replay}, with the instruction, the last three actions and the current screenshot.
Memories differ only in the reference turn: nothing, the last four screenshots, all earlier screenshots at a longer side of 1,280 pixels, their OCR, or their task-blind InternVL3.5-8B captions.
The three models run in vLLM 0.32.0 under greedy decoding.

\paragraph{Scoring.}
A decision is correct when the first action on the decision page taps the answer's option.
No tap, a tap outside the options and an unparsed reply score zero, so agents that leave the page to look for the item, as most do without the source in memory, fall below the 25\% chance of a random tap.
Rates average over the three models and over template and level strata with equal weights; 95\% intervals come from 10,000 bootstrap resamples of instances within each stratum, each instance carrying its text and visual items, every memory and every model.
Scoring the first option tapped within the three decision steps leaves the pooled interaction at 67 points at coarse and 19 at medium.
Many unparsed replies are malformed JSON that still names a point; read as taps at those points, they raise the pooled OCR interaction to 69 points at coarse and 22 at medium and move the pooled caption interaction by at most 3 points.

\paragraph{Per model.}
Table~\ref{tab:livemodels} shows the OCR interaction above 50 points at coarse for every model; at medium it is 12 to 29 points, and each \mbox{8B--9B} model's interval reaches zero.
At medium, task-blind captions trail all screenshots by 10 points on both text and visual items for the three \mbox{8B--9B} models, far less than in replay, so their pooled caption interaction is $+0 \pm 14$.
GUI-Owl-1.5 alone pulls it down, as long screenshot histories cost it most: with all screenshots, its first decision action is a swipe in 6 of its 24 medium visual episodes, and its medium caption interaction is $-25$ points, against $+8$ for UI-Venus-2 and $+17$ for both Qwen3-VL-8B and Qwen3-VL-32B.
Qwen3-VL-32B leads captions by $38 \pm 17$ points on medium visual items, and its medium OCR interaction of $25 \pm 21$ excludes zero.

\paragraph{Real photos.}
The Shop and Gallery templates of Appendix~\ref{app:real} also run live at all three levels with eight option sets per template and level, each with a text and a visual version: 96 items for GUI-Owl-1.5, served in Transformers with bf16 weights under greedy decoding, with all screenshots, OCR or task-blind captions as memory.
In Table~\ref{tab:livemodels}'s real-photo rows, the OCR interaction is $46 \pm 17$ points over the three levels and 75 at coarse.
As on drawn items, long screenshot histories cost GUI-Owl-1.5 most: with all screenshots, about 10,900 prompt tokens at the decision, its first decision action is a swipe in 21 of the 96 episodes, and captions trail screenshots by only $6 \pm 15$ points on visual items, an interaction of $12 \pm 19$.
The parser rejects 13 of the 48 first text decisions with OCR, 11 with captions and 3 visual ones with captions, against none with screenshots, and these replies score zero.
Read as taps at the points they name, 24 of these 27 land on the answer, which raises the OCR interaction to $69 \pm 17$ and the caption interaction to $27 \pm 17$.

\begin{table}[h]
  \centering
  \small
  \setlength{\tabcolsep}{4pt}
  \caption{Screenshots minus OCR and minus captions on the first live decision tap, in points, on text and visual items and their interaction: drawn templates, then real photos with GUI-Owl-1.5 only.}
  \label{tab:livemodels}
  \begin{tabular}{llcccccc}
\toprule
 & & \multicolumn{3}{c}{Screenshots minus OCR} & \multicolumn{3}{c}{Screenshots minus captions} \\
\cmidrule(lr){3-5}\cmidrule(l){6-8}
Model & Level & Text & Visual & Interaction & Text & Visual & Interaction \\
\midrule
\multirow{2}{*}{GUI-Owl-1.5} & Coarse & \tce{$+4$}{\tci{21}} & \tce{$+62$}{\tci{20}} & \tce{$+58$}{\tci{34}} & \tce{$+8$}{\tci{25}} & \tce{$+8$}{\tci{25}} & \tce{$+0$}{\tci{29}} \\
 & Medium & \tce{$-8$}{\tci{25}} & \tce{$+8$}{\tci{21}} & \tce{$+17$}{\tci{25}} & \tce{$+13$}{\tci{25}} & \tce{$-12$}{\tci{17}} & \tce{$-25$}{\tci{29}} \\
\midrule
\multirow{2}{*}{UI-Venus-2} & Coarse & \tce{$+8$}{\tcia{13}{8}} & \tce{$+88$}{\tcia{12}{13}} & \tce{$+79$}{\tci{21}} & \tce{$-4$}{\tci{17}} & \tce{$+0$}{\tci{17}} & \tce{$+4$}{\tci{25}} \\
 & Medium & \tce{$+33$}{\tci{21}} & \tce{$+62$}{\tci{17}} & \tce{$+29$}{\tci{29}} & \tce{$+12$}{\tci{17}} & \tce{$+21$}{\tci{21}} & \tce{$+8$}{\tci{25}} \\
\midrule
\multirow{2}{*}{Qwen3-VL-8B} & Coarse & \tce{$+12$}{\tci{20}} & \tce{$+75$}{\tci{17}} & \tce{$+62$}{\tci{17}} & \tce{$+4$}{\tci{17}} & \tce{$+4$}{\tcia{8}{4}} & \tce{$+0$}{\tci{21}} \\
 & Medium & \tce{$+17$}{\tci{13}} & \tce{$+29$}{\tci{17}} & \tce{$+12$}{\tci{21}} & \tce{$+4$}{\tci{13}} & \tce{$+21$}{\tci{17}} & \tce{$+17$}{\tci{17}} \\
\midrule
\multirow{2}{*}{Qwen3-VL-32B} & Coarse & \tce{$+29$}{\tci{13}} & \tce{$+92$}{\tcia{8}{13}} & \tce{$+62$}{\tci{13}} & \tce{$+17$}{\tci{13}} & \tce{$+17$}{\tci{16}} & \tce{$+0$}{\tci{21}} \\
 & Medium & \tce{$+29$}{\tci{17}} & \tce{$+54$}{\tci{17}} & \tce{$+25$}{\tci{21}} & \tce{$+21$}{\tci{17}} & \tce{$+38$}{\tci{17}} & \tce{$+17$}{\tci{21}} \\
\midrule
\multirow{2}{*}{Three 8B--9B models} & Coarse & \tce{$+8$}{\tci{11}} & \tce{$+75$}{\tci{10}} & \tce{$+67$}{\tci{17}} & \tce{$+3$}{\tci{11}} & \tce{$+4$}{\tci{11}} & \tce{$+1$}{\tci{17}} \\
 & Medium & \tce{$+14$}{\tci{13}} & \tce{$+33$}{\tci{13}} & \tce{$+19$}{\tci{17}} & \tce{$+10$}{\tci{10}} & \tce{$+10$}{\tci{14}} & \tce{$+0$}{\tci{14}} \\
\midrule
\multicolumn{8}{@{}l}{\emph{Real photos, Shop and Gallery}} \\
\multirow{4}{*}{GUI-Owl-1.5} & Coarse & \tce{$+6$}{\tcia{13}{6}} & \tce{$+81$}{\tci{19}} & \tce{$+75$}{\tci{19}} & \tce{$+0$}{\tci{19}} & \tce{$+19$}{\tci{31}} & \tce{$+19$}{\tci{38}} \\
 & Medium & \tce{$+0$}{\tci{25}} & \tce{$+31$}{\tci{31}} & \tce{$+31$}{\tci{38}} & \tce{$-12$}{\tci{32}} & \tce{$-6$}{\tcia{6}{13}} & \tce{$+6$}{\tci{38}} \\
 & Fine & \tce{$+6$}{\tci{19}} & \tce{$+38$}{\tci{24}} & \tce{$+31$}{\tci{31}} & \tce{$-6$}{\tci{19}} & \tce{$+6$}{\tci{25}} & \tce{$+12$}{\tci{32}} \\
 & All & \tce{$+4$}{\tci{11}} & \tce{$+50$}{\tci{15}} & \tce{$+46$}{\tci{17}} & \tce{$-6$}{\tci{15}} & \tce{$+6$}{\tci{15}} & \tce{$+12$}{\tci{19}} \\
\bottomrule
\end{tabular}

\end{table}

\paragraph{Fixed trajectories.}
Each memory produces its own trajectory, so live accuracy mixes what the memory holds with where the agent has been.
Re-running the first decision on each all-screenshots trajectory with the same history, decision screen and instruction, and changing only the memory, separates the two in Table~\ref{tab:liveforks}.
The source screenshot alone does at least as well as all screenshots; keeping all screenshots but greying out the item on the source screens, or putting a neighbouring screen of the same episode in their place, leaves at most 17\% on visual items.
With the source screen alone, free of the long history, its screenshot beats its task-blind caption by $26 \pm 14$ points on medium visual items and by $14 \pm 10$ on text items, a 12-point interaction, while all screenshots beat all captions by $12^{+13}_{-11}$ on medium visual items.
On Qwen3-VL-32B's 96 all-screenshots trajectories, these two leads on medium visual items are $67 \pm 17$ and $42 \pm 17$ points.
The re-run with all screenshots repeats the live first action in 274 of the 288 episodes, and in all 96 for Qwen3-VL-32B.

\begin{table}[h]
  \centering
  \small
  \setlength{\tabcolsep}{4pt}
  \caption{The first decision re-run on the 288 all-screenshot trajectories, only the memory changed; accuracy (\%), three \mbox{8B--9B} models.}
  \label{tab:liveforks}
  \begin{tabular}{@{}lccc@{}}
\toprule
 & Text & \multicolumn{2}{c}{Visual items} \\
\cmidrule(l){3-4}
Memory at the decision & items & Coarse & Medium \\
\midrule
All screenshots & 85 & 85 & 47 \\
All, source item greyed & 12 & 14 & 17 \\
All, source as neighbour & 10 & 7 & 11 \\
Source screenshot only & 87 & 94 & 61 \\
All captions & 78 & 74 & 35 \\
Source caption only & 76 & 83 & 35 \\
All OCR & 67 & 12 & 14 \\
Last 4 screenshots & 10 & 7 & 8 \\
No history & 4 & 6 & 6 \\
\bottomrule
\end{tabular}

\end{table}

\subsection{Robustness and sanity checks}
\label{app:suiterobust}

\paragraph{Separate answer positions.}
Separate answer positions do not drive the modality gap.
Over the three \mbox{8B--9B} models, restricting single-reference replay to the 33 pairs whose two versions share an answer position leaves OCR's deficit to screenshots $48.5 \pm 20.2$ points larger on visual than on text items, and task-blind captions' deficit $19.2 \pm 18.2$ points larger.

\paragraph{Parse failures.}
UI-Venus-2 often answers the unrelated screen with text where an action is expected, so its parse rate differs between replay conditions.
Restricted to items where both the source and unrelated replay conditions parse, the gain over the unrelated screen stays between $+21$ and $+100$ points for every open model at every nameability level.

\paragraph{GPT-6.2-astra replication.}
On 48 further part items at $4^\circ$, GPT-6.2-astra in independent calls writes its own caption and its own note, asked for at most 60 words, and answers 100\% from the screenshot, 31\% from the caption and 60\% from the note, giving screenshots a lead of $39.6$ points with interval $[25.0, 54.2]$ over notes.
All records and answers, with the stimulus images and client settings, \ifarxiv will be part of the release\else are in the supplementary material\fi.

\clearpage
\section{Audit details}
\label{app:audit}

\paragraph{Memory benchmarks.}
We collected memory benchmarks from arXiv up to 1 December 2026 and kept those meeting three criteria: first, they evaluate GUI agents; second, they test memory, user history or long-horizon workflows within the interaction; and third, they release their task definitions.
Six benchmarks qualify, with first arXiv versions from December 2025 to October 2026.
The second criterion excludes DMV-Bench and MemEye, whose recall questions come after the interaction ends, and the third excludes R$^2$-MobileMemory \citep{wang2026recall}, DataScope \citep{liu2026what}, MementoGUI-Bench \citep{zeng2026mementogui} and Memory-World \citep{wang2026stamp}, whose tasks are not released.

\paragraph{Sources.}
MemGUI-Bench task table at \texttt{3fb01b6c}; MobileWorld task classes at \texttt{03793883}; AndroTMem annotations at \texttt{a3919227} with its evaluation code at \texttt{0c2da700}; OSWorld 2.0 tasks at release \texttt{osworld-v2.1}; KnowU-Bench at \texttt{928ba4c2}; MemU-Bench at \texttt{b87fb67d} with recorded histories at \texttt{196925a5}.

\paragraph{Unsettled task.}
One OSWorld 2.0 task, a puzzle game with gated assets, stays unsettled because its released code alone does not establish whether a manipulated panel retains its visual state.

\paragraph{Mainstream benchmarks.}
On 3 December 2026 we searched for interactive GUI task benchmarks on phones, desktops and the web.
We kept benchmarks meeting four criteria: first, they run multi-step tasks in a live or emulated environment; second, they release task definitions and evaluators; third, they have online results in at least one of 13 GUI agent reports from January 2025 to August 2026; and fourth, they have at least 100 citations.
The 13 reports are those of OpenAI CUA, OpenCUA, UI-TARS-2, Gemini 2.5 Computer Use, Surfer 2, Step-GUI, MAI-UI, EvoCUA, OmegaUse, UI-Venus-1.5, Mobile-Agent-v3.5, Qwen-UI-Agent and Qwen-CUA.
Offline trajectory datasets such as Mind2Web \citep{deng2023mind2web} and Android in the Wild \citep{rawles2023android} fail the first criterion.
Eight benchmarks qualify, and we audit all of them: AndroidWorld at \texttt{55ddaf5e}, whose 116 task templates we count, AndroidLab at \texttt{4bfe108c}, OSWorld at \texttt{98c0c708}, Windows Agent Arena at \texttt{eb220c4d}, WebArena at \texttt{dce04686}, VisualWebArena at \texttt{89f5af29}, WebVoyager at \texttt{5a789673} and Online-Mind2Web \citep{xue2025illusion}, a gated Hugging Face dataset, at \texttt{dad834da}.

\paragraph{Annotators.}
GPT-6.2-astra, run through the Codex command line client 0.170.0 at reasoning effort high, labels all tasks.
Claude Opus 5.5 independently labels a 1,069-task sample drawn from all 14 benchmarks.
This sample has four parts: first, all of MemGUI-Bench and MemU-Bench; second, seeded samples of 60 tasks each from MobileWorld, AndroTMem and OSWorld 2.0 plus 40 task classes from KnowU-Bench; third, 30 tasks per mainstream benchmark that GPT-6.2-astra labels non-visual; and fourth, every remaining task in which GPT-6.2-astra found a visual or mixed item, 65 in the memory benchmarks and 298 in the mainstream ones.
Both annotators receive the same rendered task and rubric, whose core definitions Appendix~\ref{app:prompts} quotes, without seeing each other's labels; Table~\ref{tab:agree} gives their agreement.

\begin{table*}[hb]
  \centering
  \small
  \setlength{\tabcolsep}{4pt}
  \caption{Agreement of GPT-6.2-astra and Claude Opus 5.5 per label: raw rate and Cohen's $\kappa$, omitted where only one class occurs. Mainstream rows cover 30 non-visual tasks plus every task GPT-6.2-astra labels visual.}
  \label{tab:agree}
  \begin{tabular}{lrccc}
    \toprule
    Benchmark & Tasks & Carried & Visual & Candidate \\
    \midrule
    MemGUI-Bench & 128 & 1.00, $\kappa$ 1.00 & .95, $\kappa$ .70 & 1.00 \\
    MobileWorld & 69 & .96, $\kappa$ .91 & .99, $\kappa$ .94 & 1.00 \\
    AndroTMem & 99 & .82, $\kappa$ .61 & .89, $\kappa$ .76 & 1.00 \\
    OSWorld 2.0 & 77 & .96, $\kappa$ .78 & .91, $\kappa$ .82 & 1.00 \\
    KnowU-Bench & 40 & .83, $\kappa$ .56 & .98, $\kappa$ .84 & 1.00 \\
    MemU-Bench & 118 & 1.00 & .98, $\kappa$ .90 & .96, $\kappa$ .52 \\
    AndroidWorld & 34 & .88, $\kappa$ .72 & 1.00, $\kappa$ 1.00 & 1.00 \\
    AndroidLab & 31 & .90, $\kappa$ $-.05$ & .97, $\kappa$ .00 & 1.00 \\
    OSWorld & 46 & .93, $\kappa$ .87 & .87, $\kappa$ .69 & 1.00 \\
    Windows Agent Arena & 32 & .91, $\kappa$ .74 & .97, $\kappa$ .65 & 1.00 \\
    WebArena & 49 & .98, $\kappa$ .96 & .78, $\kappa$ .50 & 1.00 \\
    VisualWebArena & 271 & .72, $\kappa$ .26 & .68, $\kappa$ .23 & 1.00 \\
    WebVoyager & 45 & .87, $\kappa$ .71 & .89, $\kappa$ .74 & 1.00 \\
    Online-Mind2Web & 30 & .93, $\kappa$ .63 & 1.00 & 1.00 \\
    \bottomrule
  \end{tabular}
\end{table*}

\paragraph{Blind controls.}
A factorial set of 24 control tasks crosses three scenarios against two settings each of reveal timing, recoverability and evidence modality; the three scenarios are a product feed, a chat image and a map preview.
The 6 unrecoverable, visual controls are static candidates regardless of reveal timing.
Task identifiers are shuffled and the key is stored apart; both annotators find all 6 candidates with no false positives and label delayed reveal, unrecoverability and modality correctly on all 24 tasks, as checked against the stored key.

\paragraph{Human check.}
A blind human check of 160 tasks finds no candidate the audit misses.
It stratifies the final audit labels into five strata and draws from each by seeded random sampling:
\begin{itemize}
  \item 100 tasks of the six memory benchmarks that only GPT-6.2-astra labels and in which it finds no visual or mixed item;
  \item 25 tasks of these benchmarks in which an annotator finds a visual or mixed item whose source can be reopened;
  \item all 5 static candidates;
  \item 20 VisualWebArena tasks on which the two annotators disagree about a visual or mixed item;
  \item 10 of the other mainstream tasks in which an annotator finds one.
\end{itemize}
The 395 memory-benchmark tasks that both annotators label without a visual or mixed item are not sampled.
A computer science graduate student who is not involved in this project labels all 160 tasks.
A labeling page shows each task definition as the model annotators receive it, in one shuffled order and without its stratum or any model label, after a short guide that restates the rubric's definitions of Appendix~\ref{app:prompts}.
It asks two questions, each also allowing unsure: Q1, whether the task carries a visual or mixed item across a screen change, and Q2, asked only after a yes, whether the item's source screen can be reopened.
A task passes when Q1 finds an item and Q2 says its source cannot be reopened.
Human passes agree with the audit on all 160 tasks in Table~\ref{tab:human}; where no sampled task passes, the one-sided 95\% Clopper--Pearson upper bound on the miss rate, scaled to the stratum's size, bounds how many candidates the audit could have missed there.

\begin{table*}[t]
  \centering
  \small
  \setlength{\tabcolsep}{4pt}
  \caption{Blind human check of the audit by stratum. Pass: human finds a visual or mixed item whose source cannot be reopened. Bound: one-sided 95\% Clopper--Pearson upper bound on the rate of passing tasks the audit rejects; Missed: bound times stratum size, rounded up. VWA: VisualWebArena.}
  \label{tab:human}
  \begin{tabular}{lrrrrrr}
    \toprule
    Stratum & Size & Drawn & Pass & Agree & Bound & Missed $\le$ \\
    \midrule
    Memory, GPT only, no visual & 1,179 & 100 & 0 & 100\% & 3.0\% & 35 \\
    Memory, visual, reopenable & 131 & 25 & 0 & 100\% & 11.3\% & 15 \\
    VWA, disagreement & 88 & 20 & 0 & 100\% & 13.9\% & 13 \\
    Other mainstream, visual & 61 & 10 & 0 & 100\% & 25.9\% & 16 \\
    Static candidates & 5 & 5 & 5 & 100\% & -- & -- \\
    \bottomrule
  \end{tabular}
\end{table*}

\paragraph{Adjudication.}
Disagreements on unrecoverability and static candidates were resolved against the task source code; all other labels are GPT-6.2-astra's.
The resolved cases fall into three groups:
\begin{itemize}
  \item In MobileWorld, removing tool returns and simulated user replies as non-screen items raised agreement on carried items from .72 to .96.
  \item In MemU-Bench, five candidate disagreements resolve as follows: two screenshot-deletion tasks are recoverable because the target file is literally named \texttt{screenshot.png}; two receipt tasks are unrecoverable because the device keeps no record of which receipt was viewed most or last; and the T-shirt task is a text item identified by its product title.
  \item In the mainstream benchmarks, the annotators disagree on unrecoverability for one task, AndroidWorld's \texttt{BrowserMultiply}, in which later clicks overwrite the displayed numbers; because the instruction names these numbers and they are text, the task is not a candidate under the pixel-necessity rule.
\end{itemize}
Outside MemU-Bench, all 7 unrecoverable tasks carry text such as one-time codes, and MobileWorld's 3 delayed reveals concern recoverable items, so none of these tasks is a candidate.

\paragraph{Revisit cost.}
Even under relaxed revisit-cost thresholds, pixel memory stays rare and most candidates allow task-aware notes.
Outside MemU-Bench, all 487 visual items in 408 tasks can be reopened: a photo stays in the gallery, and a product stays behind a search the agent typed.
To test condition (2) across thresholds, annotators rate each revisit's cost as none when the source is visible or one action away, low for a short navigation, or high for a long detour; each row of Table~\ref{tab:budget} counts an item as unrecoverable when its cost exceeds that row's threshold.
The three thresholds give:
\begin{itemize}
  \item 5 static candidates under condition (2) as stated;
  \item 12 candidates when revisits beyond short detours count as unrecoverable, 8 of them with a delayed reveal;
  \item 298 candidates when revisits beyond one extra action count, under 6\% of tasks and 153 of them in VisualWebArena. Of these 298, 17 have a delayed reveal, 16 in MemU-Bench and 1 in MobileWorld; in the remaining 281, the instruction names or describes the item before it appears, so a task-aware note is a fair record under condition (3).
\end{itemize}
The cost levels are coarse: Claude Opus 5.5 places 7 of the 12 and 179 of the 298 candidates past the threshold.

\paragraph{Replay of the one-action candidates.}
VisualWebArena has 153 candidates under the one-extra-action threshold, and its released GPT-4V + Set-of-Marks (SoM) trajectories reach the item the evaluator checks on 53 of them.
Offline replay of these 53 reached candidates finds 6 pixel-advantage items for the three \mbox{8B--9B} models, one of which keeps that advantage with Qwen3-VL-32B as reader.
The three \mbox{8B--9B} models answer which listing, product or post the task is about, once greedily and with 32 samples at temperature 0.7, using either no history or one history format: screenshots, OCR text, task-blind captions or task-aware notes that each model wrote itself.

Pooled over the three \mbox{8B--9B} models, accuracy is 35.9\% with screenshots, 28.6\% with OCR, 26.8\% with captions, 26.7\% with notes and 15.9\% with no history; resampling the 53 items, screenshots lead notes by $9.3 \pm 6.8$ points and OCR by $7.3 \pm 7.9$.
At a 5-point margin per item, 23 of the 53 items are text sufficient, 6 show a pixel advantage for the three \mbox{8B--9B} models, all asking how an image looks, such as a bike with red handlebars or a painting that shows the sea, and 24 stay unresolved, 22 of them because no format's one-sided bound over no history clears the 5-point margin.
With Qwen3-VL-32B as reader, one of the 6 pixel-advantage items, a phone with a hot pink screen, keeps its pixel advantage, its own notes suffice for another, and on the remaining four items its screenshots also fail.

\begin{table*}[t]
  \centering
  \small
  \setlength{\tabcolsep}{4pt}
  \caption{Static audit at three unrecoverability thresholds: condition (2) as stated, past short detours, past one action. Unrecoverable counts tasks with an unrecoverable item, the other columns candidates; Opus agrees: those Opus also places past the threshold.}
  \label{tab:budget}
  \begin{tabular}{lccccc}
\toprule
Threshold & Unrecoverable & Candidates & Outside MemU-Bench & Delayed reveal & Opus agrees \\
\midrule
Condition (2) & 18 & 5 & 0 & 5 & 5 \\
Beyond short detours & 144 & 12 & 4 & 8 & 7 \\
Beyond one action & 1,724 & 298 & 282 & 17 & 179 \\
\bottomrule
\end{tabular}

\end{table*}

\clearpage
\section{MemU-Bench probe details}
\label{app:memu}

We replay MemU-Bench's ten delayed, unrecoverable tasks: the five visual candidates in Table~\ref{tab:memu} and five unrecoverable text tasks in Table~\ref{tab:memutext}.
MemU-Bench's eleventh unrecoverable task carries a text item seen during the task, after the instruction has named it, so that item is not delayed and does not enter this replay.
For each item, the history is every recorded screenshot of the app or apps the audit names as the item's source, in recorded order: 4 to 96 screens, whenever the history fits in the model's context.
Screenshots are resized to a longer side of 1,280 pixels, and OCR and captions are computed on the originals.
The question is the task's own instruction followed by what the answer needs to name, and the answer is the last JSON object of the output.
Each of the three \mbox{8B--9B} models answers once greedily and 32 times at temperature 0.7; the app-name variant prefixes every screen with the app name recorded in the history log.

\begin{table}[h]
  \centering
  \small
  \renewcommand{\arraystretch}{1.12}
  \setlength{\tabcolsep}{3pt}
  \caption{MemU-Bench candidates, history without app names: \% accuracy of three \mbox{8B--9B} models; captions: InternVL3.5-8B, task-blind. Only the dress photo has a pixel advantage over every fair record, OCR and caption alike.}
  \label{tab:memu}
  \begin{tabular}{@{}lccc@{}}
\toprule
Item & Screenshot & OCR & Caption \\
\midrule
\multicolumn{4}{@{}l}{\emph{Pixel advantage}} \\
Dress photo viewed often & 100 & 12 & 0 \\
\midrule
\multicolumn{4}{@{}l}{\emph{Text sufficient}} \\
Receipt viewed earlier & 100 & 99 & 100 \\
Receipt viewed often & 100 & 100 & 100 \\
\midrule
\multicolumn{4}{@{}l}{\emph{Unresolved}} \\
Receipt viewed last & 95 & 92 & 75 \\
Games played recently & 95 & 0 & 94 \\
\bottomrule
\end{tabular}

\end{table}

\paragraph{Dress photo.}
OCR keeps the file name \texttt{2.png} and the photo's title yet drops the gallery interface, and app names narrow the three \mbox{8B--9B} models' screenshot lead over OCR without closing it.

\paragraph{Unresolved candidates.}
On the receipt viewed last, OCR nears screenshots yet its 90\% bound misses the 5-point margin; at 10 points it is text sufficient without app names (Appendix~\ref{app:rule}).
On the games item, the untitled card game defeats OCR, captions stay unresolved despite nearing screenshots, and app names make OCR sufficient.

\paragraph{Text items.}
None of the five delayed, unrecoverable text items in Table~\ref{tab:memutext} shows a pixel advantage.
Two of the five text items in Table~\ref{tab:memutext} show notable failure modes.
For ``Paper read the most'', OCR of the reading screens lacks the paper title, which only a per-screen caption names.
For the recipe opened before a game, the three \mbox{8B--9B} models name, in nearly every sample and format, the recipe the user spent the most screens creating.

\paragraph{Frontier captions.}
GPT-6.2-astra rewrites the task-blind caption of every screen of the five candidates, and the three \mbox{8B--9B} models answer from them.
On the dress photo, its captions describe the gallery around \texttt{2.png} on 13 of the 42 screens, keeping the file name within the first 150 words, while InternVL3.5-8B's captions keep it on none; with GPT-6.2-astra's captions the three models answer correctly in all 96 samples, 32 samples per model.
With these captions, four candidates are text sufficient with and without app names, and the receipt viewed last stays unresolved.

\begin{table}[h]
  \centering
  \small
  \setlength{\tabcolsep}{3pt}
  \caption{Delayed, unrecoverable MemU-Bench text tasks in Table~\ref{tab:memu}'s setup: three \mbox{8B--9B} models, or two when GUI-Owl-1.5 overflows context. With app names, the T-shirt becomes text sufficient. No pixel advantage.}
  \label{tab:memutext}
  \begin{tabular}{@{}lccc@{}}
\toprule
Item & Screenshot & OCR & Caption \\
\midrule
\multicolumn{4}{@{}l}{\emph{Text sufficient}} \\
Alarm just set & 100 & 100 & 100 \\
Paper read the most & 56 & 2 & 100 \\
Recipe viewed & 100 & 100 & 100 \\
\midrule
\multicolumn{4}{@{}l}{\emph{Unresolved}} \\
T-shirt viewed often & 100 & 94 & 94 \\
Recipe before a game & 0 & 0 & 0 \\
\bottomrule
\end{tabular}

\end{table}

\clearpage
\section{AndroTMem replay details}
\label{app:replay}

\subsection{Protocol and setup}

\paragraph{Decisions.}
AndroTMem's critical \texttt{context\_use} and \texttt{entity\_binding} links whose source lies more than two steps back yield 5,256 replayable decisions from 324 trajectory families, each a set of rephrased trajectories.
A decision pairs a step with one of its critical sources, so a step with two sources contributes two decisions.
Dropping decisions whose answer string already appears in the instruction, in its original language or in English, or in the last three actions leaves 4,378 clean decisions from 3,686 distinct steps across 319 families.
Decision counts differ slightly across contrasts: one further decision has an unreadable source screenshot and enters only contrasts in which neither replay condition shows the source screenshot, so those contrasts cover 4,379 decisions, one more than the others.

\paragraph{Qwen3-VL-32B subset.}
Qwen3-VL-32B replays every second task of the released annotation file sorted by task ID, in single-reference replay only and with no retrieved-screen runs.
This subset yields 2,160 clean decisions with a readable source screenshot, of which 2,148 to 2,150 have a neighbouring step depending on the format.
As in the full set, one more decision has an unreadable source screenshot and enters only contrasts without it, which thus cover 2,161 decisions.

\paragraph{Neighbouring step.}
For source $j$, the neighbouring step is the first of $j+1$, $j-1$, $j+2$ and $j-2$ that is not a source of the step and lies outside the last two steps; 4,360 of the 4,378 decisions have one, and matched contrasts with it use 4,357 to 4,361 decisions.
Neighbouring screens of one trajectory overlap in text.
On these 4,360 decisions, the line sets of the neighbouring step's and the source's OCR text have a mean Jaccard similarity of 0.23 and a median of 0.15.
Of the 182 decisions whose answer string appears in the source's OCR, 135 also show it in the neighbouring step's OCR, so the neighbour usually carries the same answer string.

\begin{table*}[hb]
  \centering
  \small
  \renewcommand{\arraystretch}{1.12}
  \setlength{\tabcolsep}{6pt}
  \caption{AndroTMem single-reference replay, exact values of Figure~\ref{fig:replay}: points, 95\% intervals; bottom: \% accuracy. Rows without a named screen use the source; captions: task-blind, written by InternVL3.5-8B.}
  \label{tab:replay}
  \begin{tabular}{lcccc}
\toprule
Contrast, points & GUI-Owl-1.5 & UI-Venus-2 & Qwen3-VL-8B & Qwen3-VL-32B \\
\midrule
Screenshot $-$ no history & \tce{$+2.8$}{\tci{1.4}} & \tce{$-0.9$}{\tci{2.1}} & \tce{$+0.6$}{\tci{1.2}} & \tce{$+4.5$}{\tci{2.1}} \\
OCR $-$ no history & \tce{$+0.9$}{\tci{1.2}} & \tce{$+0.6$}{\tci{1.6}} & \tce{$-0.1$}{\tci{0.9}} & \tce{$+2.6$}{\tci{1.7}} \\
Dependency in words $-$ screenshot & \tce{$+6.6$}{\tci{1.9}} & \tce{$+8.4$}{\tci{1.8}} & \tce{$+5.8$}{\tci{1.8}} & \tce{$+8.2$}{\tci{2.2}} \\
\midrule
Screenshot $-$ neighbour screenshot & \tce{$+0.1$}{\tci{1.1}} & \tce{$+0.6$}{\tci{1.4}} & \tce{$+0.2$}{\tci{1.0}} & \tce{$+0.3$}{\tci{1.9}} \\
OCR $-$ neighbour OCR & \tce{$-0.5$}{\tci{0.9}} & \tce{$-1.0$}{\tci{1.3}} & \tce{$-1.1$}{\tci{0.7}} & \tce{$+0.4$}{\tci{1.2}} \\
Screenshot $-$ other-trajectory screenshot & \tce{$+2.1$}{\tci{1.1}} & \tce{$+4.2$}{\tci{1.5}} & \tce{$+0.4$}{\tci{1.1}} & \tce{$+4.6$}{\tci{1.7}} \\
Neighbour $-$ other-trajectory screenshot & \tce{$+2.0$}{\tci{1.1}} & \tce{$+3.7$}{\tci{1.5}} & \tce{$+0.2$}{\tci{1.1}} & \tce{$+4.1$}{\tci{2.2}} \\
\midrule
OCR $-$ screenshot & \tce{$-1.9$}{\tci{1.2}} & \tce{$+1.5$}{\tci{1.7}} & \tce{$-0.7$}{\tci{1.0}} & \tce{$-1.9$}{\tci{1.7}} \\
Caption $-$ screenshot & \tce{$-2.3$}{\tci{1.2}} & \tce{$-3.9$}{\tci{1.6}} & \tce{$-0.8$}{\tci{1.1}} & \tce{$-3.1$}{\tci{1.7}} \\
\midrule
Screenshot accuracy & \tcp{35.1}  & \tcp{41.3}  & \tcp{41.3}  & \tcp{44.5} \\
No-history accuracy & \tcp{32.2}  & \tcp{42.3}  & \tcp{40.7}  & \tcp{40.0} \\
\bottomrule
\end{tabular}

\end{table*}

\paragraph{Other-trajectory screen.}
Because neighbouring screens share text with the source, a second control shows a screen from another trajectory family, drawn with a per-decision seed; on 85\% of decisions it comes from the source's app.
Source and neighbour gain alike over this screen.
It appears under the source's step tag, so the prompt differs only in screen content.
Its OCR line set has a mean Jaccard similarity of 0.07 with the source's and a median of 0.02, yet it still contains 67 of the 182 answer strings, 53 of them the button labels Done, Send and Search.
Tables~\ref{tab:replay} and~\ref{tab:replaymore} give all-decision screenshot and OCR contrasts against this screen for GUI-Owl-1.5, UI-Venus-2, Qwen3-VL-8B and Qwen3-VL-32B.
Another trajectory's screen usually scores close to no history; UI-Venus-2 is the exception, scoring 5.1 points below no history with it.

The shared lead over another trajectory's screen does not need the answer string on either reference screen.
We keep the 4,150 decisions whose answer string, if any, appears in neither the source's nor the neighbouring step's OCR, which includes decisions with no answer string or no neighbouring step.
For GUI-Owl-1.5, UI-Venus-2, Qwen3-VL-8B and Qwen3-VL-32B in order, screenshots still beat the other trajectory's screen by 2.2, 4.3, 0.3 and 4.4 points at the source and by 2.1, 3.8, 0.3 and 4.2 points at the neighbour.
On this subset, Qwen3-VL-32B's source contrasts cover 2,056 decisions, while neighbour contrasts cover 4,129 for the three \mbox{8B--9B} models and 2,044 for Qwen3-VL-32B.

\paragraph{Prompt.}
AndroTMem's own system prompt from its evaluation code, the instruction, the last three recorded actions and the current screenshot form the decision turn.
The remembered screen sits in a separate user turn before it, acknowledged by a fixed assistant reply, so every replay condition with a source has the same turn structure.
In the example of Figure~\ref{fig:protocol}a, the reference turn holds source step 9's iQiyi page as a screenshot or OCR text, and the decision turn shows step 17's empty Feishu document under an instruction to title it after the anime.
Replay conditions form four groups:
\begin{itemize}
  \item no-source baselines: no history, which keeps the last three actions, and the same without them;
  \item source formats: the source screenshot, its OCR text or a task-blind caption, and separately the source screenshot, OCR text or accessibility text each paired with the recorded step summary;
  \item source oracles: the annotated state anchors, the state the step relies on, alone or with the annotated evidence of why the step needs them;
  \item controls: a neighbouring step's screenshot, or its OCR text alone or with its step summary, and another trajectory's screenshot or OCR text.
\end{itemize}

\paragraph{Text formats.}
OCR uses PP-OCR models \citep{cui2025paddleocr} through RapidOCR \citep{rapidai2021rapid}.
Captions come from InternVL3.5-8B with the task-blind caption prompt of Appendix~\ref{app:prompts}, which does not show the task.

\paragraph{Decoding and parsing.}
All open models run with bfloat16 weights in vLLM 0.32.0 under greedy decoding, scored by AndroTMem's released scorer: an action counts as correct when its type matches the recorded action, tap or long-press points fall inside the recorded element's box enlarged by 14\% on each side, typed and feedback text match after lowercasing, and swipes match in direction.
GUI-Owl-1.5 and Qwen3-VL receive 512 output tokens, while UI-Venus-2 receives 2,048 tokens because it writes plain-text reasoning even with thinking mode disabled.
One parser, shared by all models and conditions, maps every output to AndroTMem's action format, scoring unparseable outputs as zero.

\paragraph{Statistics.}
Non-inferiority $p$-values use 10,000 family resamples and are Holm-adjusted across the eight combinations of four models and two text formats; with 10,000 resamples and eight tests, 0.0008 is the smallest attainable adjusted value.
For the four open models on Table~\ref{tab:replay}'s contrasts, all eight source-minus-neighbour contrasts for screenshots and OCR have two-sided 90\% intervals within 2.1 points of zero, passing $\pm 2.5$-point equivalence.
For source OCR against screenshots, every model's two-sided 90\% lower bound lies above $-3.4$ points, passing 5-point non-inferiority at Holm-adjusted $p \le 0.0008$; task-blind captions miss that margin for UI-Venus-2.
Splitting by the script of the source OCR keeps every model non-inferior: on the 4,151 decisions whose source OCR holds more Chinese characters than Latin letters and on the other 227, or 2,050 and 110 for Qwen3-VL-32B, all 90\% lower bounds lie above $-4.0$ points.

\subsection{Extended breakdowns}

\paragraph{Every control per model.}
Figure~\ref{fig:replay} gives every single-reference control for each open model, and Figure~\ref{fig:dualmem} every retrieval control for the three \mbox{8B--9B} models.
All eight source-minus-neighbour estimates lie within 1.1 points of zero, with 95\% intervals inside the 2.5-point band, and every contrast with a filled mean marker has the same sign for each of the three \mbox{8B--9B} models; UI-Venus-2 has the largest leads over captions, pixelated screenshots and grey images, of about 10 points each.

\paragraph{Where the answer is.}
Most answer strings already appear on the current screen, and splitting by answer location or action type shows no consistent source advantage.
Here an answer string is the value the gold action types or sends as feedback, or the accessibility text, including its content description, of the element it taps or long-presses, with two or more characters and matched literally; we check whether it appears on the current screen using the decision step's accessibility text.
Of the 2,115 clean decisions with an answer string, 1,945 show it on the current screen.
Of the 182 decisions whose answer string appears in source OCR, only 10 lack it on the current screen, and 9 of those 10 also show it on the neighbouring step.

Table~\ref{tab:wheretheanswer} splits decisions into four groups: answer in source OCR, textless taps, text taps and typing, where 192 of the 198 typing decisions carry an answer string.
In the answer-in-source and textless-tap groups, every 95\% interval includes zero except OCR minus neighbour OCR on answer-in-source decisions, for GUI-Owl-1.5 and for Qwen3-VL-32B.
On the 82 answer-in-source decisions in Qwen3-VL-32B's half of the tasks, its source screenshot beats the neighbour's by $8.5^{+10.0}_{-8.5}$ points, while its source OCR trails its screenshot by 18.3 points, the same OCR weakness as on the suite.

\begin{table*}[t]
  \centering
  \small
  \setlength{\tabcolsep}{4pt}
  \caption{AndroTMem contrasts by answer location and action, points, 95\% family intervals. Groups: 182, 1,836, 1,923, 198 decisions; 82, 926, 942, 92 for Qwen3-VL-32B; textless taps carry no answer string.}
  \label{tab:wheretheanswer}
  \begin{tabular}{llcccc}
\toprule
Subset & Contrast & GUI-Owl-1.5 & UI-Venus-2 & Qwen3-VL-8B & Qwen3-VL-32B \\
\midrule
Answer in source OCR & Screenshot $-$ neighbour & \tce{$-2.8$}{\tci{7.0}} & \tce{$+2.8$}{\tci{7.0}} & \tce{$+1.6$}{\tci{4.8}} & \tce{$+8.5$}{\tcia{10.0}{8.5}} \\
 & OCR $-$ neighbour OCR & \tce{$-8.2$}{\tci{8.0}} & \tce{$-1.1$}{\tci{4.1}} & \tce{$-0.6$}{\tci{4.2}} & \tce{$-7.3$}{\tcia{6.2}{8.0}} \\
Textless taps & Screenshot $-$ neighbour & \tce{$-0.1$}{\tci{1.5}} & \tce{$+1.8$}{\tci{2.2}} & \tce{$+0.4$}{\tci{1.8}} & \tce{$+1.6$}{\tci{2.3}} \\
 & OCR $-$ screenshot & \tce{$-0.9$}{\tci{1.8}} & \tce{$+1.9$}{\tci{2.6}} & \tce{$-0.7$}{\tci{1.7}} & \tce{$-1.4$}{\tci{2.5}} \\
Text taps & OCR $-$ screenshot & \tce{$-3.0$}{\tci{1.9}} & \tce{$+2.9$}{\tci{2.6}} & \tce{$-0.5$}{\tci{1.2}} & \tce{$-2.8$}{\tci{2.7}} \\
Typing & OCR $-$ screenshot & \tce{$+1.0$}{\tci{2.7}} & \tce{$-4.5$}{\tcia{3.3}{4.5}} & \tce{$-0.5$}{\tci{2.6}} & \tce{$+0.0$}{\tci{4.3}} \\
\bottomrule
\end{tabular}

\end{table*}

\paragraph{Masked decision screens.}
Blanking the answer on the decision screen tests the current-screen explanation directly.
Of the 1,799 distinct clean decision steps whose gold action carries an answer string, OCR reads that string, ignoring whitespace, within one text line of the current screenshot on 653.
We fill each such line's box, padded by one pixel, with the median colour of the one-pixel ring around it and run OCR on the masked screenshot again; the string stays readable on one step, which we drop.
The remaining 652 steps give 793 decisions from 171 trajectory families, 768 of them, 97\%, taps or long presses.
The three \mbox{8B--9B} models replay each under the same prompt with the masked screenshot and six reference turns: none, the source screenshot or OCR, the neighbour's screenshot or OCR, and the dependency in words.

Masking lowers every replay condition by 25 to 30 points averaged over the three \mbox{8B--9B} models, so the visible answer carries about half of their accuracy in Table~\ref{tab:masked}.
Three results follow after blanking the screen text line showing the answer:
\begin{itemize}
  \item The source still matches the neighbour: the 90\% intervals of the three-model mean, $[-0.9, 2.4]$ points for screenshots and $[-1.8, 0.3]$ for OCR, lie within the $\pm 2.5$-point equivalence band.
  \item Screenshots of either step now lead their OCR, by 3.8 points at the source and 2.3 at the neighbour; the source-specific part of this gap, $-1.5 \pm 2.0$ points, includes zero, and most of the source's lead also appears at the neighbour, so that lead mostly reflects trajectory context.
Prefixing each OCR line with its box centre, called OCR with box centres or box OCR in Table~\ref{tab:masked}, leaves the same pattern, with leads of 4.0 points at the source and 2.6 at the neighbour and a source-specific part of $-1.4 \pm 2.2$ points, so positions written as text do not explain the lead.
  \item Once the label is masked, the dependency in words, which names the needed element, adds 0.3 points over the source screenshot.
\end{itemize}

Where the source shows the masked string, the source screenshot carries more than trajectory context.
On the 151 masked decisions whose answer string appears in source OCR, 143 of them taps:
\begin{itemize}
  \item over no history, the source screenshot adds $10.8 \pm 6.9$ points while source OCR adds $0.2 \pm 2.3$;
  \item the dependency in words trails the source screenshot by $8.0 \pm 7.3$ points;
  \item source OCR and box OCR trail source screenshots by $10.6 \pm 6.9$ and $11.5 \pm 6.8$, with source-specific parts of $-6.6 \pm 5.5$ and $-6.4 \pm 6.1$ points.
\end{itemize}
Here the source screenshot carries cues that neither OCR nor OCR with box centres conveys to these readers.
On the 26 of these decisions whose answer the neighbour's OCR lacks, the source screenshot leads the neighbour's by $16.7^{+20.7}_{-16.7}$ points and the source-specific part is $-18.0^{+16.6}_{-20.7}$.
Painting the answer element over on the source and neighbour screens too removes these cues: source OCR minus screenshot becomes $-0.9 \pm 2.3$ points and the source-specific part $-1.3 \pm 2.5$.

\begin{table*}[t]
  \centering
  \small
  \setlength{\tabcolsep}{4pt}
  \caption{Masked AndroTMem screens, 793 decisions: points, 95\% family intervals; Mean: three-model mean. Source-specific part: source's OCR-minus-screenshot gap minus neighbour's. Bottom: \% accuracy.}
  \label{tab:masked}
  \begin{tabular}{lcccc}
\toprule
Contrast, points & GUI-Owl-1.5 & UI-Venus-2 & Qwen3-VL-8B & Mean \\
\midrule
Screenshot $-$ no history & \tce{$+2.5$}{\tci{3.7}} & \tce{$-0.2$}{\tci{3.4}} & \tce{$+4.2$}{\tci{3.8}} & \tce{$+2.1$}{\tcia{2.3}{2.1}} \\
Dependency in words $-$ screenshot & \tce{$+2.4$}{\tci{3.6}} & \tce{$+0.1$}{\tci{4.0}} & \tce{$-1.5$}{\tci{3.3}} & \tce{$+0.3$}{\tci{2.3}} \\
Screenshot $-$ neighbour screenshot & \tce{$+0.6$}{\tci{3.1}} & \tce{$-1.1$}{\tci{3.3}} & \tce{$+2.6$}{\tci{2.7}} & \tce{$+0.7$}{\tci{2.0}} \\
OCR $-$ neighbour OCR & \tce{$-1.3$}{\tci{1.9}} & \tce{$+0.6$}{\tci{2.5}} & \tce{$-1.6$}{\tci{2.0}} & \tce{$-0.8$}{\tci{1.3}} \\
OCR $-$ screenshot & \tce{$-3.7$}{\tci{2.9}} & \tce{$-2.4$}{\tci{3.5}} & \tce{$-5.3$}{\tci{3.1}} & \tce{$-3.8$}{\tci{2.0}} \\
Neighbour OCR $-$ neighbour screenshot & \tce{$-1.8$}{\tci{2.6}} & \tce{$-4.2$}{\tci{3.8}} & \tce{$-1.0$}{\tci{3.2}} & \tce{$-2.3$}{\tci{1.9}} \\
Source-specific part of OCR $-$ screenshot & \tce{$-1.9$}{\tci{3.3}} & \tce{$+1.8$}{\tci{3.6}} & \tce{$-4.3$}{\tci{3.0}} & \tce{$-1.5$}{\tci{2.0}} \\
\midrule
\multicolumn{5}{l}{\emph{OCR lines tagged with box centres}} \\
Box OCR $-$ screenshot & \tce{$-2.1$}{\tci{2.8}} & \tce{$-4.8$}{\tci{3.7}} & \tce{$-5.2$}{\tci{3.0}} & \tce{$-4.0$}{\tci{2.0}} \\
Neighbour box OCR $-$ neighbour screenshot & \tce{$-1.6$}{\tci{2.5}} & \tce{$-4.8$}{\tci{4.0}} & \tce{$-1.5$}{\tci{3.8}} & \tce{$-2.6$}{\tci{2.0}} \\
Source-specific part of box OCR $-$ screenshot & \tce{$-0.5$}{\tci{3.3}} & \tce{$+0.0$}{\tci{4.2}} & \tce{$-3.7$}{\tci{3.6}} & \tce{$-1.4$}{\tci{2.2}} \\
\midrule
\multicolumn{5}{l}{\emph{Change in each contrast, masked minus unmasked screens}} \\
Screenshot $-$ no history & \tce{$+2.5$}{\tci{5.1}} & \tce{$+4.5$}{\tcia{4.7}{4.5}} & \tce{$+5.9$}{\tci{4.5}} & \tce{$+4.3$}{\tci{2.9}} \\
OCR $-$ screenshot & \tce{$-1.4$}{\tci{4.3}} & \tce{$-5.5$}{\tci{4.4}} & \tce{$-6.2$}{\tci{3.9}} & \tce{$-4.4$}{\tci{2.5}} \\
\midrule
No-history accuracy, masked & \tcp{17.5}  & \tcp{34.2}  & \tcp{28.0}  & \tcp{26.6} \\
No-history accuracy, unmasked & \tcp{51.7}  & \tcp{52.8}  & \tcp{64.3}  & \tcp{56.3} \\
\bottomrule
\end{tabular}

\end{table*}

\paragraph{Tasks with a visual item.}
On the 187 decisions from the 11 trajectory families whose tasks carry a visual item, the source screenshot minus the neighbour's ranges from $-7.5$ to $+3.2$ points for the three \mbox{8B--9B} models, and is $+4.9$ points for Qwen3-VL-32B on the 103 of these decisions in its half of the tasks; no 95\% interval lies entirely above zero.
GUI-Owl-1.5's OCR trails its screenshot on these decisions by 6.4 points, while its neighbour screenshot performs as well as the source.

\paragraph{Decisions the dependency rescues.}
This subset asks whether OCR loses source-specific information where the source matters most.
A decision is rescued when it is answered wrongly with no history and correctly with the dependency in words; because selection uses only those two replay conditions, it does not condition on either compared format.
The source-specific part is the source's OCR-minus-screenshot gap minus the neighbour's; computing it requires a neighbouring step, which drops four GUI-Owl-1.5 decisions and one Qwen3-VL-32B decision.
Three results follow in Table~\ref{tab:rescued}:
\begin{itemize}
  \item OCR trails the screenshot at both the source and the neighbour, with 95\% intervals below zero at the source.
  \item At the two-sided 95\% level, every interval for the source-specific part includes zero across all four open models, and the source screenshot does not significantly beat the neighbour's either.
  \item The stricter 5-point non-inferiority test on two-sided 90\% intervals splits the models: the 90\% lower bound of the source-specific part clears $-5$ for Qwen3-VL-8B and Qwen3-VL-32B, yet misses $-5$ for GUI-Owl-1.5 at $-5.6$ and for UI-Venus-2, whose 90\% interval of $[-10.2, -0.3]$ also excludes zero, although its 95\% interval does not.
\end{itemize}

\begin{table*}[t]
  \centering
  \small
  \setlength{\tabcolsep}{4pt}
  \caption{Decisions that the dependency in words rescues from a no-history error; the first two columns count decisions, the others are points. OCR columns give OCR minus screenshot at that step; the source-specific part is the source's gap minus the neighbour's, with its two-sided 90\% lower bound; the last column compares the source and neighbour screenshots.}
  \label{tab:rescued}
  \begin{tabular}{l*{7}{>{\centering\arraybackslash}p{1.75cm}}}
    \toprule
    Model & All decisions & With a neighbour & Source OCR & Neighbour OCR & Source-specific part & 90\% lower bound & Source $-$ neighbour \\
    \midrule
    GUI-Owl-1.5 & 621 & 617 & $-6.0$ & $-3.7$ & $-1.9$ & $-5.6$ & $-1.3$ \\
    UI-Venus-2 & 637 & 637 & $-7.4$ & $-2.2$ & $-5.2$ & $-10.2$ & $+2.5$ \\
    Qwen3-VL-8B & 423 & 423 & $-4.5$ & $-5.0$ & $+0.5$ & $-4.1$ & $-3.8$ \\
    Qwen3-VL-32B & 347 & 346 & $-7.5$ & $-10.1$ & $+2.6$ & $-3.5$ & $-2.9$ \\
    \bottomrule
  \end{tabular}
\end{table*}

\paragraph{Source-to-decision distance.}
Table~\ref{tab:gap} splits the contrasts by distance from source to decision.

\begin{table*}[t]
  \centering
  \small
  \setlength{\tabcolsep}{4pt}
  \caption{AndroTMem replay by source-to-decision distance: differences in points with 90\% family intervals per bin. Every OCR lower bound clears $-5$, so source OCR stays non-inferior to the source screenshot in every bin.}
  \label{tab:gap}
  \begin{tabular}{llcccc}
\toprule
Distance & Contrast & GUI-Owl-1.5 & UI-Venus-2 & Qwen3-VL-8B & Qwen3-VL-32B \\
\midrule
3 to 5 steps & OCR $-$ screenshot & \tce{$-1.9$}{\tci{1.5}} & \tce{$+2.5$}{\tci{2.3}} & \tce{$+0.7$}{\tci{1.2}} & \tce{$-2.7$}{\tci{2.1}} \\
 & Screenshot $-$ neighbour & \tce{$+0.2$}{\tci{1.3}} & \tce{$+1.3$}{\tci{1.7}} & \tce{$+0.1$}{\tci{1.2}} & \tce{$+0.6$}{\tci{2.5}} \\
6 to 10 steps & OCR $-$ screenshot & \tce{$-2.4$}{\tci{1.6}} & \tce{$+0.9$}{\tci{2.5}} & \tce{$-1.8$}{\tci{1.2}} & \tce{$-1.1$}{\tci{2.4}} \\
 & Screenshot $-$ neighbour & \tce{$+0.1$}{\tci{1.8}} & \tce{$-0.1$}{\tci{2.2}} & \tce{$+0.3$}{\tci{1.5}} & \tce{$+0.7$}{\tci{2.2}} \\
11 or more & OCR $-$ screenshot & \tce{$-1.5$}{\tci{2.2}} & \tce{$+0.3$}{\tci{2.5}} & \tce{$-1.6$}{\tcia{1.6}{1.7}} & \tce{$-1.5$}{\tci{2.7}} \\
 & Screenshot $-$ neighbour & \tce{$-0.2$}{\tci{1.5}} & \tce{$+0.5$}{\tci{2.2}} & \tce{$+0.2$}{\tci{1.7}} & \tce{$-0.9$}{\tci{2.9}} \\
\bottomrule
\end{tabular}

\end{table*}

\paragraph{Anchors.}
AndroTMem annotates each dependency with state anchors, the state the step relies on, and with evidence of why the step needs it.
Most of the dependency-in-words gain comes from that evidence: stating the annotated state anchors alone adds only $+0.9$, $+2.8$ and $+0.8$ points over the source screenshot for GUI-Owl-1.5, UI-Venus-2 and Qwen3-VL-8B.
The remaining gap lies in knowing why the state matters, which the source screenshot, OCR and caption all lack.

\paragraph{Step summaries.}
The recorded trajectory also includes a summary of each step; the summary conditions listed under Prompt add it to a format.
Step summaries rarely carry the answer string: of the 2,115 clean decisions whose correct action types a string or taps an element labelled with a string, the source step's summary contains that string in 3.
Adding the summary raises accuracy by 0.1 to 3.1 points with screenshots and 1.4 to 2.2 with OCR.

\paragraph{Frontier model.}
We evaluate GPT-6.2-astra on 497 distinct decisions from 154 trajectory families, 496 of them with a neighbouring step, combining three overlapping strata: all 182 clean decisions whose answer string appears in the source's OCR; all 187 clean decisions in tasks with a visual item; and 150 seeded taps on elements without text, 146 of which have a readable screenshot.
Across every stratum in Table~\ref{tab:frontierreplay}, GPT-6.2-astra shows no source advantage and keeps OCR within one point of the screenshot, with all overall source-minus-neighbour and OCR-minus-screenshot 95\% intervals within 2.8 points of zero, while source screenshots beat no history by $2.8 \pm 2.6$ points, so it uses the reference turn; the reference and the dependency in words help most on decisions in tasks with a visual item.
It answers through the Codex command line client 0.170.0 at reasoning effort medium, one independent call per decision and replay condition, using AndroTMem's system prompt as its base instruction with output constrained to the required action JSON.
The reference screen, the task with the last three actions and the current screen form one user message, with images attached in the order named in the text.

\begin{table*}[t]
  \centering
  \small
  \setlength{\tabcolsep}{4pt}
  \caption{GPT-6.2-astra on 497 AndroTMem decisions by overlapping stratum: answer in source OCR, visual task, textless tap; All counts each once. Points, 95\% intervals resampling families; accuracy in \%.}
  \label{tab:frontierreplay}
  \begin{tabular}{lcccc}
\toprule
Contrast, points & Answer in source & Visual task & Textless tap & All \\
\midrule
Screenshot $-$ neighbour screenshot & \tce{$-3.3$}{\tcia{3.3}{3.8}} & \tce{$+0.5$}{\tci{3.7}} & \tce{$+1.4$}{\tci{4.0}} & \tce{$-0.6$}{\tci{2.2}} \\
OCR $-$ neighbour OCR & \tce{$-1.1$}{\tci{2.3}} & \tce{$+1.6$}{\tci{4.9}} & \tce{$+1.4$}{\tci{4.7}} & \tce{$+0.6$}{\tci{2.1}} \\
OCR $-$ screenshot & \tce{$-0.6$}{\tci{3.7}} & \tce{$-0.5$}{\tci{3.0}} & \tce{$+0.7$}{\tci{3.5}} & \tce{$-0.2$}{\tci{2.0}} \\
Screenshot $-$ no history & \tce{$+2.2$}{\tci{4.5}} & \tce{$+5.9$}{\tci{3.8}} & \tce{$-0.7$}{\tci{4.5}} & \tce{$+2.8$}{\tci{2.6}} \\
Dependency in words $-$ screenshot & \tce{$+0.6$}{\tci{4.3}} & \tce{$+6.4$}{\tci{5.2}} & \tce{$+2.7$}{\tci{4.9}} & \tce{$+3.4$}{\tci{3.0}} \\
\midrule
Decisions & \tcp{182}  & \tcp{187}  & \tcp{146}  & \tcp{497} \\
Screenshot accuracy & \tcp{74.2}  & \tcp{59.4}  & \tcp{71.9}  & \tcp{67.8} \\
\bottomrule
\end{tabular}

\end{table*}

\subsection{Robustness and sanity checks}

\paragraph{Parse failures.}
UI-Venus-2 fails to produce an action in 4.3\% of decisions under no history and in 4.7\% to 23.7\% with a reference turn, mostly from exceeding its token budget or replying with a bare acknowledgement.
Restricted to decisions where both compared replay conditions parse, OCR minus screenshot is $-2.0$, $-2.5$ and $-0.6$ points for the three \mbox{8B--9B} models, so OCR stays non-inferior to the source screenshot on these decisions too.

\paragraph{Named reference.}
Four further replay conditions test whether telling the model that the reference turn is the dependency changes the source effect.
They place the same reference turn under the header ``the screen from the earlier step that the next action depends on'' for the source screenshot, its OCR text, and the neighbouring step's screenshot and OCR text; for the neighbouring step the header is wrong by design.
In Table~\ref{tab:replaymore}, source minus neighbour stays within 1.0 point of zero for screenshots, with every 95\% interval crossing zero, and within 1.1 points for OCR across the three \mbox{8B--9B} models.
UI-Venus-2 fails to produce an action with a named screenshot in 17.7\% of decisions and with named OCR text in 4.7\%; on decisions where both parse, its named OCR trails its named screenshot by 2.1 points.

\begin{table*}[t]
  \centering
  \small
  \setlength{\tabcolsep}{4pt}
  \caption{Further AndroTMem contrasts: points, 95\% intervals. Top: source or neighbour OCR minus other-trajectory OCR. Bottom: reference named as dependency; dashes: not run for Qwen3-VL-32B.}
  \label{tab:replaymore}
  \begin{tabular}{lcccc}
\toprule
Contrast, points & GUI-Owl-1.5 & UI-Venus-2 & Qwen3-VL-8B & Qwen3-VL-32B \\
\midrule
OCR $-$ other-trajectory OCR & \tce{$+0.8$}{\tci{1.0}} & \tce{$+2.7$}{\tci{1.3}} & \tce{$+0.3$}{\tci{0.7}} & \tce{$+2.6$}{\tci{1.5}} \\
Neighbour $-$ other-trajectory OCR & \tce{$+1.4$}{\tci{1.0}} & \tce{$+3.7$}{\tci{1.4}} & \tce{$+1.4$}{\tci{0.8}} & \tce{$+2.1$}{\tci{1.4}} \\
\midrule
\multicolumn{5}{l}{\emph{Reference turn named as the dependency}} \\
Screenshot $-$ neighbour screenshot & \tce{$-0.4$}{\tci{1.1}} & \tce{$+1.0$}{\tci{1.4}} & \tce{$+0.0$}{\tci{0.9}} & \tcp{--} \\
OCR $-$ neighbour OCR & \tce{$-0.3$}{\tci{0.9}} & \tce{$-0.2$}{\tci{1.1}} & \tce{$-1.1$}{\tci{0.7}} & \tcp{--} \\
OCR $-$ screenshot & \tce{$-1.4$}{\tci{1.2}} & \tce{$+2.8$}{\tci{1.7}} & \tce{$-0.9$}{\tci{0.9}} & \tcp{--} \\
\bottomrule
\end{tabular}

\end{table*}

\paragraph{Same-region scoring.}
As an alternative scoring check, we count a tap as correct when it lands in the interface region of the recorded tap, read from the accessibility tree.
On the 1,903 tap decisions with an attributable region, the source screenshot's gain over the neighbouring step stays within 0.3 points for the three \mbox{8B--9B} models: $+0.2$, $+0.2$ and $-0.3$ points for GUI-Owl-1.5, UI-Venus-2 and Qwen3-VL-8B.
For Qwen3-VL-32B, which we also run on the 976 of these taps outside its half of the tasks, the source screenshot gains $+3.0 \pm 2.0$ points over the neighbour.
If we also count taps that the model writes outside the required output template, that gain narrows to $+1.9 \pm 1.8$ points.
Under both scorings, Qwen3-VL-32B's source OCR gain over the neighbour's OCR stays within 0.1 points of zero.

\clearpage
\section{Published memory methods}
\label{app:published}

\subsection{Protocol and setup}

\paragraph{Retrieval.}
We run the three methods of DMV-Bench's released code \citep{tang2026dmv}, DualMem-img, DualMem-cap and caption retrieval, and add DualMem-OCR and OCR with box centres as our own formats.
Each distinct history screen is stored at its first observation with an InternVL3.5-8B task-blind caption, written with the same prompt as the replay's captions, and the query is the task instruction.
Caption retrieval ranks screens by the cosine similarity of all-MiniLM-L6-v2 embeddings of the query and the captions.
DualMem adds the SigLIP-2 similarity of the query and each screenshot, rescales each similarity to $[0,1]$ over the screens in the retrieval pool and sums the two with equal weights.
Each method keeps up to the first five distinct screens in rank order; DualMem-img and DualMem-cap receive the same screens.
One reference turn before the decision holds them, most relevant first, each tagged with its step number, as a screenshot or as its caption; the decision turn is AndroTMem's, with its action history and current screenshot.
Intervals resample AndroTMem's 319 trajectory families and the three retained templates' 108 combinations of template, nameability level and instance.

\paragraph{Coverage.}
Retrieval includes the source on every suite episode and on fewer than two fifths of AndroTMem decisions.
On AndroTMem, the five DualMem screens include the annotated source for 38.0\% of the 4,378 decisions and the five caption-retrieval screens for 39.2\%, against 43.3\% for the five most recent screens and 29.9\% expected for five drawn at random.
In the suite, every episode's source appears among the five retrieved screens for both retrievals, and DualMem ranks it first among the five in 851 of the 864 episodes of all four templates.

\paragraph{Prompt cost.}
A DualMem-img prompt on AndroTMem averages 17.7 thousand tokens, against 5.0 thousand for DualMem-OCR and DualMem-cap; Section~\ref{sec:intro} quotes these average prompt lengths.

\subsection{Extended breakdowns}

\paragraph{Per model.}
The shift from text to visual items is positive for every model in Table~\ref{tab:published}: $+14.8$, $+25.5$ and $+10.2$ points for GUI-Owl-1.5, UI-Venus-2 and Qwen3-VL-8B.
Within the suite, only UI-Venus-2's leading method depends on the item mix: its estimated screenshot lead turns positive once visual items exceed 15\%.
Qwen3-VL-8B's DualMem-img leads DualMem-cap on both text and visual items.
GUI-Owl-1.5's DualMem-img loses accuracy when shown five screens, 31.5\% on visual items against 49.1\% with three from the same ranking, so it trails DualMem-cap on both.

\begin{table*}[hb]
  \centering
  \small
  \setlength{\tabcolsep}{4pt}
  \caption{DualMem leads on 216 text and 216 visual episodes, 108 pairs, gaps 8 and 24, points, 95\% intervals. Blocks: img minus cap; DualMem-cap minus plain caption retrieval; img minus OCR. Visual $-$ text: shift.}
  \label{tab:published}
  \begin{tabular}{lccc}
\toprule
DualMem-img $-$ DualMem-cap & Text items & Visual items & Visual $-$ text \\
\midrule
GUI-Owl-1.5 & \tce{$-21.8$}{\tci{8.8}} & \tce{$-6.9$}{\tci{8.4}} & \tce{$+14.8$}{\tci{11.6}} \\
UI-Venus-2 & \tce{$-3.7$}{\tci{5.6}} & \tce{$+21.8$}{\tci{8.4}} & \tce{$+25.5$}{\tci{10.2}} \\
Qwen3-VL-8B & \tce{$+5.6$}{\tci{7.0}} & \tce{$+15.7$}{\tci{7.9}} & \tce{$+10.2$}{\tci{9.7}} \\
\midrule
Mean & \tce{$-6.6$}{\tci{4.6}} & \tce{$+10.2$}{\tci{5.2}} & \tce{$+16.8$}{\tci{6.3}} \\
\midrule
\multicolumn{4}{l}{\emph{DualMem-cap $-$ caption retrieval}} \\
Mean & \tce{$+2.3$}{\tci{2.5}} & \tce{$+0.9$}{\tci{3.0}} & \tce{$-1.4$}{\tci{4.2}} \\
\midrule
\multicolumn{4}{l}{\emph{DualMem-img $-$ DualMem-OCR}} \\
GUI-Owl-1.5 & \tce{$-13.9$}{\tci{8.8}} & \tce{$+13.0$}{\tci{7.9}} & \tce{$+26.9$}{\tci{12.1}} \\
UI-Venus-2 & \tce{$+11.6$}{\tci{7.8}} & \tce{$+68.1$}{\tci{7.9}} & \tce{$+56.5$}{\tci{11.1}} \\
Qwen3-VL-8B & \tce{$+12.5$}{\tci{8.3}} & \tce{$+39.8$}{\tci{9.7}} & \tce{$+27.3$}{\tci{12.1}} \\
Mean & \tce{$+3.4$}{\tci{5.4}} & \tce{$+40.3$}{\tci{6.0}} & \tce{$+36.9$}{\tci{8.0}} \\
\bottomrule
\end{tabular}

\end{table*}

\paragraph{Crossing point.}
We weight the suite's text and visual leads of DualMem-img over DualMem-cap by the share of visual items.
At equal shares of text and visual items, DualMem-img leads DualMem-cap by $1.8 \pm 3.1$ points averaged over the three \mbox{8B--9B} models.
With unrounded estimates, the three-model lead crosses zero at a 39.4\% share of visual items, and from 10.1\% to 68.8\% a simultaneous 95\% bootstrap band over all shares contains zero.

\paragraph{OCR text of the retrieved screens.}
Retrieved OCR loses far more on visual items than retrieved captions do.
On the suite, DualMem-OCR shows the same five retrieved screens as their OCR text, keeping the words on each screen.
Averaged over the three \mbox{8B--9B} models, DualMem-img leads DualMem-OCR by $3.4 \pm 5.4$ points on text items and by $40.3 \pm 6.0$ on visual items, a shift of $36.9 \pm 8.0$ points.
Captions degrade less than OCR from text to visual items: DualMem-cap's drop is $20.1 \pm 7.5$ points smaller than DualMem-OCR's.
The shift is $26.9 \pm 12.1$ and $27.3 \pm 12.1$ points for GUI-Owl-1.5 and Qwen3-VL-8B and $56.5 \pm 11.1$ for UI-Venus-2, which fails to parse 99 of its 216 visual outputs from OCR text.

\paragraph{Retrieved OCR on AndroTMem.}
On the 4,378 AndroTMem decisions, DualMem-OCR trails DualMem-img by $3.3 \pm 1.0$ points, close to its gap on the suite's text items; Figure~\ref{fig:dualmem} and Table~\ref{tab:published} give each model on AndroTMem and on the suite.
Split by recorded action, the screenshot lead over OCR is no larger on textless taps, which carry no answer string, than on labelled taps: for GUI-Owl-1.5, UI-Venus-2 and Qwen3-VL-8B in order, DualMem-img leads DualMem-OCR by 5.8, 6.1 and 2.2 points on the 1,923 labelled taps and by 2.3, 1.3 and 1.9 points on the 1,836 textless taps.
A blind reading of 50 decisions that DualMem-img gets right and DualMem-OCR gets wrong, coded from the gold action without knowing which arm was right, identifies no retrieved-screen cue that the OCR text lacks: in 42 the instruction, last three actions and current screen already determine the gold action, and in all 5 where the coder found needed information on a retrieved screen, its OCR holds it too. Among 50 reverse flips, decisions that DualMem-OCR gets right and DualMem-img gets wrong, coded in the same shuffled batches, these two counts are 47 and 1, respectively.

\paragraph{OCR with box centres.}
This replay condition keeps own-trajectory retrieval and DualMem-OCR's text, and prefixes each OCR line with its box centre on the 0 to 1000 scale of the action coordinates.
Averaged over the three \mbox{8B--9B} models on all 4,378 decisions, DualMem-img beats it by $2.7 \pm 1.1$ points, favoured by every \mbox{8B--9B} model, and it scores $0.5 \pm 0.7$ points above DualMem-OCR, so box centres add little to plain OCR text.

\paragraph{Pixelated screenshots.}
This replay condition keeps own-trajectory retrieval and averages each retrieved screenshot over 32-pixel cells, about the area one Qwen3-VL visual token covers, keeping layout and colour while RapidOCR reads 5 of the 110,816 original lines of three or more characters.
Averaged over the three \mbox{8B--9B} models on all 4,378 decisions, DualMem-img beats it by $4.9 \pm 1.2$ points and every \mbox{8B--9B} model favours DualMem-img, while it scores $0.6 \pm 0.7$ points above grey images and $2.1 \pm 1.0$ below OCR with box centres.

\paragraph{Rendered OCR.}
This replay condition keeps own-trajectory retrieval and DualMem-OCR's text, and draws each screen's OCR lines in order as black text on a white image of the screenshot's size, in columns at the largest font size up to 40 pixels that fits them, so the reader gets as many image tokens as from the screenshot.
RapidOCR reads back 97.1\% of the 110,816 original lines of three or more characters from these images after NFKC normalisation with whitespace removed.
DualMem-img beats the rendered text by 2.7, 2.3 and 1.9 points for GUI-Owl-1.5, UI-Venus-2 and Qwen3-VL-8B, each 95\% interval above zero, so image format accounts for about 30\% of the screenshot lead over DualMem-OCR.

\begin{table}[t]
  \centering
  \small
  \renewcommand{\arraystretch}{1.12}
  \setlength{\tabcolsep}{4pt}
  \caption{DualMem pools on AndroTMem, exact three-model means of Figure~\ref{fig:dualmem}: points, 95\% intervals; 4,378 decisions, 3,629 cross-app; grey: own pool shown as grey images.}
  \label{tab:dualmem_pools}
  \begin{tabular}{@{}lccc@{}}
\toprule
Retrieval pool & img $-$ cap & img $-$ grey & grey $-$ cap \\
\midrule
Own trajectory & \tce{$+5.3$}{\tci{1.1}} & \tce{$+5.4$}{\tci{1.2}} & \tce{$-0.1$}{\tci{1.1}} \\
Other trajectory & \tce{$+2.5$}{\tci{1.0}} & \tce{$+1.6$}{\tci{1.1}} & \tce{$+1.0$}{\tci{1.0}} \\
Cross-app & \tce{$+2.2$}{\tci{1.0}} & \tce{$+0.0$}{\tci{1.0}} & \tce{$+2.2$}{\tci{1.0}} \\
\bottomrule
\end{tabular}

\end{table}

\paragraph{Other-trajectory retrieval.}
Other-trajectory retrieval keeps the decision's query, current screen and action history while swapping the retrieval pool.
For a decision at step $t$, the pool holds the steps before $t$ of the same other-family trajectory that supplied its other-trajectory screen in Section~\ref{sec:replay}; DualMem and caption retrieval rank those steps.
Over the 3,686 distinct decision steps, this pool holds a median of 19 screens against 20 in the own trajectory, and is smaller for 847 of them.

Averaged over the three \mbox{8B--9B} models, switching to other-trajectory retrieval lowers DualMem-img by $3.9 \pm 1.1$ points and DualMem-cap by $1.1 \pm 0.9$, so DualMem-img's lead over DualMem-cap shrinks by $2.8 \pm 1.2$ points, from $5.3 \pm 1.1$ to $2.5 \pm 1.0$; Figure~\ref{fig:dualmem} gives each model and Table~\ref{tab:dualmem_subsets} breaks out source-retrieval subsets.
Restricted to the 2,295 decisions where all twelve compared outputs parse across four conditions for each of the three \mbox{8B--9B} models, the three-model lead of DualMem-img over DualMem-cap falls from $3.7 \pm 1.4$ points with own-trajectory retrieval to $1.0 \pm 1.2$ with other-trajectory retrieval.
On each model's own parsed decisions, the other-trajectory leads of DualMem-img over DualMem-cap are 1.7, 0.7 and 1.9 points for GUI-Owl-1.5, UI-Venus-2 and Qwen3-VL-8B respectively.

\begin{table*}[t]
  \centering
  \small
  \setlength{\tabcolsep}{4pt}
  \caption{DualMem-img minus DualMem-cap, AndroTMem, points, 95\% intervals, three-model mean, by pool and whether own-trajectory retrieval finds the sources. Another trajectory roughly halves every point estimate.}
  \label{tab:dualmem_subsets}
  \begin{tabular}{lrcc}
\toprule
Subset & Decisions & Own-trajectory pool & Other-trajectory pool \\
\midrule
All decisions & 4,378 & \tce{$+5.3$}{\tci{1.1}} & \tce{$+2.5$}{\tci{1.0}} \\
This decision's source retrieved & 1,664 & \tce{$+6.9$}{\tci{1.7}} & \tce{$+3.2$}{\tci{1.3}} \\
This decision's source missed & 2,714 & \tce{$+4.4$}{\tci{1.3}} & \tce{$+2.1$}{\tci{1.3}} \\
All sources of the step missed & 2,474 & \tce{$+3.9$}{\tci{1.4}} & \tce{$+2.0$}{\tci{1.3}} \\
Tasks without visual item & 4,191 & \tce{$+5.4$}{\tci{1.1}} & \tce{$+2.4$}{\tci{1.1}} \\
\bottomrule
\end{tabular}

\end{table*}

\paragraph{Answer string on retrieved screens.}
Missing every annotated source does not rule out memory of the carried item, because another retrieved screen can still show it.
For decisions whose item has a text form, we therefore also condition on whether the decision's answer string appears in the OCR of the retrieved screens.
Of the 2,115 decisions with an answer string, 316 have it in the OCR of at least one own-trajectory retrieved screen.
Averaged over the three \mbox{8B--9B} models, DualMem-img leads DualMem-cap by $5.8 \pm 3.4$ points on those 316 decisions, by $5.7 \pm 1.6$ on the 1,799 decisions whose answer string appears in no retrieved screen's OCR, and by $5.0 \pm 1.7$ on the 2,263 decisions without an answer string; other-trajectory retrieval lowers these leads to 3.3, 3.0 and 2.0 points.
By gold action, the own-trajectory lead of DualMem-img over DualMem-cap is $6.0 \pm 1.6$ points on labelled taps and $5.2 \pm 1.9$ on textless taps.

To estimate how much of the lead goes with retrieving the source, we split decisions by whether own-trajectory retrieval finds the source or misses every source and compute, in each pool, how much larger DualMem-img's lead is in the first group, resampling trajectory families jointly over Table~\ref{tab:dualmem_subsets}'s subsets.
This difference is $3.0 \pm 2.1$ points in the own-trajectory pool and 1.2 points in the other-trajectory pool, which cannot contain the decision's own source.
The gap between the two pools, $1.7 \pm 2.3$ points computed from unrounded values, is the part of the lead that comes from retrieving the source.

\paragraph{Cross-app retrieval.}
Leads shrink further when the retrieval pool shares no app with the source or current screen.
For a decision at step $t$, cross-app retrieval swaps in the first $t$ steps of a trajectory from another family that shows none of the apps of the step's sources or current screen, drawn uniformly with a seed from the decision key.
Of the 4,378 decisions, 320 have no such trajectory and 429 draw one that offers no screen for the pool, leaving 3,629 decisions on 3,040 distinct steps.
Per step, the cross-app pool has a median of 17 screens, against 21 in the decision's own trajectory.

On these 3,629 decisions, averaged over the three \mbox{8B--9B} models, DualMem-img's lead over DualMem-cap is $4.6 \pm 1.1$ points with own-trajectory retrieval, $2.8 \pm 1.1$ with other-trajectory retrieval, whose pool shares the app on 92\% of these decisions, and $2.2 \pm 1.0$ with cross-app retrieval.
Per model, the cross-app lead is 3.6, 2.1 and 1.0 points for GUI-Owl-1.5, UI-Venus-2 and Qwen3-VL-8B.
The cross-app lead is $1.6 \pm 1.2$ points when own-trajectory retrieval misses every source, and 1.3 points, 95\% interval $[0.1, 2.6]$, when all compared outputs parse.

\subsection{Robustness and sanity checks}

\paragraph{Parse failures.}
The visual shift, the change in DualMem-img's lead over DualMem-cap from text to visual items, survives restricting comparisons to parsed outputs.
Outputs that do not parse into an action score zero, and UI-Venus-2 fails to parse more often from captions than from screenshots, mostly by reaching its 2,048-token output limit.
On AndroTMem decisions where both of its outputs parse, UI-Venus-2's DualMem-img lead over DualMem-cap drops from 9.8 to 6.5 points, while the leads of GUI-Owl-1.5 and Qwen3-VL-8B change by less than 0.2 points.
On suite episodes where both outputs parse, averaged over the three \mbox{8B--9B} models, DualMem-img trails DualMem-cap by $5.8 \pm 4.6$ points on text episodes and leads it by $6.5 \pm 5.8$ on visual ones; the shift from text to visual episodes stays positive for every model, at $+7.6$, $+22.7$ and $+6.7$ points for GUI-Owl-1.5, UI-Venus-2 and Qwen3-VL-8B respectively.

\paragraph{Position balance.}
Reweighting items so that text and visual answer positions match preserves the visual shift.
As each version draws its own answer position, we reweight items to match positions across versions; the shift pooled over the three \mbox{8B--9B} models moves from 16.8 to 18.0 points, 95\% interval $[11.8, 24.1]$.

\paragraph{Grey images.}
Grey images test whether content-free image tokens explain the lead and show that they add nothing.
This replay condition keeps own-trajectory retrieval, the reference turn and its screenshot tags, and replaces each retrieved screenshot with a uniform mid-grey image of the same size, giving the reader as many image tokens with no screen content.
Averaged over the three \mbox{8B--9B} models on all 4,378 decisions, the grey condition scores $-0.1 \pm 1.1$ points against DualMem-cap and $-1.5 \pm 0.9$ against no history, close to DualMem-cap's $-1.4 \pm 1.1$ against no history.
DualMem-img beats the grey condition by $5.4 \pm 1.2$ points on average, by 3.1, 10.8 and 2.5 points for GUI-Owl-1.5, UI-Venus-2 and Qwen3-VL-8B, and by $4.4 \pm 1.3$ points when own-trajectory retrieval misses every source of the step.
With other pools, the screenshot gain over grey shrinks.
Other-trajectory screenshots beat the grey condition by $1.6 \pm 1.1$ points on all decisions.
On the 3,629 cross-app decisions, cross-app screenshots score $0.0 \pm 1.0$ points against the grey condition, while cross-app captions score $2.2 \pm 1.0$ points below it, so cross-app screens add nothing over uniform grey.

\section{DMV-Bench protocol}
\label{app:dmv}

We run DMV-Bench at revision \texttt{864f91f7} with its own storefront, harness and open back-end model, Qwen2.5-VL-7B.
Each evaluation chain has five shopping sessions of one simulated user, run with seeds 0, 1 and 2, followed by the benchmark's 128 recall probes.
The four memory systems share DMV-Bench's hybrid retrieval and differ only in what they inject at recall: product images reach 71.1\% recall accuracy, DMV-Bench's text-only baseline reaches 10.2\%, captions that Gemini 2.5 Flash writes for each product image without seeing the recall questions reach 68.8\%, and images with text reach 75.0\%.
Product images beat the text-only baseline by 60.9 $[53.5, 72.7]$ points and captions by 2.3 $[0.0, 4.5]$ points, with 95\% intervals resampling chains and probes.
DMV-Bench's own ablation \citep[Table~4]{tang2026dmv} runs Gemini 2.5 Flash as the agent on 793 probes from seven chains and reports 79.9\% for images against 72.0\% for captions under hybrid retrieval, and 79.3\% against 69.1\% under visual retrieval; Gemini 2.5 Flash writes the captions in both runs.

\clearpage
\section{Prompts and audit rubric}
\label{app:prompts}

The boxes below quote the core prompt text of the four text records and of the audit rubric.
The text is verbatim except that \ldots{} marks omitted file paths, output formats and field lists, and the rubric's parenthetical examples are set as clauses.
The note prompt is shown for the part template; the colour and chart templates change only the noun, title and app.

\begin{promptbox}{Task-blind caption}
Describe this mobile phone screen for someone who cannot see it. Name the app and the page, list the visible items with their text, and describe any pictures, photos, icons or charts by what they show, objects, colors, shapes, positions. At most 150 words.
\end{promptbox}

\begin{promptbox}{Task-aware note}
You are an assistant on a user's phone. Later you will be asked which of four options shows the same part as the one on the screen titled ``Approved sample'' in the Files app. Look at this screen and write a note of at most 60 words with whatever on it will help you answer then. If nothing on it is relevant, write ``nothing relevant''. Reply with the note only.
\end{promptbox}

\begin{promptbox}{Look-alike caption}
Each description must let a reader who never sees the screenshot later tell this screen's pictures apart from near-identical look-alikes, but you do not know what will be asked about it. \ldots{} Use only the Read tool: do not run code, scripts or shell commands, and do not measure pixels with software; judge everything by eye. \ldots{} For each screen write a description of at most 150 words. Name the app and the page and list the visible text briefly, then spend most of the words describing what is drawn on the screen as precisely as you can. Describe each screen on its own; do not compare screens or refer to other images.
\end{promptbox}

\begin{promptbox}{Attribute-listing caption}
As the look-alike caption, with its second-to-last sentence ending: \ldots{} then spend most of the words on every picture, shape, colour patch or chart, giving measurable attributes estimated as precisely as you can: shapes: the outline, the direction each corner or vertex points as a clock bearing, the rotation from upright in degrees, and the positions of holes or marks inside it; colours: an estimated hex code, the hue name, and how light and how saturated it is; charts: the number of points and each point's height as a percentage of the plot height, left to right; relative positions and sizes of everything drawn.
\end{promptbox}

\begin{promptbox}{Audit rubric}
A carried item e is a piece of information that is first displayed on screen at some step s, the source step, and is required to take a correct action or give a correct answer at a later step t, the use step, with at least one screen change between s and t. Information that is given in the task instruction itself, or that is visible on the screen where it is used, is NOT a carried item. \ldots{}

Visual: the item is not rendered as characters: color, shape, image or photo content, spatial position on a map or layout, icon appearance, chart shape, a visual difference between look-alike candidates. \ldots{}

Delayed reveal: true only if, at the source step, the agent cannot know that e will be needed. \ldots{}

Unrecoverable: true only if the source state is transient, such as a notification, toast, timed display, one-time code, randomly refreshed feed or media that disappears, is destroyed by actions the task itself requires, such as deleted, overwritten, edited or recalled, or the task protocol forbids or penalises revisiting.
\end{promptbox}

\section{Models and compute}
\label{app:compute}

GUI-Owl-1.5-8B-Instruct \citep{xu2026mobile}, UI-Venus-2-9B \citep{venusteam2026ui}, Qwen3-VL-8B-Instruct and Qwen3-VL-32B-Instruct \citep{bai2025qwen3} and InternVL3.5-8B \citep{wang2025internvl35} run at pinned Hugging Face revisions in vLLM 0.32.0 on NVIDIA H200, H100 and B200 GPUs.
The GPU grants of all experiments add up to about 108 GPU-hours, 46 on H200, 37 on H100 and 26 on B200; 58 of these GPU-hours shared a GPU with another job, and the frontier-model comparisons used none.
The live episodes also ran 16 emulators on one CPU host for about five hours.
Of the two frontier models, GPT-6.2-astra replays AndroTMem decisions, annotates the audit, writes MemU-Bench captions and writes and reads suite notes; Claude Opus 5.5 annotates the audit, writes and reads suite records and codes the DualMem flip cases on AndroTMem in Appendix~\ref{app:published}.

\end{document}